\documentclass{article}

\usepackage[hyphens]{url}
\makeatletter
\input{size11.clo}\normalsize
\makeatother
\usepackage{geometry}
\usepackage{hyperref}
\usepackage[numbers]{natbib}
\hypersetup{colorlinks=true,linkcolor=black,citecolor=blue!55!black,urlcolor=blue!55!black}
\providecommand{\doi}[1]{\href{https://doi.org/#1}{doi:\,\nolinkurl{#1}}}

\usepackage[T1]{fontenc}
\usepackage{microtype,graphicx,caption,booktabs}
\usepackage{amsmath,amssymb,amsthm}
\usepackage{xcolor,enumitem,placeins,helvet,tcolorbox,tikz}
\usepackage[tt=false,type1=true]{libertine}
\usepackage[varqu]{zi4}
\usepackage[libertine]{newtxmath}
\allowdisplaybreaks[1]

\usetikzlibrary{positioning,arrows.meta,fit,backgrounds,calc,decorations.pathreplacing,shadows}
\usepackage{pgfplots}
\pgfplotsset{compat=1.17}
\definecolor{maskInk}{HTML}{142E47}
\definecolor{maskBlue}{HTML}{285ABA}
\definecolor{maskOrange}{HTML}{C05121}
\definecolor{maskTeal}{HTML}{087E79}
\definecolor{maskGreen}{HTML}{498128}
\definecolor{maskPurple}{HTML}{8054AA}
\definecolor{maskGray}{HTML}{697585}
\definecolor{maskRed}{HTML}{AD3142}
\newcommand{\psfigfonts}{
  \def\scriptsize{\fontsize{7}{8}\selectfont}
  \def\footnotesize{\fontsize{8}{9.5}\selectfont}
  \def\small{\fontsize{9}{11}\selectfont}
  \def\normalsize{\fontsize{10}{12}\selectfont}\normalsize}
\tikzset{figfonts/.code={\psfigfonts}}

\makeatletter
\newcommand{\headingalignment}{
  \@rightskip\@flushglue \rightskip\@rightskip
  \leftskip\z@skip \parindent\z@}
\newcommand{\headingperiod}[1]{#1\ifnum\spacefactor>\@m\else.\fi}
\renewcommand\section{\@startsection{section}{1}{\z@}
  {-.75\baselineskip \@plus -2pt \@minus -.2pt}
  {.25\baselineskip}{\normalfont\sffamily\bfseries\headingalignment}}
\renewcommand\subsection{\@startsection{subsection}{2}{\z@}
  {-.75\baselineskip \@plus -2pt \@minus -.2pt}
  {.25\baselineskip}{\normalfont\sffamily\bfseries\headingalignment}}
\renewcommand\paragraph{\@startsection{paragraph}{4}{\parindent}
  {-.5\baselineskip \@plus -2pt \@minus -.2pt}
  {-3.5pt}{\normalfont\itshape\headingperiod}}
\makeatother

\newtheorem{theorem}{Theorem}[section]
\newtheorem{lemma}[theorem]{Lemma}
\newtheorem{proposition}[theorem]{Proposition}
\newtheorem{corollary}[theorem]{Corollary}
\theoremstyle{definition}
\newtheorem{definition}{Definition}[section]
\newtheorem{example}{Example}[section]
\theoremstyle{remark}
\newtheorem{remark}{Remark}[section]
\newcommand{\R}{\mathbb R}
\newcommand{\ones}{\mathbf 1}
\newcommand{\HH}{\mathcal H}
\newcommand{\rhoast}{\rho^{*}}
\newcommand{\ReLU}{\operatorname{ReLU}}
\newcommand{\norm}[1]{\left\lVert#1\right\rVert}
\newcommand{\ceil}[1]{\left\lceil#1\right\rceil}
\newcommand{\floor}[1]{\left\lfloor#1\right\rfloor}
\newcommand{\relu}[1]{\left[#1\right]_+}
\newcommand{\supp}{\operatorname{supp}}
\newcommand{\lcm}{\operatorname{lcm}}

\newcommand{\papertitle}[2][]{\hypersetup{pdftitle={#1}}\def\displaytitle{#2}}
\newcommand{\paperrunningtitle}[1]{\def\runningtitle{#1}}
\newcommand{\papershortauthors}[1]{\def\runningauthors{#1}}
\newcommand{\paperauthors}[1]{\def\authornames{#1}}
\newcommand{\paperaffiliations}[1]{\def\affiliations{#1}}
\newcommand{\papercorrespondence}[1]{\def\contactinfo{#1}}
\newcommand{\paperabstract}[1]{\def\abstracttext{#1}}

\usepackage{fancyhdr}

\fancypagestyle{firstpage}{
  \fancyhead[R]{}
  \fancyfoot[L]{\parbox[t]{.86\headwidth}{\footnotesize\raggedright
    \textbf{Correspondence:}\ \contactinfo\par}}
}

\definecolor{titlebackground}{HTML}{EEF3F9}
\newcommand{\subjectlabel}[1]{\noindent\hangindent=79pt\makebox[79pt][l]{\textbf{#1}}}
\newcommand{\makepaperheader}{
  \thispagestyle{firstpage}
  \vspace*{-\dimexpr\headheight+\headsep+\topskip+6pt\relax}
  \begin{tcolorbox}[colback=titlebackground,colframe=titlebackground,
      arc=8pt,boxrule=0pt,left=18pt,right=18pt,top=12pt,bottom=8pt,
      before skip=0pt,after skip=0pt]
    {\raggedright
      {\sffamily\bfseries\fontsize{17}{21}\selectfont\displaytitle\par}
      \vskip 10pt
      {\sffamily\bfseries\normalsize\authornames\par}
      \vskip 6pt
      {\small\affiliations\par}}
    \vskip 11pt
    {\linespread{0.94}\selectfont\abstracttext\par}
    \vskip 6pt
    {\color{maskInk!22}\hrule height .4pt}
    \vskip 5pt
    {\footnotesize\raggedright\microtypesetup{protrusion=false}
      \subjectlabel{Keywords}\paperkeywords\par
      \vskip 1pt
      \subjectlabel{MSC 2020}\papermsc\par
      \vskip 1pt
      \subjectlabel{ACM CCS 2012}\paperacm\par}
  \end{tcolorbox}
  \vskip 4pt
}

\papertitle[Expanders Meet Expressivity — Universal Approximation and Depth Separation in Sparse ReLU Networks]{Expanders Meet Expressivity — Universal Approximation\\
  and Depth Separation in Sparse ReLU Networks}
\paperrunningtitle{Expanders Meet Expressivity — Universal Approximation and Depth Separation in Sparse ReLU Networks}

\paperauthors{Arindam Biswas\textsuperscript{1}, Pabitra Mitra\textsuperscript{2}, Biswajit Basu\textsuperscript{3}}
\paperaffiliations{\textsuperscript{1}Polynom Research, France.
  \textsuperscript{2}Indian Institute of Technology Kharagpur, India.
  \textsuperscript{3}Trinity College Dublin, Ireland.}
\papercorrespondence{Arindam Biswas (\href{mailto:arindam.biswas@polynom.io}{arin.math@gmail.com}),
  Pabitra Mitra (\href{mailto:pabitra@cse.iitkgp.ac.in}{pabitra@cse.iitkgp.ac.in}),
  Biswajit Basu (\href{mailto:basub@tcd.ie}{basub@tcd.ie})}
\papershortauthors{Biswas, Mitra, and Basu}

\newcommand{\papermsc}{68T07 (primary), 41A46, 05C48, 15A23 (secondary)}
\newcommand{\paperacm}{Neural networks, Approximation, Graph theory}
\newcommand{\paperkeywords}{Universal approximation, sparse neural networks, network pruning, expander graphs, ReLU networks, depth~separation, minimum width, spectral expansion, neural network expressivity}
\hypersetup{pdfkeywords={\paperkeywords},
  pdfsubject={MSC 2020 \papermsc. ACM CCS 2012 \paperacm}}

\paperabstract{How sparse can a subnetwork be while preserving universal approximation at the minimum width of a dense ReLU network? Expanders are natural candidates for designing such sparse architectures because they allow every input to reach every output in logarithmic depth, even at constant degree. We repeat a fixed pattern of allowed connections, or mask, across layers and choose weights and biases independently at each layer. An affine readout uses two prescribed neurons in the last hidden layer. For $d$ inputs, regular expanders preserve the sharp width threshold $d+1$ for uniform approximation of continuous scalar functions on the unit cube, regardless of input placement. For arbitrarily large input dimensions, we construct subnetworks that attain this minimum width with a constant number of connections per neuron. We show that this sparsity is essentially optimal among regular expander families. More generally, we give a necessary and sufficient condition for universality under masks with a perfect matching, which assigns each neuron a distinct successor. In coordinates that follow the matching, universality holds exactly when a position with no assigned input can gather all inputs and reach a prescribed readout position. The constructed three-regular expander and a three-regular ring realize the same scalar functions on the cube given enough depth. However, the expander can approximate certain functions in substantially fewer layers. With any fixed number of readout positions, it computes the mean of $n$ inputs in $[0,1]$ exactly in $\Theta(\log n)$ layers. The ring requires $\Theta(n)$ layers even for a fixed uniform error tolerance below $1/2$.
}

\begin{document}

\makepaperheader

\section{Introduction}\label{sec:intro}

How many of the $n^2$ connections between two width-$n$ ReLU layers can we prune while preserving universal approximation at minimum width and the rapid communication of an expander?

Even at constant degree, expanders let every input reach every output in logarithmic depth \citep{prabhu2018}. Researchers have studied expansion after pruning \citep{pal2022} and used expanders at initialization \citep{stewart2023data,biswas2024sparse}. Does the smallest degree for uniform spectral expansion suffice for universal approximation?

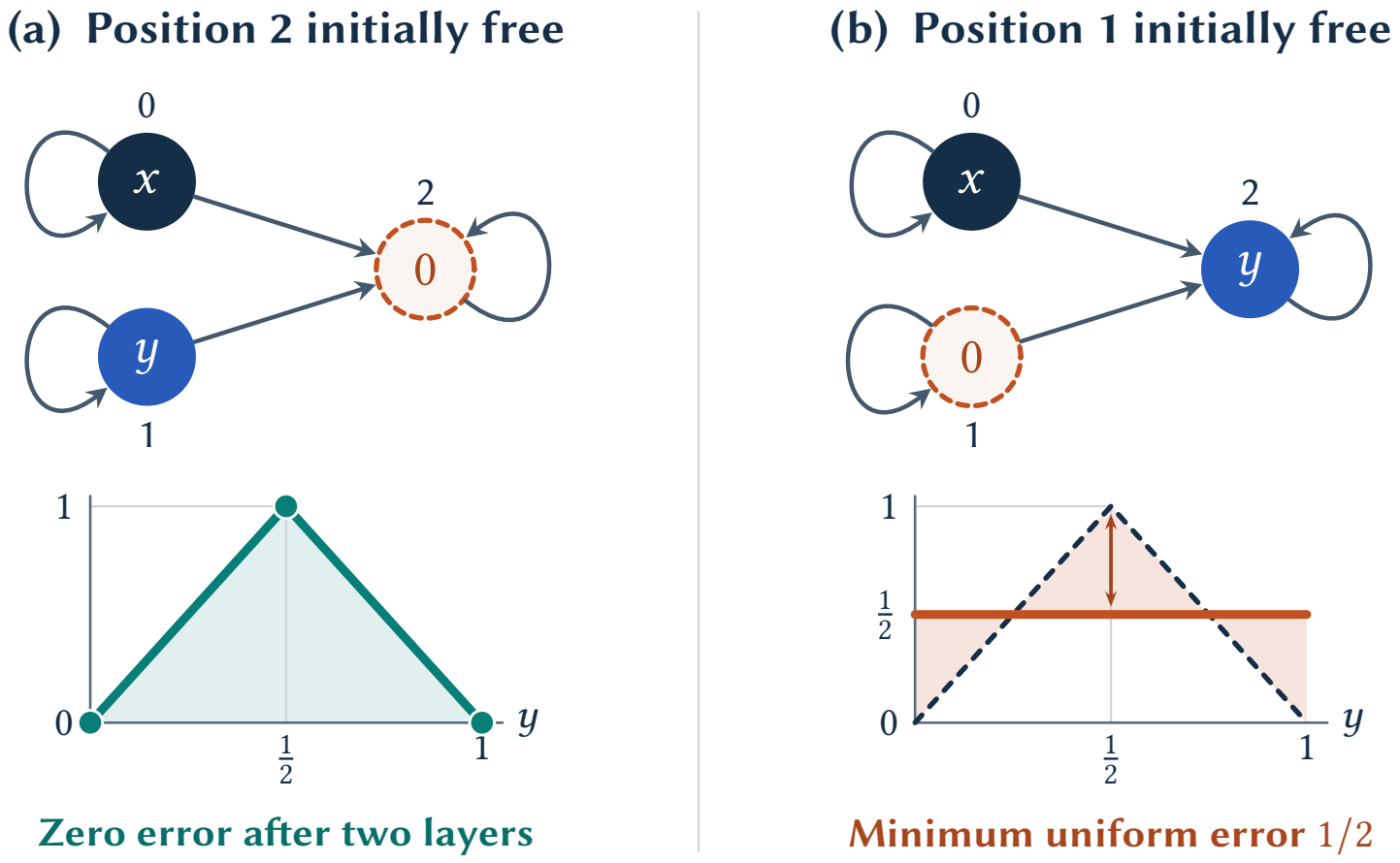
\begin{figure}[!htbp]
\centering
\begingroup
\begin{tikzpicture}[figfonts,
  x=1pt,y=1pt,>=Stealth,line join=round,line cap=round,
  every node/.style={inner sep=1pt,text=maskInk,font=\sffamily\footnotesize},
  state/.style={circle,minimum size=19pt,inner sep=0pt,fill=#1,
    font=\normalsize,text=white},
  open/.style={state=maskOrange!6,text=maskOrange!86!black,draw=maskOrange,dash pattern=on 2pt off 1.5pt,
    line width=1pt},
  link/.style={maskInk!80,line width=.85pt,-{Stealth[length=4pt,width=4pt]}},
  head/.style={font=\sffamily\small\bfseries},
  axis/.style={maskInk!70,line width=.5pt},
  guide/.style={maskInk!20,line width=.4pt},
  ptmark/.style={circle,fill=#1,draw=white,line width=.55pt,minimum size=4.8pt,inner sep=0pt}]
\draw[guide] (131,0) -- (131,163);
\foreach \dx in {0,160}{
\begin{scope}[shift={(\dx,0)}]
  \node[state=maskInk] (x) at (24,130) {$x$};
  \ifnum\dx=0
    \node[head] at (51,159) {(a)\enspace Position 2 initially free};
    \node[state=maskBlue] (v) at (24,96) {$y$};
    \node[open] (z) at (78,113) {$0$};
  \else
    \node[head] at (51,159) {(b)\enspace Position 1 initially free};
    \node[open] (v) at (24,96) {$0$};
    \node[state=maskBlue] (z) at (78,113) {$y$};
  \fi
  \foreach \n in {x,v}{
    \draw[link] (\n) -- (z);
    \draw[link] (\n.142) to[out=142,in=218,looseness=5.6] (\n.218);}
  \draw[link] (z.322) to[out=-38,in=38,looseness=5.6] (z.38);
  \node at (24,145) {0};
  \node at (24,81) {1};
  \node at (78,128) {2};
  \ifnum\dx=0
    \fill[maskTeal!12] (13,25) -- (51,67) -- (89,25) -- cycle;
  \else
    \fill[maskOrange!15] (13,25) -- (13,46) -- (32,46) -- cycle
      (32,46) -- (51,67) -- (70,46) -- cycle
      (70,46) -- (89,46) -- (89,25) -- cycle;
  \fi
  \draw[guide] (13,67) -- (51,67) -- (51,25);
  \draw[axis] (13,69) -- (13,25) -- (93,25);
  \foreach \a/\b in {25/0,67/1} \node[left] at (11,\a) {$\b$};
  \node[below] at (51,24) {$\frac12$};
  \node[below] at (89,24) {$1$};
  \node[right] at (94,25) {$y$};
  \ifnum\dx=0
    \draw[maskTeal,line width=1.7pt] (13,25) -- (51,67) -- (89,25);
    \foreach \x/\y in {13/25,51/67,89/25}
      \node[ptmark=maskTeal] at (\x,\y) {};
    \node[text=maskTeal!87!black,font=\sffamily\bfseries\footnotesize] at (51,3) {Zero error after two layers};
  \else
    \draw[maskInk,line width=1pt,dash pattern=on 2pt off 2.2pt] (13,25) -- (51,67) -- (89,25);
    \draw[maskOrange,line width=1.7pt] (13,46) -- (89,46);
    \node[left] at (11,46) {$\frac12$};
    \draw[maskOrange!85!black,line width=.7pt,{Stealth[length=3pt]}-{Stealth[length=3pt]}]
      (51,47.5) -- (51,65.5);
    \node[text=maskOrange!87!black,font=\sffamily\bfseries\footnotesize] at (51,3) {Minimum uniform error $1/2$};
  \fi
\end{scope}}
\end{tikzpicture}
\endgroup
\caption{Input placement on a fixed mask. The dashed circle marks a position with no assigned input. Its initial activation is zero. (a) With $(x,y,0)$, two masked layers compute the tent function $1-|2y-1|$ exactly. (b) With $(x,0,y)$, every output is monotone in $y$ for fixed $x$. The constant $1/2$ attains the minimum uniform error of $1/2$. The shaded region between the dashed target and the solid constant in (b) shows the pointwise absolute error.}
\label{fig:placement}
\end{figure}

We fix a \emph{mask} of allowed connections before choosing the target and repeat it across layers with independent weights and biases. A \emph{regular} mask of degree $m$ allows $m$ incoming and $m$ outgoing connections per neuron. We count all $mn$ connections, including those with zero weight. The \emph{readout} is an affine function of two prescribed activations in the last hidden layer.

\paragraph{When does pruning preserve universality?}
The minimum width for a dense ReLU network to approximate every continuous scalar function on $[0,1]^d$ uniformly is $d+1$ \citep{hanin2017}. Placing the $d$ inputs at distinct positions leaves one position free. Can it store a partial result while preserving the inputs for later use?

In Figure~\ref{fig:placement}, positions 0 and 1 each read only themselves. Position 2 reads all three. The readout uses positions 1 and 2. In both panels the inputs meet at position 2 in one step.

Starting from $(x,y,0)$, store $r=[2y-1]_+$ at position 2. Since position 1 still holds $y$, we can replace $r$ by $[2y-2r]_+$ to compute the tent function $1-|2y-1|$ exactly.

With $(x,0,y)$, only position 2 depends on $y$. For fixed $x$, its scalar ReLU updates make the output monotone in $y$. The tent function takes values $0,1,0$ at $0,1/2,1$, so the uniform error is at least $1/2$.

The first placement allows us to approximate \emph{every} continuous function of $(x,y)$. Our criterion uses a \emph{perfect matching}, which assigns each neuron a distinct successor along an allowed connection.

\paragraph{How much depth can expansion save?}
We compare a three-regular expander with a ring where each neuron reads itself and its two neighbors. The task is to average $n$ inputs in $[0,1]$, one per neuron. We fix the number of readout positions because a dense readout could average all inputs directly.

\section{Related work}\label{sec:related}

\paragraph{Weight selection after pruning.}
The lottery ticket hypothesis concerns training a subnetwork from its original initialization \citep{frankle2019lottery}. In the strong variant, pruning selects a subnetwork for a given target while the random weights stay fixed \citep{ramanujan2020hidden,malach2020proving,pensia2020optimal}. \citet[Theorem~3]{natale2024} bound the fraction of weights such a ticket retains. In the strong universality condition of \citet[Definition~1]{burkholz2022universal}, one feature map serves a family of targets by varying only the affine readout. Here we fix the mask before choosing the target, then choose weights independently at every layer. All permitted connections count, including those assigned zero weight.

\paragraph{Universality under sparsity constraints.}
\citet{hanin2017} establish the sharp width $d+1$ for dense ReLU networks with scalar output. With zero padding, fully convolutional networks can uniformly approximate continuous maps between tensors of the same spatial shape \citep{hwang2026}. \citet[Theorem~2.2]{gadhikar2023random} embed a given network with high probability in a wider random network with one extra layer. \citet{pham2026} analyze random masks as width grows. Under assumptions on the limiting connection probabilities, they prove approximation with high probability for functions of a fixed number of active inputs. \citet{tyagi2025} assume sufficiently many diagonals and adequate width and depth for networks with diagonal sparsity. Appendix~\ref{app:context} shows how changing just the offsets can change the answer. Theorem~\ref{thm:placement} decides universality for a given finite mask with a matching and prescribed input and readout positions.

\paragraph{Expander attention.}
Exphormer uses expander edges to let every token reach every other token in logarithmic depth \citep[Corollary~4.4]{shirzad2023}. It restricts attention between tokens while allowing dense maps within each token. For a modified Exphormer, \citet[Theorem~E.3]{shirzad2023} prove $L^p$ universality for continuous sequence-to-sequence maps, $1<p<\infty$. They assume positional encodings, self-loops and either a node adjacent to all input nodes or an expander augmented by a Hamiltonian path. Our masks restrict connections between individual scalar neurons. Figure~\ref{fig:placement} shows that moving one input can destroy universality in the uniform norm even when every input can still reach the readout.

\paragraph{Expansion and depth.}
\citet[Theorem~1]{prabhu2018} show that every input can reach every output in logarithmic depth on expanders. Exact averaging in logarithmic time is also classical on de Bruijn graphs \citep{delvenne2009}. \citet{heinrich2002} give the optimal error when an algorithm observes only some coordinates directly. Proposition~\ref{prop:mean} shows that the network attains this same error at every depth by merging paths without double counting. This identifies how many layers are needed for a given readout size. Table~\ref{tab:depth} uses this fact to compare masks of equal degree.

\paragraph{Products with constrained support.}
For symmetric masks with all self-loops, connectivity characterizes generation of all real matrices \citep{tchuente1979}. \citet{kimroush1981} give the general criterion. For a directed Hamiltonian cycle with all loops, \citet{kar2020} obtain $n$ factors for almost all complex transforms. \citet[Theorem~4.10]{ju2026} bound the length for complex tridiagonal factors. Theorem~\ref{thm:main} gives linear depth on the looped cycle for every real matrix, including singular ones. With or without loops, the cycle gives a quadratic bound whenever walks of a common length connect every ordered pair of positions.

\paragraph{From matrix products to networks.}
\citet[Theorem~2.4]{liujiaolim2024} transfer universal approximation through Toeplitz, Hankel or alternating triangular factors. We implement each dense ReLU layer exactly on compact sets using a single prescribed support. Butterfly products \citep{dao2019,dao2020} and optical meshes \citep{clements2016,shen2017} also organize linear maps into stages. Theorem~\ref{thm:mesh} implements the two orthogonal factors of a singular value decomposition on one repeated three-regular expander. Two matchings implement the factors. A third supplies expansion and carries zero weight.

\section{Replacing a dense layer at fixed width}\label{sec:criterion}\label{sec:model}

Write $\relu{z}$ for coordinatewise $\max(z,0)$. For $n\ge2$, let $A\in\{0,1\}^{n\times n}$. Rows index destinations and columns index sources. We use two graphs. The directed graph on $n$ positions has an arc $i\to j$ if $A_{ji}=1$. The bipartite graph has separate copies of the $n$ sources and $n$ destinations, with the same incidence rule.

\begin{definition}[Repeated mask]\label{def:model}
Starting from $h_0=x$, a stack of $T$ transitions computes
$$
 h_{t+1}=\relu{M_t h_t+\beta_t},\qquad 0\le t<T,
$$
where $\supp M_t\subseteq\supp A$ and $\beta_t\in\R^n$.
Permitted entries may vanish. Weights and biases are real and may vary with $t$. The mask \emph{simulates all vector layers} if for every $W\in\R^{n\times n}$ and $b\in\R^n$ there exist $T\ge1$ and such parameters with
$$
 h_T(x)=\relu{Wx+b}\qquad(x\in[0,1]^n).
$$
All $n$ outputs must agree in their assigned positions.
\end{definition}

An input placement or a final scalar readout, when present, is counted separately. A mask is \emph{primitive} if $A^\ell$ is entrywise positive for some $\ell\ge1$. A supported permutation is a permutation matrix $P$ with $\supp P\subseteq\supp A$. Its edges form a perfect matching of the bipartite graph.

\paragraph{Criterion for dense layer simulation.}
The generation criterion of \citet{kimroush1981} specializes to a perfect matching and a positive power of $A$. Indeed the only Boolean products available are powers of $A$, and the Hall condition on a support means it contains a permutation. These two requirements are independent. A cyclic permutation never mixes its coordinates, whereas the matrix with ones in its first row and column and zeros elsewhere has a positive square but no matching for $n>2$.

The same conditions are necessary for ReLU simulation. Take $W=I+\ones\ones^\top$, $b=0$ on the cube. Every output depends on every input, so a realization of depth $T$ requires $A^T>0$. The target is injective. A singular $M_0$ would identify two interior points differing along its kernel. The determinant expansion of $M_0$ therefore gives a matching.

\begin{theorem}[Common depths at fixed width]\label{thm:main}
Let $A$ be primitive and support a permutation. Every real $n\times n$ matrix, including every singular one, is a product of exactly $K$ real matrices supported on $A$. The following choices of $K$ suffice under the indicated assumptions.
\begin{itemize}[leftmargin=*,nosep]
\item $16n^3+2n+2$ in general.
\item $112n^2+21$ if $A$ contains a directed Hamiltonian cycle.
\item $8(n-1)$ if it also has a loop at every vertex.
\end{itemize}
Each such $K$ also suffices for simulating all vector layers on any prescribed compact set.
\end{theorem}

The orders in the last two cases are attained on masks with $n+1$ entries and on cycles with loops, respectively (Section~\ref{sec:costs}). We first give the general construction. Appendix~\ref{app:cycle} proves the cycle bounds by scheduling triangular factors from \citet{fomin1999}.

\paragraph{From factors to ReLU layers.}
Use the positive shift on compact sets from \citet[Section~2.1]{hanin2017}, adjusting the bias at each step to preserve the mask. Write $W=M_{K-1}\cdots M_0$ and $z_{t+1}=M_t z_t$ with $z_0=x$. Choose $s_0=0$, $s_K=b$ and, for $0<t<K$, constant vectors $s_t$ such that $z_t+s_t>0$ throughout the input set. Compactness suffices. With
\begin{equation}\label{eq:offset}
 \beta_t=s_{t+1}-M_t s_t,
\end{equation}
the preactivation at step $t+1$ is $z_{t+1}+s_{t+1}$ whenever $h_t=z_t+s_t$. Induction gives the desired final ReLU.

These offsets can be expensive in precision. For the unit cube and $0<t<K$ one can select each coordinate of $s_t$ as one plus the sum of the absolute values of the negative entries of the corresponding row of $M_{t-1}\cdots M_0$. This gives a direct, finite choice even for singular products.

\begin{figure}[t]
\centering
\begingroup
\begin{tikzpicture}[figfonts,
  x=1pt,y=1pt,>=Stealth,
  every node/.style={font=\sffamily\footnotesize,text=maskInk,inner sep=1pt},
  title/.style={font=\sffamily\bfseries\small},
  ball/.style={circle,minimum size=18pt,inner sep=0pt,draw=maskBlue,
     line width=.75pt,fill=maskBlue!7,font=\sffamily\bfseries\small},
  match/.style={-{Stealth[length=4.6pt]},draw=maskBlue,line width=1pt},
  extra/.style={-{Stealth[length=5pt]},draw=maskTeal,line width=1.5pt},
  phase/.style={circle,inner sep=0pt,minimum size=12.5pt,fill=maskBlue!7},
  active/.style={phase,fill=maskTeal,text=white,font=\sffamily\bfseries\footnotesize},
  paired/.style={{Stealth[length=4pt]}-{Stealth[length=4pt]},
       draw=maskInk!75,line width=.9pt},
  when/.style={pos=.5,fill=white,text=maskTeal,font=\sffamily\bfseries\footnotesize}
]
\node[title] at (54,138) {(a) Physical mask};
\foreach \i/\x/\y in {0/13/96,1/13/24,2/65/24,3/65/96,4/106/60}
  \node[ball] (p\i) at (\x,\y) {\i};
\draw[match] (p0) to[bend right=23] (p1);
\draw[match] (p1) to[bend right=23] (p0);
\draw[match] (p2) -- (p3);
\draw[match] (p3) -- (p4);
\draw[match] (p4) -- (p2);
\draw[extra] (p0) -- (p3);
\draw[extra,maskOrange,dash pattern=on 3pt off 1.7pt] (p2) -- (p1);
\node[text=maskBlue] at (54,-3) {Matching $p=(0\;1)(2\;3\;4)$};
\begin{scope}[shift={(136,0)}]
\node[title] at (96,138) {(b) Logical coordinates over time};
\node at (0,115) {$t$};
\foreach \s/\y in {1/95,0/77,3/51,4/33,2/15}
   \node[font=\sffamily\bfseries\footnotesize] at (0,\y) {\s};
\foreach \t in {0,...,6}{
  \node at (18+27*\t,115) {\t};
  \foreach \s/\y in {1/95,0/77,3/51,4/33,2/15}{
    \ifnum\s<2 \pgfmathtruncatemacro{\val}{mod(6+\s-\t,2)}
    \else \pgfmathtruncatemacro{\val}{2+mod(4+\s-\t,3)} \fi
    \def\circleStyle{phase}
    \ifnum\s=0 \ifnum\t<6 \def\circleStyle{active}\fi\fi
    \ifnum\s=3 \ifnum\t>0 \def\circleStyle{active}\fi\fi
    \node[\circleStyle] (z\t-\s) at (18+27*\t,\y) {\val};
  }
}
\foreach \t in {0,...,5}{
  \pgfmathtruncatemacro{\u}{\t+1}
  \foreach \s/\next in {1/0,0/1,2/3,3/4,4/2}
    \draw[maskBlue!47,line width=.7pt] (z\t-\s) to[out=0,in=180] (z\u-\next);
  \draw[extra] (z\t-0) -- (z\u-3);
}
\node at (96,-3) {Physical positions (rows) and logical indices (circles)};
\end{scope}
\begin{scope}[shift={(354,0)}]
\node[title] at (56,138) {(c) Union graph $U$};
\foreach \i/\x/\y in {0/2/60,1/110/60,2/56/103,3/56/60,4/56/17}
  \node[ball] (u\i) at (\x,\y) {\i};
\foreach \a/\b/\t in {0/2/0,0/3/2,0/4/4,1/2/3,1/3/5,1/4/1}
  \draw[paired] (u\a) -- node[when] {\t} (u\b);
\node at (56,-3) {Edge labels indicate phase $t$};
\end{scope}
\end{tikzpicture}
\endgroup
\caption{One physical edge induces six ordered pairs of logical coordinates. The blue cycles in (a) define the matching $p$. The light blue curves in (b) trace the logical coordinates. At step $t$, the physical edge $0\to3$ induces $p^{-t}(0)\to p^{-(t+1)}(3)$, first $0\to2$, then $1\to4$. The dashed edge $2\to1$ induces the reverse pairs at the same phases. Panel (c) omits self-loops.}
\label{fig:frame}
\end{figure}
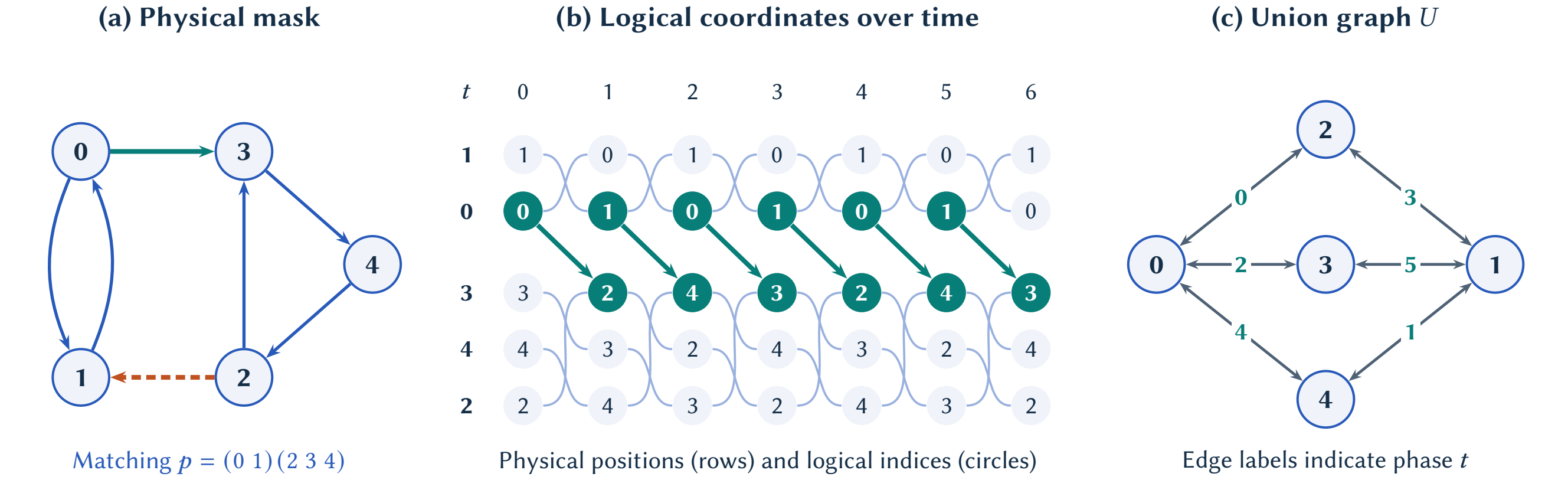
\subsection{Coordinates induced by a perfect matching}\label{sec:frame}

Choose a matching $P$ and write $Pe_i=e_{p(i)}$. At time $t$, logical coordinate $i$ resides at physical position $p^t(i)$. A logical factor $F_t$ is implemented by $M_t=P^{t+1}F_tP^{-t}$, so the logical mask is
\begin{equation}\label{eq:logical}
 B_t=P^{-(t+1)}AP^t .
\end{equation}
Every $B_t$ contains the diagonal. Thus any logical coordinate can retain its value for one step by passing it to its matched successor, even if the physical mask has no self-loops. We call this operation \emph{waiting}.

Let $U$ be the directed union of the supports of all $B_t$, $t\ge0$. Since $B_{\ell-1}\cdots B_0=P^{-\ell}A^\ell$, primitivity implies that $U$ is strongly connected. An arc $u\to v$ in $U$ is available whenever its two endpoints return to the phase witnessing it. If their $p$-cycles have lengths $a$ and $b$, this takes at most $\lcm(a,b)\le n^2$ steps. One can build $U$ by scanning the first $n^2$ masks. The order of the whole permutation can be much larger.

Figure~\ref{fig:frame} follows $p=(0\ 1)(2\ 3\ 4)$ with two extra physical edges. At time zero, $0\to3$ connects logical coordinates $0\to2$. One layer later the same physical edge connects $1\to4$. Since the cycle lengths are coprime, all six pairs occur before the pattern repeats. The edge $2\to1$ supplies the reverse directions. Logical coordinates can wait on the diagonal until the required edge appears.

\subsection{Column elimination without additional storage}\label{sec:pivot}

For a pivot $r$, a column elimination can change many rows. On a vector $z$ the corresponding operation is
\begin{equation}\label{eq:pivot}
 z_v\gets z_v+c_v z_r\quad(v\ne r),\qquad z_r\gets z_r .
\end{equation}
The difficulty is that an intermediate coordinate on a path from $r$ to $v$ already holds a value we must preserve. We subtract its contribution before changing it and add the same multiple of its updated value afterwards. Only the contribution from $r$ remains.

\begin{lemma}\label{lem:pivot}
From any starting phase, \eqref{eq:pivot} can be performed in at most $4n^2$ logical steps supported on the successive masks \eqref{eq:logical}.
\end{lemma}
\begin{proof}
First take $c_v\ne0$ for $v\ne r$ and put $c_r=1$ for forming ratios. Choose a breadth-first directed tree of $U$ rooted at $r$. Execute two passes.
\begin{enumerate}
\item In order from leaves toward the root, for every tree edge $u\to v$ with $u\ne r$, perform
$z_v\gets z_v-(c_v/c_u)z_u$.
\item In order from root toward leaves, for every tree edge $u\to v$, perform
$z_v\gets z_v+(c_v/c_u)z_u$.
\end{enumerate}
In the first pass, each parent is read before it changes. In the second, a child of $r$ receives exactly $c_v z_r$. Every other child reads its parent after the latter has gained $c_u z_r$. The parent's old contribution cancels the subtraction, leaving the required addition.

For example, on the path $r\to u\to v$ with coefficients $2,6$, first subtract $3z_u$ from $z_v$. Add $2z_r$ to $z_u$, then add three times the new $z_u$ to $z_v$. Both updates are now complete. If some coefficients vanish, write the off-root vector as the sum of two entrywise nonzero vectors by subtracting a common nonzero constant outside its set of entries. Two applications suffice.

It remains to bound the length of a pass. Schedule each edge at its first available step after its dependencies finish. A parent may supply several children simultaneously. The receiving rows are distinct and no parent changes while supplying them. Hence the duration is bounded by the largest sum of recurrence times along a branch of the tree.

Each branch is a shortest directed path. Fix ordered cycles $C,D$ of lengths $a,b$ and let $g=\gcd(a,b)$. Among the path edges from $C$ to $D$, no two tails have the same index modulo $g$ in cycle $C$. Otherwise some power of $p$ with exponent divisible by $b$ carries the later tail to the earlier one while fixing its head. The union $U$ is invariant under simultaneous application of $p$ to both endpoints, by periodicity of \eqref{eq:logical}. This would give a shortcut. The ordered cycle pair therefore costs at most $g\lcm(a,b)=ab$ steps. Summing over all ordered cycle pairs gives $n^2$. At most four passes prove the claim.
\end{proof}

\begin{proof}[General bound in Theorem~\ref{thm:main}]
An invertible matrix reduces to the identity by Gauss--Jordan elimination. At a zero pivot first add a row from below with a nonzero entry in the pivot column. Scale the pivot row and clear its column in all other rows. Each pivot uses at most two operations \eqref{eq:pivot} and one diagonal scaling. To form the original matrix, use their inverses in reverse order, scheduling each inverse afresh at its actual phase. This costs at most $n(8n^2+1)$ steps by Lemma~\ref{lem:pivot}.

A rank-$s$ target factors as $V\,\mathrm{diag}(I_s,0)\,V'$ with $V,V'$ invertible, by choosing bases adapted to its image and kernel. This includes the zero matrix. Two invertible factors and a diagonal projection cost at most $K-1$ steps.

Fix $K$ before computing any factors. Apply this procedure to $P^{-K}W$, padding to length $K$ with logical identities. Then the physical product is
$$
 M_{K-1}\cdots M_0=P^K F_{K-1}\cdots F_0=W.
$$
In particular no output permutation remains, and the depth is independent of the target. Equation~\eqref{eq:offset} finishes the compact-domain construction.
\end{proof}

\paragraph{Depth bound for a Hamiltonian cycle.}
Suppose $P$ is a directed Hamiltonian cycle. In the moving coordinates, $U$ is a circulant graph. Every arc recurs within $n$ steps. Along a directed path visiting all vertices, a triangular factorization of \citet[Theorem~4.4]{fomin1999} yields lower unitriangular operations in $O(n)$ rounds of disjoint additions. The challenge is to perform operations in the other direction. We find two paths visiting the same two blocks of vertices in opposite orders. This permits additions across the cut in either direction, enough to reverse an entire path. Appendix~\ref{app:cycle} gives the schedule and explains why its factors can always be chosen real.

If every vertex also has a loop, one can alternate lower and upper bidiagonal factors by advancing the coordinate frame only on upper steps. This gives the last bound by adapting the bidiagonal factorizations of \citet{ye2017}.

\section{Scalar universality and input placement}\label{sec:scalar}

We now return to the initially free position in Figure~\ref{fig:placement}. For $1\le d\le n$, a scalar network on the repeated mask starts by placing $x\in[0,1]^d$ in $d$ prescribed distinct positions, with zeros elsewhere. After the masked transitions, it reads two prescribed distinct positions by an affine map. These positions are fixed independently of the target. Let $\mathcal F_{A,d}$ be the resulting class with arbitrary finite depth, and let $\mathcal D_{n,d}$ be the class of fully connected layered ReLU networks without skip connections, of hidden width at most $n$ and affine scalar output.

\begin{corollary}[No loss of hidden width]\label{cor:scalar}
If $A$ is primitive and supports a permutation and $d\le n$, then $\mathcal F_{A,d}=\mathcal D_{n,d}$. This class is dense in $C([0,1]^d)$ in the uniform norm exactly when $n\ge d+1$.
\end{corollary}
\begin{proof}
Pad all hidden layers to width $n$ with zeros, and adjust the first matrix to the input placement. Each hidden layer acts on a compact set by continuity, so Theorem~\ref{thm:main} applies successively. To implement $a^\top h+c$, append one vector layer with rows $a^\top,-a^\top$ at the prescribed positions and zeros elsewhere. Subtract their ReLU outputs and add $c$. Conversely all masked transitions are admissible dense layers, and input placement is a ReLU layer on the cube. The uniform approximation statement now follows from the scalar minimum-width theorem of \citet[Theorem~1]{hanin2017}.
\end{proof}

An $m$-regular mask has $m$ ones in each row and column. For $m>0$ put $\bar A=A/m$, $J=\ones\ones^\top/n$ and $\rho=\sigma_2(\bar A)=\|\bar A-J\|_2$. We call $1-\rho$ the \emph{spectral gap}. For a family of regular expanders, this gap stays bounded away from zero as the width grows. Regularity gives a perfect matching by Hall's theorem, since counting incident edges gives at least $|S|$ neighbors for each set of sources $S$. If the bipartite graph is connected, $\rho<1$. Indeed equality in the Euclidean contraction by row averaging requires a vector constant on each row's neighbors, hence constant throughout. Double stochasticity gives
\begin{equation}\label{eq:mix}
 \|\bar A^t-J\|_2=\|(\bar A-J)^t\|_2\le\rho^t.
\end{equation}
As soon as $\rho^t<1/n$, every entry of $\bar A^t$ is positive. Every connected regular bipartite mask therefore qualifies for Corollary~\ref{cor:scalar}. This includes connected Ramanujan masks and connected samples from regular graph models. A uniform gap guarantees in addition that every input can reach every output in $O(\log n)$ steps.

\begin{proposition}[Minimum regular degree and sharp width]\label{prop:min-degree}
Among families of regular masks of unbounded width with a uniform spectral gap, the smallest possible fixed degree is three. The masks $A_*$ of Theorem~\ref{thm:mesh}, defined for $n=2^a\ge16$, attain this degree. For $1\le d\le n$, the class $\mathcal F_{A_*,d}$ is uniformly dense in $C([0,1]^d)$ if and only if $n\ge d+1$. This holds for every input placement and every prescribed pair of readout positions.
\end{proposition}
\begin{proof}
A degree-one mask is a permutation, so its gap is zero. The bipartite graph of a two-regular mask is a union of cycles. If there is more than one component, the top singular value has multiplicity at least two. Otherwise row and column permutations put the mask in the form $I+S$ for an $n$-cycle $S$. Fourier diagonalization gives normalized singular values $|\cos(\pi j/n)|$, $0\le j<n$. The gap $1-\cos(\pi/n)$ tends to zero.

Theorem~\ref{thm:mesh} constructs three-regular masks with a gap bounded below independently of $n$. By~\eqref{eq:mix} each mask is primitive, and regularity gives a perfect matching. Corollary~\ref{cor:scalar} therefore gives the sharp width threshold.
\end{proof}

For $d=n-1$ the construction attains both minima with $3(d+1)$ permitted connections per hidden transition. This count excludes biases, input placement and the readout. If we require only universality, the two-regular mask $I+S$ also satisfies Corollary~\ref{cor:scalar}, since it contains the identity and $(I+S)^{n-1}$ is positive.

\subsection{Necessary and sufficient condition for scalar universality}

The vector criterion asks for much more than scalar approximation. We now allow \emph{any} mask with a perfect matching, including reducible masks with one-way connections. Let $I_0$ be the $d$ input positions and $O$ the two readout positions. Use the union $U$ in Section~\ref{sec:frame}. All reachability relations allow paths of length zero. Define
\begin{align*}
 R&=\{v:p^t(v)\in O\text{ for some } t\ge0\},\\
 D&=\{v:\ i\leadsto v\text{ for all }i\in I_0,\ 
                         v\leadsto R\text{ in } U\}.
\end{align*}
Thus $R$ contains registers that can be read by waiting. The set $D$ contains those that can gather all inputs and send a value to a readable register.

\begin{theorem}[Scalar universality]\label{thm:placement}
Fix $1\le d\le n$ and a mask $A$ supporting a permutation. Then $\mathcal F_{A,d}$ is uniformly dense in $C([0,1]^d)$ if and only if
$$
                     D\setminus I_0\ne\varnothing .
$$
One can use any supported permutation to perform this test.
\end{theorem}

For the identity matching in Figure~\ref{fig:placement}, $D=\{2\}$ in both panels. Position 2 is initially free only in (a). Neither placement allows arbitrary dense layers, since position 0 can never read position 1.

\begin{proof}
\emph{Necessity.} There are two ways the test can fail. If $D$ is empty, no readable position can depend on all inputs. If $D$ is nonempty but every position in it holds an input initially, a suitable restriction of the inputs reduces the problem to the dense minimum-width lower bound.

First suppose $D$ is empty. Each readout term then omits an input. Use the full anchored difference \citep[Example~2.3]{kuo2010}, normalized as
$$
 \Lambda(f)=2^{-d}\sum_{x\in\{0,1\}^d}f(x)
                    \prod_{i=1}^d(2x_i-1).
$$
It annihilates each such term and any constant. It has norm one and equals one on $\prod_i(2x_i-1)$. Thus the uniform approximation error for this target is at least one.

Suppose instead $\varnothing\ne D\subseteq I_0$. Fix the inputs outside $D$ at zero. Any register reachable from $D$ that can still influence a readout belongs to $D$, by concatenating paths. Consequently any outside signals entering $D$ are constant on this slice. They can be absorbed into the biases. The same applies to the readout terms outside $D$. In logical coordinates this restricts the network to width $|D|$ on $|D|$ free variables. By the minimum-width lower bound of \citet[Theorem~1]{hanin2017} the restricted class cannot uniformly approximate all continuous functions there. Every such function extends to the original cube by ignoring the other coordinates.

\emph{Sufficiency.} Choose $v\in D\setminus I_0$. It starts at zero. Given a directed path in $U$ from $i$ to $v$, we can add an arbitrary multiple of register $i$ to $v$ while restoring all other registers. Indeed, use the two passes in Lemma~\ref{lem:pivot} on just the simple path, with root $i$ and only the final desired coefficient nonzero. Writing the coefficient vector as a sum of two vectors with no zero entries handles the intermediate positions whose net change must be zero. Each required arc recurs. This uses only reachability along the path.

By \citet[Proposition~3]{hanin2017}, expressions formed by starting with an affine function and repeatedly taking the maximum or minimum with a new affine function are uniformly dense on the cube. Adapt their Proposition~2 to one initially free register by storing the current expression as $g(x)=\ell_0(x)+\delta h_v$, where $\delta\in\{-1,1\}$ and $h_v\ge0$. Initially $\ell_0$ is the first affine function. To take a maximum with $\ell$, let $s=1$. For a minimum let $s=-1$. Perform the update
$$
 h_v\gets\relu{s(\ell_0(x)-\ell(x)+\delta h_v)} .
$$
The new expression is $\ell(x)+s h_v$. This operation requires one diagonal scaling, one path addition per input and a final bias at $v$. Apply the offset argument of \eqref{eq:offset} in logical coordinates to the signed intermediate factors. Its last ReLU restores every other nonnegative register. In particular the original inputs remain available for the next comparison. Physical biases at transition $t$ are obtained by applying $P^{t+1}$ to logical biases, since a permutation commutes with ReLU.

Finally compute $\relu{g+B}$ in the same register with $B>\sup|g|$. Send this nonnegative value along a path to $R$, copying through the intervening waits. At the next available readout phase select this coordinate, give the other weight zero and subtract $B$ in the output bias. This realizes the chosen expression exactly. Both directions hold for any choice of matching.
\end{proof}

\paragraph{Cost of a scalar expression.}
For an expression with $s$ affine pieces in the above sequence, at most $s(4dn^2+2)+n^2+n$ masked transitions suffice. Take shortest paths for the additions. The recurrence argument of Lemma~\ref{lem:pivot} bounds each by $4n^2$ steps. The two extra steps allow the scaling and the final bias. There are $s-1$ comparisons and one final shift. The last shortest path costs at most $n^2$ steps, followed by at most $n$ waits for the readout. This bound depends on the supplied expression. Section~\ref{sec:rates} gives a separate construction that starts with the desired accuracy.

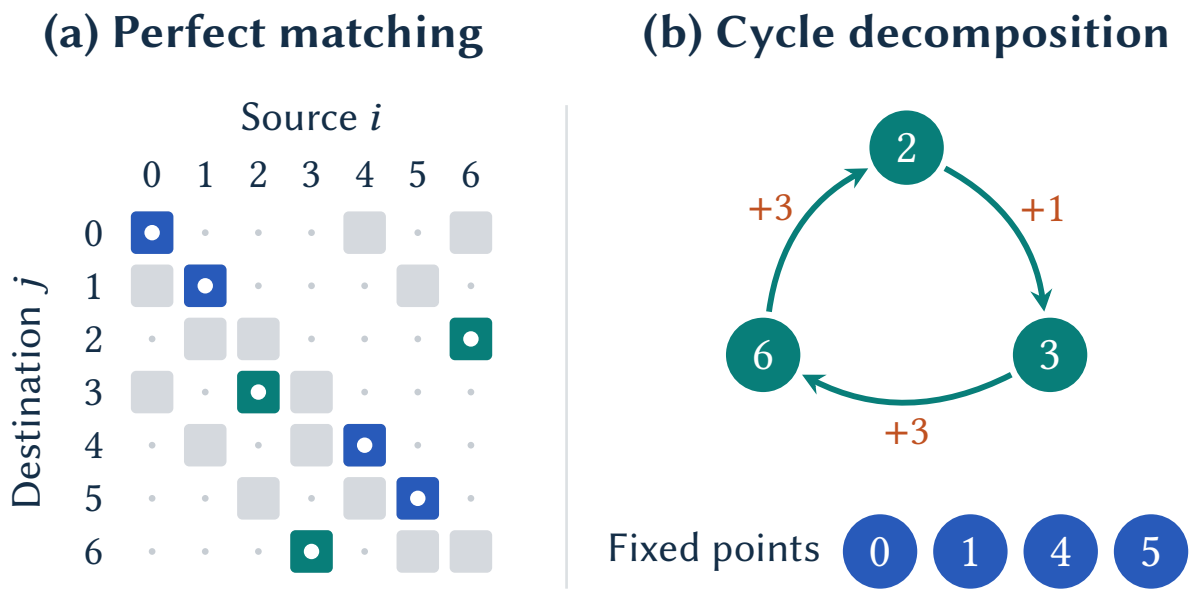
\begin{figure}[t]
\centering
\begingroup
\begin{tikzpicture}[figfonts,
  x=1pt,y=1pt, text=maskInk, every node/.style={inner sep=0pt},
  title/.style={font=\small\sffamily\bfseries},
  tick/.style={font=\footnotesize\sffamily},
  vertex/.style={circle,minimum size=14pt,fill=#1,text=white,font=\small},
  route/.style={-{Stealth[length=4.1pt,width=4.1pt]},draw=maskTeal,
                line width=1.1pt,shorten >=1pt,shorten <=1pt},
  unit/.style={tick,text=maskOrange}
]
\node[title] at (53,110) {(a) Perfect matching};
\node[title] at (174,110) {(b) Cycle decomposition};
\node[tick] at (62,95) {Source $i$};
\node[tick,rotate=90] at (9,43) {Destination $j$};
\foreach \i in {0,...,6}{
  \node[tick] at (32+10*\i,84) {$\i$};
  \node[tick] at (21,73-10*\i) {$\i$};
  \foreach \j in {0,...,6}{
    \fill[maskInk!24] (32+10*\i,73-10*\j) circle (.63pt);
  }
  \foreach \step in {0,1,3}{
    \pgfmathtruncatemacro{\j}{mod(\i+\step,7)}
    \fill[maskInk!18,rounded corners=1pt] (32+10*\i,73-10*\j)
      ++(-4,-4) rectangle ++(8,8);
  }
}
\foreach \i/\j/\col in {0/0/maskBlue,1/1/maskBlue,2/3/maskTeal,3/6/maskTeal,
                         4/4/maskBlue,5/5/maskBlue,6/2/maskTeal}{
  \fill[\col,rounded corners=1pt] (32+10*\i,73-10*\j)
    ++(-4,-4) rectangle ++(8,8);
  \fill[white] (32+10*\i,73-10*\j) circle (1.45pt);
}
\draw[maskInk!15,line width=.5pt] (110,6)--(110,97);
\node[vertex=maskTeal] (p2) at (174,89) {$2$};
\node[vertex=maskTeal] (p3) at (201,50) {$3$};
\node[vertex=maskTeal] (p6) at (147,50) {$6$};
\draw[route] (p2) to[bend left=27] node[unit,above right=1pt] {$+1$} (p3);
\draw[route] (p3) to[bend left=27] node[unit,below=2.5pt] {$+3$} (p6);
\draw[route] (p6) to[bend left=27] node[unit,above left=1pt] {$+3$} (p2);
\node[tick,anchor=east] at (158,13) {Fixed points};
\foreach \k [count=\idx from 0] in {0,1,4,5}
  \node[vertex=maskBlue] at (169+17*\idx,13) {$\k$};
\end{tikzpicture}
\endgroup
\caption{The Heawood mask of Example~\ref{prop:fano}. (a) Squares indicate
the allowed offsets $0,1,3$ modulo seven. White dots identify one of the $24$
perfect matchings. (b) This matching is an even permutation with one three-cycle
and four fixed points. All matchings have the same sign \citep[Theorem~2.2]{funk2003},
so every composition is even.}
\label{fig:heawood}
\end{figure}
\begin{figure}[t]
\centering
\begingroup
\begin{tikzpicture}[figfonts,
  x=1pt,y=1pt,text=maskInk,font=\sffamily\small,
  every node/.append style={inner sep=0pt},
  head/.style={anchor=west,font=\sffamily\bfseries},
  swapcell/.style={circle,draw=maskInk!58,fill=maskInk!5,minimum size=20pt,
              line width=.7pt,font=\sffamily\bfseries},
  value/.style={minimum height=19pt,minimum width=22pt,inner xsep=4.5pt,
                font=\normalsize,rounded corners=5pt,draw=maskInk!26,
                line width=.6pt,fill=maskInk!4},
  token/.style={circle,minimum size=21pt,font=\normalsize,
                fill=#1,text=white},
  arrow/.style={-{Stealth[length=4pt,width=4pt]},shorten >=1.2pt,
                shorten <=1.2pt,draw=maskInk!75,line width=.86pt},
  subtract/.style={arrow,draw=maskOrange,dash pattern=on 3pt off 1.7pt,
                   line width=1.15pt},
  bridge/.style={preaction={draw=white,line width=4pt,-,solid}},
  sign/.style={text=maskOrange,font=\small,fill=white},
]
\node[head] at (53,145) [anchor=center] {(a)\enspace Restricted mask};
\fill[maskTeal!5] (53,95) -- (84,34) -- (22,34) -- cycle;
\node[swapcell] (p0) at (53,95) {0};
\node[swapcell] (p1) at (84,34) {1};
\node[swapcell] (p4) at (22,34) {4};
\draw[arrow,draw=maskTeal] (p0) -- (p1);
\draw[arrow,draw=maskTeal] (p1) -- (p4);
\draw[arrow,draw=maskTeal] (p4) -- (p0);
\foreach \v/\angle in {0/90,1/-30,4/210}
  \draw[arrow,draw=maskTeal] (p\v.\angle+32)
       to[out=\angle+40,in=\angle-40,looseness=4.6] (p\v.\angle-32);

\node[head] at (125,145) {(b)\enspace Transposition in four masked layers};
\draw[arrow] (355,145) -- (380,145);
\node[anchor=west] at (384,145) {$+1$};
\draw[subtract] (416,145) -- (441,145);
\node[anchor=west] at (445,145) {$-1$};
\foreach \x/\title in {158/Input,233/Layer 1,308/Layer 2,383/Layer 3,458/Layer 4}
  \node at (\x,118) {\title};
\foreach \y/\id in {94/0,54/1,14/4}
  \node[font=\sffamily\bfseries] at (129,\y) {\id};
\node[token=maskTeal] (a0) at (158,94) {$a$};
\node[token=maskBlue] (b0) at (158,54) {$b$};
\node[token=maskInk]  (c0) at (158,14) {$c$};
\foreach \i/\x/\u/\v/\w in {
    1/233/{a+c}/{a+b}/{c},
    2/308/{a+c}/{a+b}/{a+b+c},
    3/383/{b}/{a+b}/{c}}
  {
    \node[value] (a\i) at (\x,94) {$\u$};
    \node[value] (b\i) at (\x,54) {$\v$};
    \node[value] (c\i) at (\x,14) {$\w$};
  }
\node[token=maskBlue] (a4) at (458,94) {$b$};
\node[token=maskTeal] (b4) at (458,54) {$a$};
\node[token=maskInk]  (c4) at (458,14) {$c$};

\foreach \i/\j in {0/1,1/2,2/3,3/4}{
  \draw[arrow] (b\i) -- (b\j);
  \draw[arrow] (c\i) -- (c\j);
  \ifnum\i=2
    \draw[subtract] (a\i) -- (a\j);
  \else
    \draw[arrow] (a\i) -- (a\j);
  \fi
}
\draw[arrow] (a0) -- (b1);
\draw[arrow,bridge] (c0) -- (a1);
\draw[arrow] (b1) -- (c2);
\draw[subtract] (b2) -- (c3);
\draw[arrow,bridge] (c2) -- (a3);
\draw[subtract] (a3) -- (b4);
\node[sign] at (348,101) {$-1$};
\node[sign] at (357,38) {$-1$};
\node[sign] at (426,81) {$-1$};
\end{tikzpicture}
\endgroup
\caption{Transposition of positions 0 and 1 on the Heawood mask. (a) The Heawood mask restricted to positions $0,1,4$. (b) Each row tracks one position. The first two layers form sums. The third recovers $b$ and $c$ by subtraction, and the fourth recovers $a$. All displayed values are nonnegative for $a,b,c\ge0$. The other four activations remain unchanged.}
\label{fig:swap}
\end{figure}
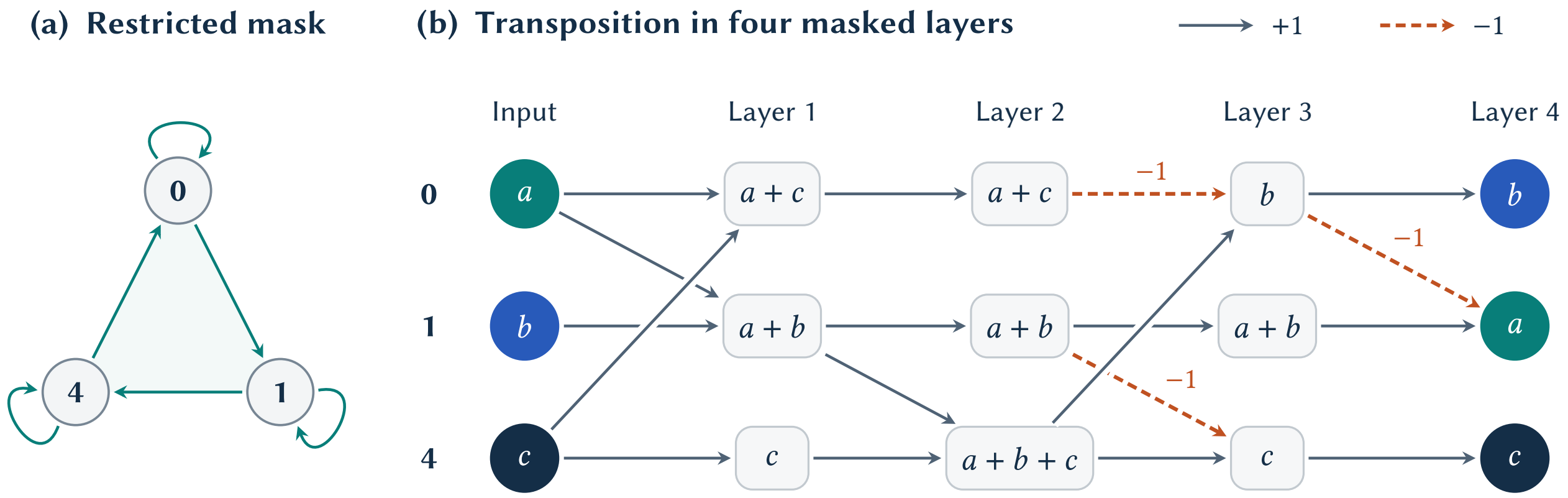
\paragraph{Equivalent criterion in physical coordinates.}
Equivalently, some $v\notin I_0$ can reach a readout in the physical graph, and for some common $t\ge1$,
\begin{equation}\label{eq:returns}
        (A^t)_{vi}>0\qquad (i\in I_0\cup\{v\}).
\end{equation}
Indeed, logical paths to $v$ can be scheduled separately, using diagonal waits until a common multiple of the order of $p$. This gives \eqref{eq:returns}. A logical path to $R$ can likewise be scheduled and followed by a wait. Conversely, \eqref{eq:returns} gives logical paths from all these indices to $p^{-t}(v)$. The path from $v$ itself can be shifted repeatedly by $p^{-t}$, an automorphism of $U$, until it returns to $v$. Thus every input reaches $v$ in $U$. A physical path from $v$ to $O$ ends logically in $R$. For computation, forming $U$ from at most $n^2$ phases avoids waiting for a full permutation period.

\paragraph{Regular masks.}
If $A$ is regular, each $B_t$ is a union of perfect matchings by iterated application of Hall's theorem. Each arc of $U$ therefore lies on a directed cycle, so strong components are isolated. In this case all inputs must belong to one component of size at least $d+1$, with at least one register in $R$. For the mask with zero diagonal blocks and two all-ones $3\times3$ off-diagonal blocks, the components in moving coordinates are the two halves. With two inputs, placing both in one half permits uniform approximation with any readout pair. Splitting the inputs between halves gives the mixed-difference obstruction above.

\section{Depth advantages of expansion}\label{sec:costs}

\subsection{A limitation of vertex-disjoint routing}

\begin{example}[Heawood routing obstruction]\label{prop:fano}
On seven positions let $B$ allow $i$ to send to $i,i+1,i+3$ modulo seven. Can we swap the first two values while preserving the other five? The six nonzero differences of $\{0,1,3\}$ are distinct modulo seven. Thus $B$ is a Fano plane incidence matrix, with $BB^\top=2I+\ones\ones^\top$. Its normalized second singular value $\sqrt{2}/3$ meets the Ramanujan bound. Its bipartite graph is the Heawood graph, whose perfect matchings have a common sign \citep[Theorem~2.2]{funk2003}. The identity is supported, so all are even. Figure~\ref{fig:heawood} shows one such matching. Seven disjoint paths compose these matchings and can never swap just two values. Figure~\ref{fig:swap} performs the odd swap in four steps by storing sums and recovering their terms by subtraction.
\end{example}

\subsection{Approximating the mean at fixed degree}\label{sec:mean}

Expansion gives logarithmic depth for all-pairs reachability \citep[Theorem~1]{prabhu2018}. How many inputs must reach the readout to meet a given error tolerance?

Place one input at each of the $n$ positions and fix a mask $A$. For the mean, we allow the readout to use any prescribed set $O$ of $k$ positions, $1\le k\le n$. After $t\ge0$ masked transitions the scalar output is
$$
 F(x)=b+\sum_{j\in O} a_j h_{t,j}(x).
$$
The coefficients and bias are free. Section~\ref{sec:scalar} uses $k=2$. Let $r_t$ count the distinct inputs visible to the readout,
$$
 r_t=\big|\{i:(A^t)_{ji}>0\text{ for some }j\in O\}\big|.
$$
An input reaching several positions counts once. Without self-loops a shorter path need not extend to length $t$.

Given $r<n$ coordinates of $x\in[0,1]^n$, the optimal worst-case error for the mean is $(n-r)/(2n)$. This follows by rescaling the $p=\infty$ case of the deterministic summation bound of \citet{heinrich2002} from $[-1,1]^n$. For $r=n$ the mean is known exactly. Can the network attain this error when the readout sees the $r_t$ inputs only through those $k$ neurons?

\begin{proposition}[Depth separation for the mean]\label{prop:mean}
For $f_n(x)=n^{-1}\sum_{i=1}^n x_i$ on $[0,1]^n$, the best uniform error over all networks $F$ with this mask and readout at depth $t$ is
$$
  \min_F \|f_n-F\|_\infty=\frac{n-r_t}{2n}.
$$
Fix $k\ge1$ and $0\le\varepsilon<1/2$ independently of $n$. The minimum depth for error at most $\varepsilon$ is $\Theta(n)$ on the three-regular ring and $\Theta(\log n)$ on any three-regular family with a uniform spectral gap, uniformly over all choices of the $k$ positions.
\end{proposition}
\begin{proof}
Hold the visible inputs fixed. Changing all unseen inputs from zero to one leaves $F$ unchanged and shifts $f_n$ by $(n-r_t)/n$. The larger error is at least half that difference.

To attain the bound, keep all ancestors of the positions in $O$ in the layered graph. Give each earlier ancestor exactly one successor that leads to a readout. Each neuron adds its selected incoming values. ReLU preserves these nonnegative sums. Paths may merge, but each visible input contributes exactly once to the sum over $O$. Set $a_j=1/n$ and $b=(n-r_t)/(2n)$, assigning each unseen input the midpoint $1/2$.

Thus a network can attain error at most $\varepsilon$ exactly when $r_t\ge n(1-2\varepsilon)$. On the ring $I+S+S^{-1}$ with cyclic shift $S$, each position sees at most $2t+1$ inputs. Hence
$$
 k(2t+1)\ge n(1-2\varepsilon),\qquad
 t\ge \frac{n(1-2\varepsilon)}{2k}-\frac12 .
$$
For fixed $k$ and $\varepsilon<1/2$ this is a linear lower bound. One position sees all inputs after $\lfloor n/2\rfloor$ steps.

At degree three, $r_t\le k\,3^t$, so $k\,3^t\ge n(1-2\varepsilon)$ forces logarithmic depth for fixed $k$ and $\varepsilon<1/2$. A uniform gap gives $A^t>0$ in $O(\log n)$ steps by~\eqref{eq:mix}. At that depth even one position can collect every input, giving the mean exactly.
\end{proof}

An exact sum at neuron $j$ is possible at depth $t$ precisely when row $j$ of $A^t$ is positive. A missing ancestor precludes the sum, and the proof above gives the construction. On the ring the farthest input lies $\lfloor n/2\rfloor$ steps away.

\paragraph{Readout size as a function of width.}
On the ring, a gap of $g$ edges between successive readout positions leaves $\relu{g-(2t+1)}$ inputs unseen in that gap. If the gaps differ by at most one, the readout sees $r_t=\min\{n,k(2t+1)\}$ inputs. For example, $k=\lfloor\sqrt n\rfloor$ positions spaced this way reduce the depth for the exact mean to $\Theta(\sqrt n)$.

A dense readout ($k=n$) can average the inputs directly at $t=0$. Even if we require hidden layers, both the ring and the expander can pass all inputs forward along a perfect matching. This only permutes the inputs and leaves their mean unchanged.

\paragraph{Depth comparison at width 2,048.}
On $n=2^a$ positions the two-regular shuffle sends a binary label $(b,u)$ to $(u,0)$ or $(u,1)$. This is the binary de Bruijn graph. Averaging the two incoming values at each step gives the exact mean at every position after $a$ steps \citep{delvenne2009}. Indeed, there is exactly one length-$a$ path between any ordered pair, obtained by appending the destination bits. The three-regular expander $A'_n$ of Proposition~\ref{prop:shuffle} contains this shuffle. At $n=2048$ it therefore computes the mean exactly in 11 steps. For the ring, substituting $k=2$ and $\varepsilon=1/4$ gives $t\ge255.5$, so at least 256 steps are needed.

\paragraph{Exact averaging without a spectral gap.}
The shuffle also admits a three-regular completion with zero gap. Its bipartite graph consists of $n/2$ disjoint two-by-two switches. For $n\ge8$, pair up the switches and add a matching from the inputs of each switch to the outputs of its partner. The bipartite graph remains disconnected, yet all shuffle paths survive. Thus a three-regular mask can support logarithmic-depth summation even with zero spectral gap.

\subsection{Exact simulation of a dense layer}

We adapt the rescaling argument of \citet[Theorem~7.1]{grigsby2025} to a fixed support. Full rank also lets us discard all biases in the dimension count.

\begin{proposition}[Dimension lower bound]\label{thm:lower}
For a fixed mask with at most $mn$ allowed entries, $m>1$, simulation of all vector layers at width $n$ in at most $T$ transitions requires
$$
 T\ \ge\ (n-1)/(m-1).
$$
\end{proposition}
\begin{proof}
Consider the open set of invertible matrices with strictly positive entries and zero target bias. On the interior of the cube the target Jacobian is the full-rank matrix $W$. A realizing ReLU network has a full-dimensional open region on which the signs of all preactivations are fixed, allowing identically zero preactivations as a separate case. There the Jacobian is a product of weight matrices and diagonal activation indicators. Full rank forces every indicator to be one. Thus $W$ itself factors into invertible supported matrices.

For a product of length $t$, normalize a nonzero pivot in each row of each of the first $t-1$ factors to one. Multiply on the left by a diagonal matrix and absorb its inverse on the right of the next factor. This algebraic normalization preserves supports. For a fixed choice of pivots, the products belong to a polynomial image of dimension at most
$mnt-n(t-1)=n((m-1)t+1)$.
If this is below $n^2$ the image has measure zero, since the map is Lipschitz on each bounded box. The finite union over pivot choices and lengths $t\le T$ cannot cover the target open set.
\end{proof}

\paragraph{Sharp orders for sparse cycles.}
For any primitive mask with a matching and exactly $n+1$ entries, set $m=1+1/n$. The lower bound is $n(n-1)$. The matching must be a single cycle, since one extra edge cannot strongly connect two or more permutation cycles. Theorem~\ref{thm:main} thus gives worst-case depth $\Theta(n^2)$ for \emph{every} such mask. For example, the Wielandt graph on $n\ge3$ positions is a cyclic shift plus $n-1\to1$. Its first positive power is $(n-1)^2+1$ \citep{kim2012}, strictly below the dimension bound. A cycle with all loops and no other edges has $m=2$, giving $n-1$ as a lower bound and hence order $\Theta(n)$.

\begin{theorem}[Linear depth on a three-regular expander]\label{thm:mesh}
For each power of two $n\ge16$ there is a binary three-regular $A_*$, independent of $W,b$, with
$$
 \sigma_2(A_*/3)^2\le 1-\frac{4\gamma}{9(\gamma+16)},
 \qquad \gamma=4-2\sqrt3 ,
$$
on which $2n$ width-$n$ transitions implement $\relu{Wx+b}$ on any prescribed compact set.
\end{theorem}

\paragraph{Construction.}
Let $X$ exchange adjacent pairs $(2k,2k+1)$ for $0\le k<n/2$. Set $A_*=S(I+X)+Q$. In the coordinates following $S$, the first two connections permit arbitrary two-by-two blocks on alternating adjacent pairs. We specialize the rectangular mesh of \citet{clements2016} to real orthogonal matrices, obtaining $n$ such stages per matrix. In a singular value decomposition $W=U\Sigma V^\top$, use meshes for $V^\top$ then $U$, absorbing $\Sigma$ into the first stage of the second mesh. Since $S^{2n}=I$, the output order is restored.

The third permutation $Q$ links the pairs along an oriented four-regular expander. It supplies the spectral gap and carries zero weight in the factorization (Appendix~\ref{app:mesh}).

\paragraph{Depth comparison by task.}
Table~\ref{tab:depth} compares the ring $I+S+S^{-1}$ with the expander $A_*$ of Theorem~\ref{thm:mesh}. They realize the same scalar functions at unrestricted depth by Corollary~\ref{cor:scalar}. For the mean with fixed $k$, the ratio of their minimum depths is $\Theta(n/\log n)$ by Proposition~\ref{prop:mean}. A dense layer also needs to specify $n^2$ independent coefficients. Proposition~\ref{thm:lower} therefore requires at least $(n-1)/2$ steps on either mask in the worst case. The ring contains $I+S$, so $8(n-1)$ steps suffice by Theorem~\ref{thm:main}. On $A_*$, $2n$ suffice.

\begin{table}[!hb]
\caption{Minimum number of masked transitions at width $n=2^a\ge16$. Each mask allows $4n$ parameters per transition, including biases. For the mean, the affine readout uses $k$ prescribed positions and the uniform error tolerance $0\le\varepsilon<1/2$ is fixed. The first row keeps $k$ fixed as $n$ grows. Placement and readout are excluded from the count.}
\label{tab:depth}
\centering\small
\begin{tabular*}{\columnwidth}{@{\extracolsep{\fill}}lcc@{}}
\toprule
Task & Ring & Expander $A_*$\\
\midrule
\textbf{Mean approximation (fixed $k$)} & $\Theta(n)$ & $\Theta(\log n)$\\
Mean with a dense readout ($k=n$) & $0$ & $0$\\
Exact sum at a prescribed neuron & $\lfloor n/2\rfloor$ & $\Theta(\log n)$\\
Dense layer simulation (worst case) & $\Theta(n)$ & $\Theta(n)$\\
\bottomrule
\end{tabular*}
\end{table}

\paragraph{Parameter counts.}
At $n=1024$ the lower bound is 512 steps. The mesh takes 2,048 steps with $4n$ slots each, including biases. This gives $8{,}388{,}608$ slots versus $1{,}049{,}600$ for a dense layer, excluding placement and readout.
\begin{figure}[t]
\centering
\begingroup
\definecolor{pool}{HTML}{59BEBB}
\definecolor{deep}{HTML}{19477C}
\definecolor{foam}{HTML}{DCF6E1}
\begin{tikzpicture}[figfonts,
  x=1pt,y=1pt,line join=round,line cap=round,
  every node/.style={inner sep=1pt,text=maskInk,font=\sffamily\footnotesize},
  title/.style={font=\sffamily\small\bfseries},
  wire/.style={draw=maskInk!35,line width=.4pt},
  mesh/.style={draw=maskInk!75,line width=.42pt},
  sample/.style={circle,fill=white,draw=maskInk,line width=.55pt,inner sep=0pt,
                 minimum size=3.1pt},
  cut/.style={maskOrange,line width=1.45pt,preaction={draw=white,line width=2.45pt}},
  peak/.style={circle,fill=maskOrange,draw=white,line width=.6pt,inner sep=0pt,minimum size=5pt}]
\node[title] at (61,133) {(a) Nodal basis function};
\node[title] at (229,133) {(b) Weighted sum of 25 basis functions};
\node[title] at (410,133) {(c) Cross-section at $x_2=11/16$};
\begin{scope}[shift={(49,25)},x={(17.5pt,6.5pt)},y={(-12pt,9pt)},z={(0pt,47pt)}]
  \fill[maskBlue!4] (0,0,0) -- (4,0,0) -- (4,4,0) -- (0,4,0) -- cycle;
  \foreach \i in {0,...,4}{
    \draw[wire] (\i,0,0) -- (\i,4,0) (0,\i,0) -- (4,\i,0);
    \foreach \j in {0,...,4} {
      \ifnum\i<4 \ifnum\j<4
        \draw[wire] (\i,\j,0) -- (\i+1,\j+1,0);
      \fi\fi
      \fill[maskInk!70] (\i,\j,0) circle (1pt);
    }
  }
  \coordinate (top) at (2,2,1);
  \foreach \a/\b/\c/\d/\clr in {2/3/3/3/maskTeal,3/2/3/3/deep,
            1/2/2/3/deep,2/1/3/2/foam,1/1/2/1/pool,1/2/1/1/deep!65!pool}{
    \path[mesh,fill=\clr] (\a,\b,0) -- (top) -- (\c,\d,0) -- cycle;
  }
  \draw[white,densely dashed,line width=.8pt] (top) -- (2,2,0);
  \node[sample] at (2,2,0) {};
  \node[peak,fill=maskTeal] at (top) {};
  \node[above=2pt] at (top) {$\psi_{(2,2)}=1$};

  \node[below right=2pt] at (3.5,0,0) {$x_1$};
  \node[below left] at (0,3.5,0) {$x_2$};
\end{scope}
\begin{scope}[shift={(211,28)},x={(26pt,5.5pt)},y={(-16pt,16pt)},z={(0pt,1.44pt)}]
  \fill[maskInk!5] (0,0,-8) -- (4,0,-8) -- (4,4,-8) -- (0,4,-8) -- cycle;
  \foreach \i in {0,...,4}{
    \draw[maskInk!14,line width=.35pt] (0,\i,-8) -- (4,\i,-8) (\i,0,-8) -- (\i,4,-8);
  }
  \foreach \i in {0,...,4}{
    \foreach \j in {0,...,4}{
      \pgfmathtruncatemacro{\h}{mod(5*\i+7*\j+3*\i*\j,17)-8}
      \coordinate (v\i\j) at (\i,\j,\h);
      \ifnum\i=0 \draw[wire] (v\i\j) -- (\i,\j,-8); \fi
      \ifnum\j=0 \draw[wire] (v\i\j) -- (\i,\j,-8); \fi
    }
  }
  \newcommand{\face}[4]{
    \ifnum#4<0
      \pgfmathtruncatemacro{\tone}{min(100,-#4*6)}
      \colorlet{rock}{deep!\tone!pool}
    \else
      \pgfmathtruncatemacro{\tone}{min(100,#4*5)}
      \colorlet{rock}{foam!\tone!pool}
    \fi
    \path[mesh,fill=rock] (#1) -- (#2) -- (#3) -- cycle;
    \foreach \vertex in {#1,#2,#3} \node[sample] at (\vertex) {};
  }
  \foreach \i in {3,2,1,0}{
    \foreach \j in {3,2,1,0}{
      \pgfmathtruncatemacro{\ip}{\i+1}
      \pgfmathtruncatemacro{\jp}{\j+1}
      \pgfmathtruncatemacro{\ha}{mod(5*\i+7*\j+3*\i*\j,17)-8}
      \pgfmathtruncatemacro{\hb}{mod(5*\ip+7*\j+3*\ip*\j,17)-8}
      \pgfmathtruncatemacro{\hc}{mod(5*\ip+7*\jp+3*\ip*\jp,17)-8}
      \pgfmathtruncatemacro{\hd}{mod(5*\i+7*\jp+3*\i*\jp,17)-8}
      \pgfmathtruncatemacro{\value}{\ha+\hb+\hc+(\hb-\ha)*.7+(\hb-\hc)*.45}
      \face{v\i\j}{v\ip\j}{v\ip\jp}{\value}
      \pgfmathtruncatemacro{\value}{\ha+\hd+\hc+(\hc-\hd)*.7+(\ha-\hd)*.45}
      \face{v\i\j}{v\i\jp}{v\ip\jp}{\value}
    }
  }
  \draw[cut] ($(v02)!.75!(v03)$) -- ($(v02)!.75!(v13)$) -- ($(v12)!.75!(v13)$)
     -- ($(v12)!.75!(v23)$) -- ($(v22)!.75!(v23)$)
     -- ($(v22)!.75!(v33)$) -- ($(v32)!.75!(v33)$)
     -- ($(v32)!.75!(v43)$) -- ($(v42)!.75!(v43)$);
  \node[peak] at ($(v02)!.75!(v13)$) {};
  \node[below right=1pt] at (3.8,0,-8) {$x_1$};
  \node[below left=2pt] at (0,3.7,-8) {$x_2$};
\end{scope}
\begin{scope}[shift={(358,65)},x=6.9pt,y=1.85pt]
  \foreach \y/\v in {-16/-1,16/1}{
    \draw[maskInk!20,thin] (0,\y) -- (16,\y);
    \node[left=2pt] at (0,\y) {$\ifnum\y<0 -\fi\frac12$};}
  \draw[maskInk!65,thin] (0,-24) -- (0,26) (0,0) -- (16,0);
  \node[left=2pt] at (0,0) {$0$};
  \node[below=2pt] at (16,0) {$1$};
  \node[right=1pt] at (16,0) {$x_1$};
  \node[above right] at (0,23) {$F_c$};
  \draw[maskOrange,line width=1.5pt] (0,-6) -- (3,-15) -- (4,-21) -- (7,21)
    -- (8,15) -- (11,6) -- (12,17) -- (15,8) -- (16,2);
  \draw[maskInk!60,densely dashed] (3,0) -- (3,-15);
  \node[above=1pt] at (3,0) {$\frac{3}{16}$};
  \draw[maskInk!60] (3,-15) -- (7,-15);
  \node[peak] at (3,-15) {};
  \node[right,text=maskOrange!85!black] at (7,-15) {$-15/32$};
\end{scope}
\node at (61,3) {Support on six triangles};
\node at (229,3) {$F_c=\sum_v c_v\psi_v$};
\node at (410,3) {Exact network output};
\end{tikzpicture}
\endgroup
\caption{Piecewise affine interpolation of signed data at width 64. (a) A nodal basis function equals one at its own grid vertex and zero at all others. (b) For $K=4$, the interpolant is a weighted sum of 25 basis functions. (c) The marked point on the orange cross-section gives $F_c(3/16,11/16)=-15/32$, the exact output in Table~\ref{tab:interpolant}.}
\label{fig:interpolant}
\end{figure}
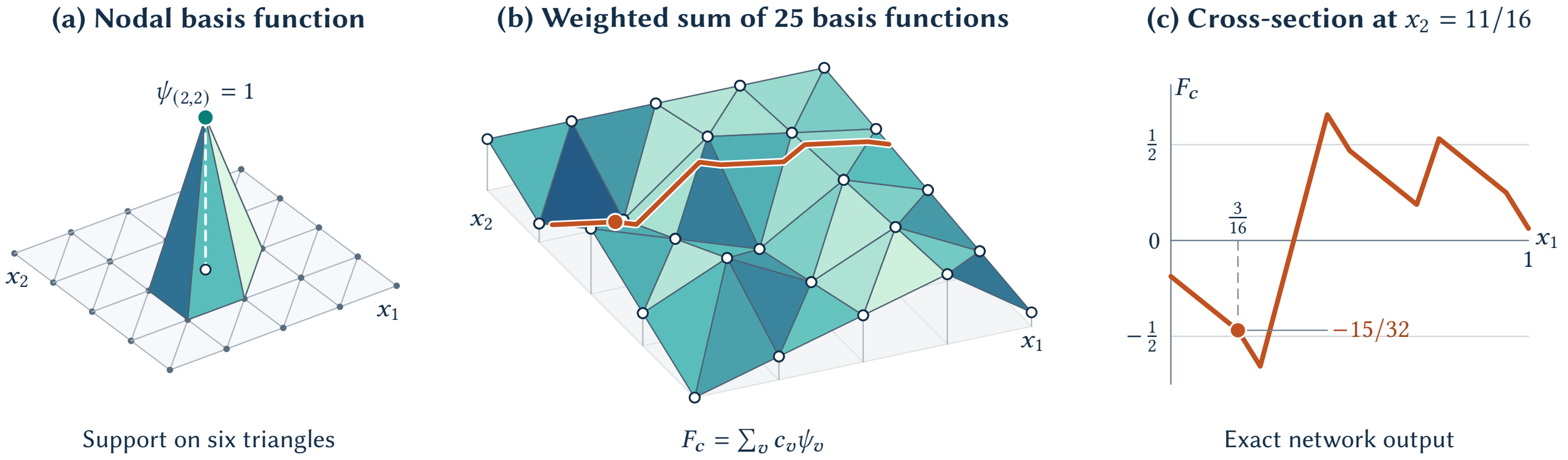
\section{Approximating a function at prescribed accuracy}\label{sec:rates}

The swap in Figure~\ref{fig:swap} recovers a value by subtraction. Can we avoid such arithmetic when precision matters? Suppose every row and column of each weight matrix has at most two nonzeros. Make two copies of each activation, route one to each use, and compute the next activation from its assigned pair. No multiplication of the original weights is required. The same wiring serves every target of this size.

\paragraph{Two constructions for bounded fan-in layers.}
At power-of-two width $n\ge32$, the four-port mask $A_n=I+C+R$ uses a cyclic shift $C$ within each group of four and an exchange $R$ between groups. The exchanges connect the groups along a four-regular expander. All three matchings participate in routing. Each bounded layer of width at most $n/2$ costs $S_n=O(\log^2 n)$ transitions. A second mask $A'_n$ uses a repeated shuffle followed by switches on adjacent pairs. It costs $S'_n=3\log_2n+1$ transitions and uses its third matching only for expansion. Both masks preserve dyadic precision and attain the minimum regular degree for uniform spectral expansion (Proposition~\ref{prop:min-degree}).

\begin{corollary}[A fixed mask for all grid sizes]\label{thm:gridmain}
Let $f$ be continuous on $[0,1]^d$, and let $\omega_f$ be its modulus of continuity in the maximum norm. Fix a power of two $n\ge16(d+1)$. For $K\ge1$ integral, put $N=(K+1)^d$ and choose an integer batch size
$1\le q\le\min\{N,n/(16(d+1))\}$. If $|c_v-f(v/K)|\le\delta$ at each grid vertex, a network on $A'_n$ achieves
\begin{align*}
 \|f-F\|_\infty &\le \omega_f(1/K)+\delta,\\
 L &\le C\lceil N/q\rceil\log_2((d+1)(q+1))\log_2 n.
\end{align*}
Here $L$ includes input placement and the final routing to two fixed readout positions. The architecture uses at most $4nL+3$ parameters. For $A_n$ the same bound holds with one additional factor $\log_2 n$ in depth.
\end{corollary}
Figure~\ref{fig:interpolant} illustrates the construction. Each grid value weights a nodal basis function. The network sums $q$ terms per batch and reuses the same positions in the next batch. We use the simplicial interpolant of \citet[full version, Section~4.2]{yarotsky2018}. Lemma~\ref{lem:hats} records the effect of sample errors. Lemma~\ref{lem:batchprogram} implements $q$ basis functions at a time with at most $8q(d+1)$ registers. Routing their uses by Proposition~\ref{prop:shuffle} or Theorem~\ref{thm:compiler} gives the bounds above. Corollary~\ref{thm:approximation} gives the full count.

For a H\"older class with exponent $0<\beta\le1$, fixed constant $H>0$ and positive norm bound, take the least power of two $K$ with $HK^{-\beta}\le\varepsilon/2$. Clipped doubling bounds weights and activations at the cost of $O(\log K)$ extra layers per batch before routing. Rounding to spacing $\zeta\in(\varepsilon/4,\varepsilon/2]$ gives differences in $\zeta\{-2,\ldots,2\}$ between successive grid neighbors. A decoder fixed for each accuracy attains the optimal worst-case order $\Theta(\varepsilon^{-d/\beta})$ bits (Appendix~\ref{app:precision}). All allowed connections still count toward the architecture size.

For fixed levels, sizes and Lipschitz bounds, interpolating components with at most $s$ inputs gives depth $O(\varepsilon^{-s})$ (Appendix~\ref{app:composition}).
\section{Computational verification}\label{sec:experiments}

We constructed the weights directly, then checked the outputs and depths and measured rounding errors (Appendix~\ref{app:checks}). For each grid resolution $K\in\{2,4\}$, we evaluated the direct and clipped implementations of the interpolant at width 64 on the same $17\times17$ grid. All 1,156 outputs matched the direct interpolant exactly, including all 17 points on the cross-section in Figure~\ref{fig:interpolant}(c). At $K=4$, clipping halved the maximum activation from four to two and increased depth from 3,820 to 5,720.

\subsection{Dependence on input placement}

For each width-three or width-four mask with a matching, we fixed the readout at $n-2,n-1$ and tried every input pair. At width four, 8,299 of the 37,823 masks pass for some pairs and fail for others, as in Figure~\ref{fig:placement}. Fixing the inputs at $0,1$ reveals a second distinction. Here 8,607 masks allow universal scalar prediction yet cannot simulate every dense layer (Table~\ref{tab:classes}).

\begin{table}[!ht]
\caption{Masks with a perfect matching and readout at $n-2,n-1$. Columns 4 and 5 use inputs at $0,1$. The last column counts masks whose scalar universality depends on the input pair.}
\label{tab:classes}
\centering\small
\begin{tabular}{@{}rrrrrr@{}}
\toprule
$n$ & Masks & Vector simulation & Scalar universality & Scalar universality only & Placement-dependent\\
\midrule
3 & 247 & 136 & 171 & 35 & 61\\
4 & 37,823 & 24,311 & 32,918 & 8,607 & 8,299\\
\bottomrule
\end{tabular}
\end{table}

\subsection{Verification of dense layer simulation on the cube}

For each of the 512 binary masks of order three we tested primitivity and enumerated every supported matching. The 136 qualifying masks gave 252 mask--matching pairs. We added two loopless masks at widths four and five, and the seven-neuron example. For each pair we constructed five target layers, with linear parts of ranks $n,n-1,1,0,n$, respectively. The final target interchanges coordinates 0 and 1. The other four have signed biases.

An independent verifier propagated rational affine forms in \emph{physical} coordinates. It checked every edge against the mask, minimized each intermediate preactivation on the whole unit cube, and compared the final affine forms with the target before applying ReLU. All 1,275 cases passed. After omitting complete idle periods, stacks ranged from 2 to 236 transitions (17,337 in total). The general algorithm took 128 steps for the seven-neuron swap with our matching. Figure~\ref{fig:swap} uses four. For the cycle schedules in Appendix~\ref{app:cycle}, we separately verified 36 rational products at widths two through six, including singular targets.

\subsection{Approximation error and aggregation depth}

We checked Proposition~\ref{prop:mean} on every binary mask of widths two and three, every nonempty set of readout positions and depths zero through five. The predicted error equaled the largest error of the constructed network over the cube vertices in all 21,792 cases.

For a single sum, we traced the ancestors of neuron zero until they included every input or repeated. At each width we sampled 20 unions of three independent uniform permutations, rejecting triples with duplicate edges. Sampling is over labeled matchings, so different uncolored graphs may have different probabilities. At width 2,048 the ring takes 1,024 steps and the sampled masks take nine or ten (Table~\ref{tab:reach}).

\begin{table}[t]
\caption{Masked transitions for an exact sum at neuron zero. At each width we sampled 20 three-regular masks by combining three independent random permutations and rejecting repeated edges. The minimum, median and maximum are taken over these masks.}
\label{tab:reach}
\centering\small
\begin{tabular}{rrrr}
\toprule
Width & Ring & Binary shuffle & Sampled masks (minimum / median / maximum)\\
\midrule
64 & 32 & 6 & $5\,/\,5\,/\,6$\\
128 & 64 & 7 & $6\,/\,6\,/\,7$\\
256 & 128 & 8 & $7\,/\,7\,/\,8$\\
512 & 256 & 9 & $8\,/\,8\,/\,8$\\
1,024 & 512 & 10 & $8\,/\,9\,/\,9$\\
2,048 & 1,024 & 11 & $9\,/\,9\,/\,10$\\
\bottomrule
\end{tabular}
\end{table}

\subsection{Numerical accuracy of the mesh}

We tested signed matrices with spectral norm one and condition number $10$ or $10^6$, and singular matrices with identical column pairs. Each width and spectrum used five seeds and 258 inputs per target. We evaluated the sparse layers in both precisions using the same inputs and the same initial parameters from a fresh double-precision SVD.

\begin{table}[t]
\caption{Maximum absolute output error over all target matrices, inputs and coordinates at each width. All columns use the same dense FP64 reference.}
\label{tab:precision}
\centering\small
\begin{tabular}{rrrr}
\toprule
$n$ & Dense FP32 & Mesh FP32 & Mesh FP64\\
\midrule
16 & $2.17\times 10^{-7}$ & $5.15\times 10^{-6}$ & $1.12\times 10^{-14}$\\
32 & $2.94\times 10^{-7}$ & $9.25\times 10^{-6}$ & $2.02\times 10^{-14}$\\
64 & $3.86\times 10^{-7}$ & $2.23\times 10^{-5}$ & $5.31\times 10^{-14}$\\
128 & $7.04\times 10^{-7}$ & $3.80\times 10^{-5}$ & $7.91\times 10^{-14}$\\
\bottomrule
\end{tabular}
\end{table}

At width 128 the largest FP32 mesh error was about 54 times the largest FP32 dense error (Table~\ref{tab:precision}). No intermediate ReLU clipped in 15,480 evaluations per precision. Thus rounding errors accumulated even with orthogonal factors and successful offsets. These are sample maxima. Appendix~\ref{app:checks} distinguishes the numerical wiring from the spectral construction.

\section{Discussion}\label{sec:discussion}

At width $n=2^a\ge16$, pruning to the $3n$ connections of $A_*$ per hidden transition preserves the dense width threshold for scalar universality and gives a uniform spectral gap. At $d=n-1$, this construction simultaneously attains minimum width and minimum regular degree for expansion (Proposition~\ref{prop:min-degree}). A network with fewer connections per layer may need more layers, so these bounds leave open the minimum total parameter count for a given target and accuracy.

For masks with a perfect matching, Theorem~\ref{thm:placement} gives a test that depends on where the inputs and readout are placed. Figure~\ref{fig:placement} shows why placement matters. Moving a single input leaves every input within reach of the readout, yet the resulting network fails to approximate even a tent function. Which masks without a perfect matching permit universal scalar approximation?

Once two masks preserve the same functions, the choice between them can still depend on the target. For the mean with any fixed number of readout positions, switching from the ring to $A_*$ reduces depth by a factor of $\Theta(n/\log n)$ at any fixed uniform tolerance below $1/2$ (Table~\ref{tab:depth}). Each unseen input contributes exactly $1/(2n)$ to the best uniform error. A uniform spectral gap guarantees that this error vanishes in logarithmic depth. The shuffle in Section~\ref{sec:mean} shows that this rate is also possible without a gap.

This comparison fixes the accuracy and lets the input dimension grow with width. Corollary~\ref{thm:gridmain} fixes the mask and varies the accuracy. Which other targets exhibit a depth separation at fixed degree?

For exact simulation of an arbitrary dense layer, both masks require linear depth in the worst case. Does quadratic depth suffice for every primitive mask with a matching, even without a Hamiltonian cycle?

Our conversions assume known weights, independent parameters across layers and a compact input range. They may require large coefficients and give no guarantee of faster inference or successful training.

\section*{AI Disclosure Statement}
The authors developed the methodology, proofs and verification procedures.
OpenAI Codex assisted with the literature review, implementation and drafting.

\FloatBarrier

\clearpage
\appendix
\numberwithin{equation}{section}
\section*{Guide to the appendices}
\newcommand{\appentry}[2]{\noindent\hyperref[#1]{\ref*{#1}.\quad #2}\dotfill\pageref*{#1}\par}
\appentry{app:background}{Mask tests, depth conventions and readout restrictions}
\appentry{app:graphs}{Routing, spectral gaps and coefficient errors on two regular masks}
\appentry{app:interpolation}{Interpolation and the batched network}
\appentry{app:precision}{Bounded parameters, delta coding and a packing lower bound}
\appentry{app:composition}{Compositional targets and error propagation}
\appentry{app:transfer}{General, convolutional and dense layers}
\appentry{app:mesh}{A fixed degree-three expander for linear-depth simulation}
\appentry{app:cycle}{Quadratic and linear depth from a Hamiltonian cycle}
\appentry{app:checks}{Computational methods and numerical results}
\appentry{app:context}{Comparisons and scope}

\section{Mask tests, depth conventions and readout restrictions}\label{app:background}

\begin{definition}[Fixed placement and readout]\label{def:universality}
For the scalar class of Section~\ref{sec:scalar}, count the input placement as layer one. For $n\ge\max(2,d)$, an injection $\iota$ places $h^{(1)}_{\iota(i)}=x_i$, with zeros elsewhere. Apply $L-1$ transitions of Definition~\ref{def:model}, then read $a_1h^{(L)}_{o_1}+a_2h^{(L)}_{o_2}+c$ at distinct prescribed positions. Fix the placement, mask and readout positions independently of the target and accuracy. For a three-regular mask, counting every permitted weight and bias, even when zero, gives
\begin{equation}\label{eq:slots}
 P\le (d+n)+4n(L-1)+3\le4nL+3.
\end{equation}
\end{definition}

\begin{definition}[Bounded fan-in network]\label{def:program}
A logical network of width $w\ge d$ and depth $T$ uses
\begin{equation}\label{eq:program}
 z^{(0)}=(x,0,\ldots,0)\in\R^w,\qquad z^{(r)}=\ReLU(B_r z^{(r-1)}+\beta_r),\qquad 1\le r\le T,
\end{equation}
with at most two nonzeros per row \emph{and per column} of each $B_r$, followed by an affine readout of at most two values. Retained values, copies and constants count toward width. The logical supports can vary across layers.
\end{definition}

\paragraph{Testing a mask.}
Find a perfect matching. Without one the vector test fails and Theorem~\ref{thm:placement} does not apply. Otherwise build $U$ from the first $n^2$ phases of~\eqref{eq:logical}. Intersect forward searches from each input and a backward search from the cycles of $p$ meeting the readout. Remove occupied input positions. Any remaining vertex witnesses scalar universality. For vector simulation test strong connectivity of $U$. It suffices because one can schedule a path for each ordered pair separately and pad them to one common length by logical waits. At that length the physical reachability relation is complete. After matching, both tests together take $O(n^2|E(A)|+d(n+|E(U)|))$ time and $O(n^2)$ space.

\begin{remark}[Mixing]\label{lem:mixing}
For doubly stochastic $D_i$ with $\|D_i-J\|_2\le\rho$, the standard contraction \citep{hoory2006} extends to changing masks since $D_iJ=JD_i=J$. Thus $\|D_t\cdots D_1-J\|_2=\|(D_t-J)\cdots(D_1-J)\|_2\le\rho^t$. A uniform gap means $\sup_n\rho_n<1$. The bipartite Ramanujan bound $\rho_n\le 2\sqrt{m-1}/m$ suffices at fixed degree $m\ge3$.
\end{remark}

\begin{remark}[Heawood labeling]\label{rem:paley}
Figure~\ref{fig:heawood} shows one matching. The Fano offsets in Example~\ref{prop:fano} differ from the quadratic residues $\{1,2,4\}$ by one. Shifting the rows by one is an even permutation and preserves the obstruction.
\end{remark}

\begin{proposition}[Readout fan-in]\label{prop:receptive}
With $L$ hidden layers of fan-in at most $m$ and readout fan-in $r$, put $s=\min(d,rm^L)$. For the sum of all $d$ inputs, uniform error is at least $(d-s)/2$ and $L^2$ error on the cube is at least $\sqrt{(d-s)/12}$. Indeed tracing parents reaches at most $s$ coordinates. Varying the others jointly from zero to one gives the first bound. Their conditional variance under the uniform law gives the second. With fixed placement replace $L$ by $L-1$.
\end{proposition}

\begin{corollary}[Dense affine readout]\label{prop:anova}
If each last-layer neuron sees at most $s$ inputs, every affine readout has squared $L^2$ error at least $\sum_{|S|>s}\|f_S\|_2^2$ for target $f$, where $f_S$ are its orthogonal ANOVA components under the uniform law. Indeed the readout has no such components \citep[Example~2.2 and Theorem~3.1]{kuo2010}. For $s<d$, the product $\prod_i(2x_i-1)$ has only its full component, giving $L^2$ error at least $3^{-d/2}$. The functional $\Lambda$ in Theorem~\ref{thm:placement} gives uniform error at least one.
\end{corollary}
\section{Exact representation by routing on three-regular expanders}\label{app:graphs}

\subsection{Two copies per logical coordinate}

Each column of $B_r$ in Definition~\ref{def:program} has at most two
nonzero entries. With twice the logical width we can route a separate
copy to each use, preserving the target coefficients. For a graph
$\Gamma$, let $\operatorname{rt}(\Gamma)$ be the least number of rounds
sufficient for any permutation of its vertices, each round swapping the
endpoints of a matching.

\begin{theorem}[Exact representation with a fixed expanding mask]\label{thm:compiler}
For every power of two $n\ge32$, there is a binary three-regular mask
$A_n$ with $\sigma_2(A_n/3)\le\rho^*:=\sqrt{295/297}<1$. Repeating
$A_n$ with fixed placement and readout positions realizes every bounded
fan-in network of width at most $n/2$, input dimension $d\le n/2$ and
depth $T$ exactly on $[0,1]^d$, with
\begin{equation}\label{eq:compilerresources}
 S_n=2+29\,\operatorname{rt}(\Gamma_n)=O(\log_2^2 n),\qquad
 L=1+(T+1)S_n,\qquad P\le4nL+3 .
\end{equation}
Here $\Gamma_n$ is defined below. All parameters are target parameters
or elements of $\{0,1\}$. Thus a magnitude bound $M$ becomes at most
$\max\{1,M\}$ and common dyadic precision is preserved.
\end{theorem}

In $A_n$ the edges providing the spectral gap also participate in
routing. Proposition~\ref{prop:shuffle} achieves $3\log_2 n+1$ transitions
per logical layer using a two-regular submask. The third permutation
there supplies the gap of the permitted support.

\paragraph{Routing block for both masks.}
Both this theorem and Proposition~\ref{prop:shuffle} use the following
construction. Pad the logical width to $n/2$ with zeros. Choose fixed
storage positions $p_j$ and two partitions of the physical positions
into pairs $D_j$ and $H_j$ such that both members of $D_j$ can read
$p_j$, and $p_j$ can read both members of $H_j$. Suppose every
permutation can be realized in exactly $q$ transitions, allowing padding.

Start with the logical coordinates at their storage positions and
zeros elsewhere, as in Definition~\ref{def:universality}. In one
transition copy each value at $p_j$ to both members of $D_j$. Assign a
different copy to each nonzero entry in column $j$ of $B_r$. For each
row $i$, route its at most two assigned copies to distinct members of
$H_i$. The two partitions make these requests a partial bijection,
which extends to a permutation by pairing unused copies and destinations.
After its $q$ transitions, apply row $i$ of~\eqref{eq:program} at
$p_i$ using the original coefficients and bias. Set unused coefficients
to zero, including every weight and bias outside the storage rows.
This restores the storage
invariant in $q+2$ transitions. Copying and routing permute or duplicate
nonnegative values, so intermediate ReLUs preserve them.

After $T$ such blocks, one more block with unit coefficients places
the at most two required activations at fixed distinct storage positions.
Copy the target affine readout there. Counting the initial placement
gives $L=1+(T+1)(q+2)$, and~\eqref{eq:slots} counts all permitted slots.

\subsection{Four positions per vertex}\label{sec:compiler}

\begin{lemma}[Marcus--Spielman--Srivastava lifts]\label{lem:auxiliary}
For every power of two $s\ge8$ there is a simple connected four-regular
bipartite Ramanujan graph $G$ on $s$ vertices whose adjacency $U_G$ satisfies
\begin{equation}\label{eq:auxgap}
 u^\top(4I-U_G)u\ge\gamma_R\|u\|_2^2\qquad
 (u\perp\mathbf{1}),\qquad \gamma_R=4-2\sqrt3>1/2 .
\end{equation}
\end{lemma}
\begin{proof}
Apply $\log_2(s/8)$ bipartite $2$-lifts to $K_{4,4}$ as in
\citet[Theorems~5.3 and~5.5]{mss2015}. They preserve simplicity and
add eigenvalues only in $[-2\sqrt3,2\sqrt3]$. Thus $4$ stays simple,
giving connectivity, and $-4$ is harmless for~\eqref{eq:auxgap}.
\end{proof}

\begin{remark}[Target-independent mask construction]\label{rem:ramanujanrole}
Fix all orderings and take the first edge signing at each lift whose
signed adjacency $D$ satisfies $12I-D^2\succeq0$. The eigenvalues of
$D$ are the new eigenvalues, so the search terminates but may be exponential.
\citet[Theorem~1.2]{xu2026} gives a deterministic polynomial-time
alternative for simple bipartite graphs in a recent preprint.
The existence proof uses only \citet{mss2015}. Network costs exclude
auxiliary graph construction.
\end{remark}

\begin{figure}[!htbp]
\centering
\resizebox{\linewidth}{!}{\begin{tikzpicture}[figfonts,
  >={Stealth[length=2.2mm]},
  gv/.style={circle, draw=black!70, fill=black!8, minimum size=6mm,
             inner sep=0pt, font=\sffamily\scriptsize},
  outp/.style={circle, draw=maskTeal!70!black, fill=maskTeal!35, minimum size=3.2mm,
               inner sep=0pt},
  inp/.style={circle, draw=maskInk!80, fill=white, minimum size=3.2mm,
              inner sep=0pt},
  gout/.style={circle, draw=black!30, fill=maskTeal!15, minimum size=2.2mm,
               inner sep=0pt},
  gin/.style={circle, draw=black!30, fill=white, minimum size=2.2mm,
              inner sep=0pt},
  cedge/.style={->, maskBlue, line width=0.9pt},
  redge/.style={maskOrange, line width=1.3pt},
  iedge/.style={->, black!35, line width=0.7pt},
  ttl/.style={font=\sffamily\small\bfseries,text=maskInk, anchor=west},
  lbl/.style={font=\sffamily\scriptsize},
]
\node[ttl] at (-2.3,2.6) {(a) Auxiliary graph $G$};
\node[gv] (v)  at (0,0)       {$v$};
\node[gv] (w1) at (-1.4,1.1)  {$w_1$};
\node[gv] (w2) at (1.4,1.1)   {$w_2$};
\node[gv] (w3) at (1.4,-1.1)  {$w_3$};
\node[gv] (w4) at (-1.4,-1.1) {$w_4$};
\draw[->, line width=0.9pt] (v)  -- (w1);
\draw[->, line width=0.9pt] (w2) -- (v);
\draw[->, line width=0.9pt] (v)  -- (w3);
\draw[->, line width=0.9pt] (w4) -- (v);
\foreach \w/\ang in {w1/100, w1/160, w1/220, w2/80, w2/20, w2/-40,
                     w3/40, w3/-20, w3/-80, w4/140, w4/200, w4/260}
  \draw[black!30, line width=0.6pt] (\w) -- ++(\ang:0.55);
\node[lbl, align=center] at (0,-2.0)
  {Eulerian orientation\\ $\deg^-(v)=\deg^+(v)=2$};

\node[ttl] at (2.7,2.6) {(b) Clusters of four neurons};
\begin{scope}[shift={(5,0)}]
  \draw[black!40, dashed] (0,0) circle (0.8);
  \node[outp] (pT) at (90:0.5)  {};
  \node[inp]  (pR) at (0:0.5)   {};
  \node[outp] (pB) at (-90:0.5) {};
  \node[inp]  (pL) at (180:0.5) {};
  \draw[cedge] (pT) to[bend left=35] (pR);
  \draw[cedge] (pR) to[bend left=35] (pB);
  \draw[cedge] (pB) to[bend left=35] (pL);
  \draw[cedge] (pL) to[bend left=35] (pT);
  \node[lbl] at (0,0) {$v$};
\end{scope}
\begin{scope}[shift={(3.3,1.55)}]
  \draw[black!30, dashed] (0,0) circle (0.62);
  \node[gout] at (90:0.4) {};  \node[inp] (w1p) at (0:0.4) {};
  \node[gout] at (-90:0.4) {}; \node[gin] at (180:0.4) {};
  \node[lbl, maskInk!80] at (0,0) {$w_1$};
\end{scope}
\begin{scope}[shift={(6.7,1.55)}]
  \draw[black!30, dashed] (0,0) circle (0.62);
  \node[gin] at (90:0.4) {};   \node[gout] at (0:0.4) {};
  \node[gin] at (-90:0.4) {};  \node[outp] (w2p) at (180:0.4) {};
  \node[lbl, maskInk!80] at (0,0) {$w_2$};
\end{scope}
\begin{scope}[shift={(6.7,-1.55)}]
  \draw[black!30, dashed] (0,0) circle (0.62);
  \node[gout] at (90:0.4) {};  \node[gin] at (0:0.4) {};
  \node[gout] at (-90:0.4) {}; \node[inp] (w3p) at (180:0.4) {};
  \node[lbl, maskInk!80] at (0,0) {$w_3$};
\end{scope}
\begin{scope}[shift={(3.3,-1.55)}]
  \draw[black!30, dashed] (0,0) circle (0.62);
  \node[gin] at (90:0.4) {};   \node[outp] (w4p) at (0:0.4) {};
  \node[gin] at (-90:0.4) {};  \node[gout] at (180:0.4) {};
  \node[lbl, maskInk!80] at (0,0) {$w_4$};
\end{scope}
\draw[redge] (pT) -- (w1p);
\draw[redge] (pR) -- (w2p);
\draw[redge] (pB) -- (w3p);
\draw[redge] (pL) -- (w4p);

\node[ttl] at (8.3,2.6) {(c) Mask $A=I+C+R$};
\node[lbl] at (9.3,2.0)  {layer $\ell-1$};
\node[lbl] at (11.6,2.0) {layer $\ell$};
\node[outp] (in1) at (9.3,1.5) {};  \node[outp] (out1) at (11.6,1.5) {};
\node[inp]  (in2) at (9.3,1.0) {};  \node[inp]  (out2) at (11.6,1.0) {};
\node[outp] (in3) at (9.3,0.5) {};  \node[outp] (out3) at (11.6,0.5) {};
\node[inp]  (in4) at (9.3,0.0) {};  \node[inp]  (out4) at (11.6,0.0) {};
\node[inp]  (nb1) at (9.3,-0.8) {};
\node[outp] (nb2) at (9.3,-1.2) {};
\node[inp]  (nb3) at (9.3,-1.6) {};
\node[outp] (nb4) at (9.3,-2.0) {};
\node[draw=black!30, dashed, rounded corners=3pt, fit=(nb1)(nb4), inner sep=3pt] {};
\foreach \kk in {1,2,3,4} {
  \node[lbl, anchor=east] at ([xshift=-2pt]in\kk.west)  {$p_{\kk}$};
  \node[lbl, anchor=east] at ([xshift=-4pt]nb\kk.west)  {$R(p_{\kk})$};
  \node[lbl, anchor=west] at ([xshift=2pt]out\kk.east)  {$p_{\kk}$};
  \draw[iedge] (in\kk) -- (out\kk);
  \draw[->, maskOrange, line width=1.1pt] (nb\kk) -- (out\kk);
}
\draw[cedge] (in1) -- (out2);
\draw[cedge] (in2) -- (out3);
\draw[cedge] (in3) -- (out4);
\draw[cedge] (in4) -- (out1);
\node[lbl, maskInk!80, anchor=west] at (10.08,-1.84) {Adjacent clusters};
\draw[cedge] (2.05,-2.85) -- ++(0.6,0) node[right, black, lbl] {Intra-cluster cycle $C$};
\draw[redge] (5.7,-2.85) -- ++(0.6,0) node[right, black, lbl] {Inter-cluster exchange $R$};
\draw[iedge] (9.4,-2.85) -- ++(0.6,0) node[right, black, lbl] {Self-loops $I$};
\node[outp] at (2.35,-3.3) {};
\node[right, lbl] at (2.5,-3.3) {Even position (activation storage)};
\node[inp] at (8.76,-3.3) {};
\node[right, lbl] at (8.91,-3.3) {Odd position};
\end{tikzpicture}}
\caption{Construction of the four-port mask in Section~\ref{sec:compiler}.
(a)~An Euler circuit orients the four-regular auxiliary graph $G$, so
that every vertex has two outgoing and two incoming edges.
(b)~Every vertex becomes a cluster of four neurons, with even- and
odd-position neurons alternating along the cyclic order $C$ (blue). The exchange $R$
(orange) joins an even-position neuron at the tail of each directed
edge to an odd-position neuron at its head. The even-position neurons
(teal) store the activations of the bounded fan-in network.
(c)~In one layer, a neuron $p$ reads itself through $I$, its
predecessor $C^{-1}p$ through $C$ and its partner $R(p)$ through $R$, so
every neuron has fan-in and fan-out three. Removing $R$ disconnects the clusters. Removing $C$ separates the pairs joined by $R$.}
\label{fig:portmask}
\end{figure}
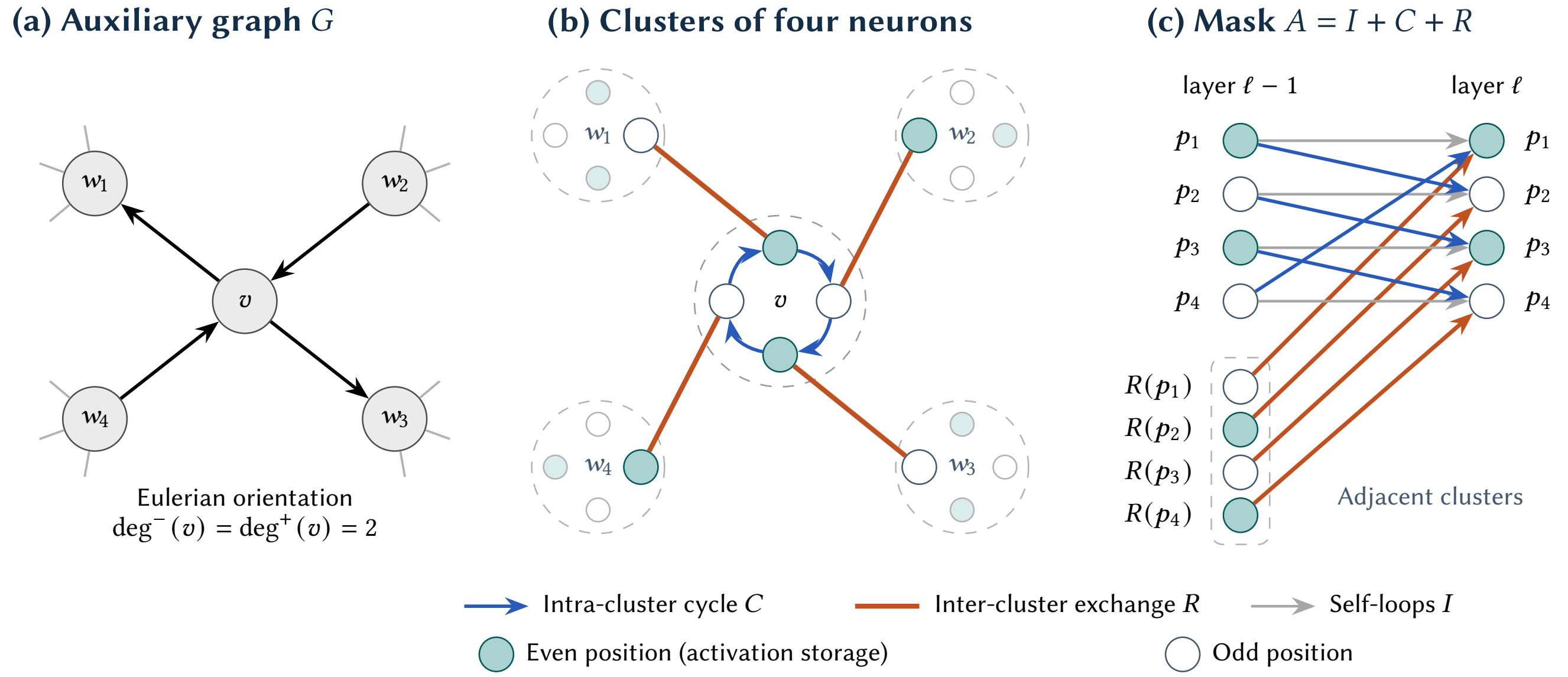

For any simple connected four-regular graph $G$ on $n/4$ vertices,
orient the edges along an Euler circuit. At $v$ arrange its four
positions $(v,e)$ in cyclic order $0,1,2,3$, alternating outgoing and
incoming edges, starting with an outgoing edge. Let $C$ advance every
cycle one step and $R$ exchange $(v,e)$ with $(w,e)$ for $e=\{v,w\}$.
Define the mask and the adjacency of an undirected routing graph $\Gamma$ by
$$
    A(G)=I+C+R,\qquad U_\Gamma=C+C^\top+R .
$$
This is a directed variant of the replacement product
\citep[Section~6.2]{rvw2002}. Each position $p$ reads three distinct
positions $p,C^{-1}p,R(p)$, so the mask is binary and three-regular
(Figure~\ref{fig:portmask}). Both $C$ and $R$ exchange the even and
odd positions. For $G_n$ from Lemma~\ref{lem:auxiliary} at $s=n/4$,
write $A_n=A(G_n)$ and $\Gamma_n=\Gamma$.

\begin{lemma}[Spectral gap of the mask]\label{thm:completion}
Suppose $G$ has Laplacian gap at least $\gamma>0$, so
\begin{equation}\label{eq:auxgeneral}
 u^\top(4I-U_G)u\ge\gamma\|u\|_2^2\qquad (u\perp\mathbf{1}).
\end{equation}
Then
\begin{equation}\label{eq:ramanujantransfer}
 \sigma_2(A(G)/3)\le\sqrt{1-\kappa(\gamma)/9},\qquad
 \kappa(\gamma)=\frac{2\gamma}{\gamma+16}.
\end{equation}
In particular
\begin{equation}\label{eq:cubicgap}
 \sigma_2(A_n/3)\le\rho^*=\sqrt{295/297}<1 .
\end{equation}
\end{lemma}

\begin{lemma}[Energy of the routing graph]\label{lem:gammagap}
Under~\eqref{eq:auxgeneral},
\begin{equation}\label{eq:generaltransfer}
 E:=x^\top(3I-U_\Gamma)x\ge\kappa(\gamma)\|x\|_2^2
 \qquad(x\perp\mathbf{1}).
\end{equation}
\end{lemma}
\begin{proof}
Replace $x$ on each cluster $v$ by its mean $u_v$, obtaining $y$.
Set $a=\|x-y\|_2$ and $b=\|x-Rx\|_2$. Since a four-cycle has
Laplacian gap two and $R$ counts each exchange twice,
\begin{equation}\label{eq:portenergy}
 E=\|x-Cx\|_2^2+\tfrac12 b^2\ge2a^2+\tfrac12 b^2 .
\end{equation}
As $u\perp\mathbf{1}$ and $\|y\|_2^2=4\|u\|_2^2$,
\begin{equation}\label{eq:clusterenergy}
 \tfrac{\gamma}{2}\|y\|_2^2\le2u^\top(4I-U_G)u
 =\|y-Ry\|_2^2\le(2a+b)^2\le4E .
\end{equation}
The last inequalities follow by the triangle inequality and
Cauchy--Schwarz. Thus $\|x\|_2^2=a^2+\|y\|_2^2\le(1/2+8/\gamma)E$.
\end{proof}

\begin{proof}[Proof of Lemma~\ref{thm:completion}]
For $x\perp\mathbf{1}$, expanding the squared norm gives
$$
 \|A(G)x/3\|_2^2=\|x\|_2^2-
 \tfrac19\bigl(\|x-Cx\|_2^2+\|x-Rx\|_2^2+\|Cx-Rx\|_2^2\bigr)
 \le\|x\|_2^2-E/9 .
$$
Apply Lemma~\ref{lem:gammagap} and double stochasticity.
Since $\kappa$ increases and $\kappa(1/2)=2/33$,~\eqref{eq:auxgap}
gives~\eqref{eq:cubicgap}. Substituting $\gamma_R$ gives the sharper
bound $\sigma_2(A_n/3)<0.9964$.
\end{proof}

\subsection{Routing by matchings}

\begin{lemma}[Alon--Chung--Graham bound]\label{lem:routingnumber}
If $G_n$ has Laplacian gap at least $\gamma$,
\begin{equation}\label{eq:routingnumber}
 \operatorname{rt}(\Gamma_n)\le C_0\,\kappa(\gamma)^{-2}\log_2^2 n
\end{equation}
for an absolute constant $C_0$.
\end{lemma}
\begin{proof}
By Lemma~\ref{lem:gammagap} and three-regularity, the eigenvalues of
$U_\Gamma$ on $\mathbf{1}^\perp$ lie in $[-3,3-\kappa(\gamma)]$.
Add three holding choices at each vertex as in the proof of Corollary~4
of \citet{ACG}. The matrix $U_\Gamma+3I$ has row sum $m=6$ and
nontrivial eigenvalues in $[0,\mu]$ for $\mu=6-\kappa(\gamma)$.
Their Theorem~7 gives $O(m^2\log^2 n/(m-\mu)^2)$ rounds. Holding
leaves a value in place, so these rounds work on $\Gamma_n$ itself.
\end{proof}

\begin{figure}[!htbp]
\centering
\resizebox{\linewidth}{!}{\begin{tikzpicture}[figfonts,
  >={Stealth[length=1.6mm]},
  val/.style={circle, draw=#1!80!black, fill=#1!25, minimum size=5.5mm,
              inner sep=0pt, font=\sffamily\scriptsize},
  lbl/.style={font=\sffamily\scriptsize},
]
\def\dx{1.35}
\node[lbl, anchor=east] at (-0.5,-0.7)  {$u$};
\node[lbl, anchor=east] at (-0.5,-1.4)  {$v=C(u)$};
\node[lbl, anchor=east] at (-0.5,-2.1)  {$C^2(u)$};
\node[lbl, anchor=east] at (-0.5,-2.8)  {$C^3(u)$};
\node[lbl, anchor=east] at (-0.5,-3.95) {$b=R(u)$};
\node[lbl, anchor=west, maskInk!80] at ({7*\dx+0.6},-1.75) {Cluster containing $u$};
\node[lbl, anchor=west, maskInk!80] at ({7*\dx+0.6},-3.95)
  {Cluster containing $b$};
\foreach \tc/\ra/\rb/\rg/\rd/\re in {0/1/2/3/4/5, 1/5/2/3/4/1,
    2/5/3/4/1/2, 3/5/4/1/2/3, 4/5/1/2/3/4, 5/1/5/2/3/4,
    6/2/5/3/4/1, 7/2/1/3/4/5} {
  \foreach \nm/\rw/\col/\sym in {a/\ra/maskBlue/\alpha, b/\rb/maskOrange/\beta,
      g/\rg/maskGreen/\gamma, d/\rd/maskPurple/\delta, e/\re/maskGray/\varepsilon} {
    \pgfmathsetmacro\yy{-0.7*\rw-0.45*(\rw>4)}
    \node[val=\col] (\nm\tc) at ({\tc*\dx},\yy) {$\sym$};
  }
}
\begin{scope}[on background layer]
  \fill[black!5, rounded corners=3pt] (-0.4,-0.35) rectangle ({7*\dx+0.4},-3.15);
  \fill[maskOrange!10, rounded corners=3pt] (-0.4,-3.6) rectangle ({7*\dx+0.4},-4.3);
\end{scope}
\foreach \nm/\col in {a/maskBlue, b/maskOrange, g/maskGreen, d/maskPurple, e/maskGray} {
  \foreach \tc in {0,...,6} {
    \pgfmathtruncatemacro\nx{\tc+1}
    \draw[->, draw=\col!85!black, line width=0.8pt] (\nm\tc) -- (\nm\nx);
  }
}
\foreach \tc/\lab in {0/\tau, 1/c, 2/c, 3/c, 4/\tau, 5/c, 6/\tau}
  \node[font=\small] at ({(\tc+0.5)*\dx},-0.08) {$\lab$};
\draw[decorate, decoration={brace, amplitude=4pt}, maskInk!80]
  ({1*\dx+0.1},0.25) -- ({4*\dx-0.1},0.25)
  node[midway, above=4pt, lbl] {$c^{-1}=c^3$};
\foreach \tc in {0,...,7}
  \node[font=\sffamily\scriptsize, maskInk!80] at ({\tc*\dx},-4.6) {\tc};
\node[font=\sffamily\scriptsize, maskInk!80, anchor=east] at (-0.5,-4.6) {Layer index};
\draw[maskRed, rounded corners=3pt, line width=0.9pt]
  ($(b7.north west)+(-0.12,0.12)$) rectangle
  ($(a7.south east)+(0.12,-0.12)$);
\end{tikzpicture}}
\caption{Exchange of activations at $u$ and $v=C(u)$ in seven layers
(Lemma~\ref{lem:matchinground}). Column $t$ shows the activations after $t$
masked transitions. Arrows trace the activations. The layer $\tau$ exchanges
the values at $u$ and $b=R(u)$ in adjacent clusters. The layer $c$ rotates
the cluster containing $u$ by one position along $C$. Since $C$ is directed,
$c^{-1}$ requires three layers. The product $\tau\,(c\tau c^{-1})\,\tau$
exchanges $\alpha$ and $\beta$ (red box) and restores the other three
activations to their original positions.}
\label{fig:gadget}
\end{figure}
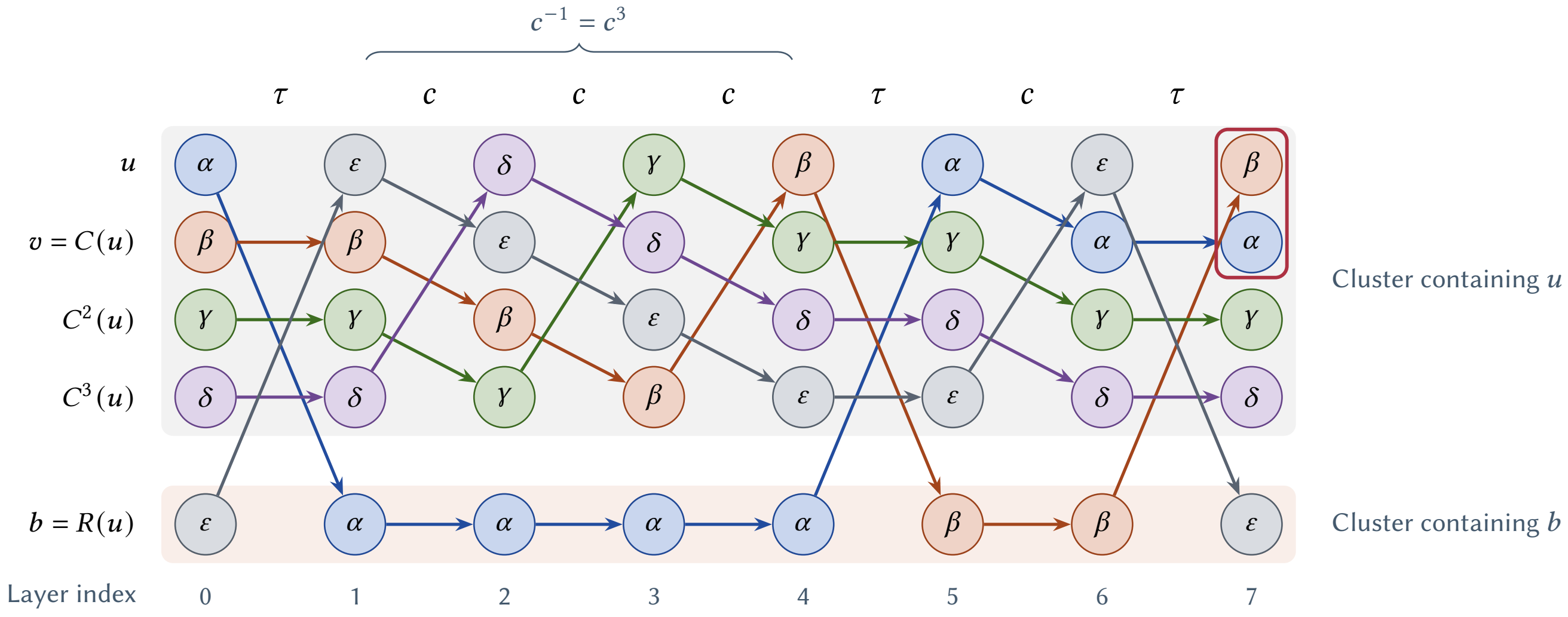

\begin{lemma}[Implementing one matching round]\label{lem:matchinground}
A matching round on $\Gamma_n$ takes at most $29$ transitions on
$A_n$ with binary weights, zero biases and nonnegative activations.
\end{lemma}
\begin{proof}
Exchange all matched $R$-pairs in one transition, using $I$ elsewhere.
Each remaining edge has endpoints $u,v=C(u)$ within a cluster. Let
$\tau$ swap $u$ and $b=R(u)$, and let $c$ rotate only the cluster of
$u$ along $C$. Both permutations are supported and $c$ fixes $b$.
Thus $c\tau c^{-1}=(v\ b)$ and $\tau(c\tau c^{-1})\tau=(u\ v)$.
Since $c^{-1}=c^3$, this costs seven steps in chronological order
$\tau,c,c,c,\tau,c,\tau$, restoring all other values
(Figure~\ref{fig:gadget}).

Perform one such exchange per participating cluster simultaneously
on one side of the bipartition of $G_n$. The temporary positions $b$
are distinct because $R$ is a permutation, and their clusters on the
opposite side do not rotate. Repeat for a possible second matched edge
in each four-cycle, then do both rounds on the other side. The cost is
$1+2\cdot2\cdot7=29$. ReLU preserves the permuted values.
\end{proof}

\begin{remark}[Scale of the routing depth]\label{rem:routingdepth}
A common depth $t$ supporting every permutation requires $3^t\ge n$
by counting possible ancestors of one output. The logarithmic matching
bound of \citet{Nen} requires stronger control of absolute eigenvalues.
Here $\Gamma_n$ is bipartite by position parity and has eigenvalue $-3$.
\end{remark}

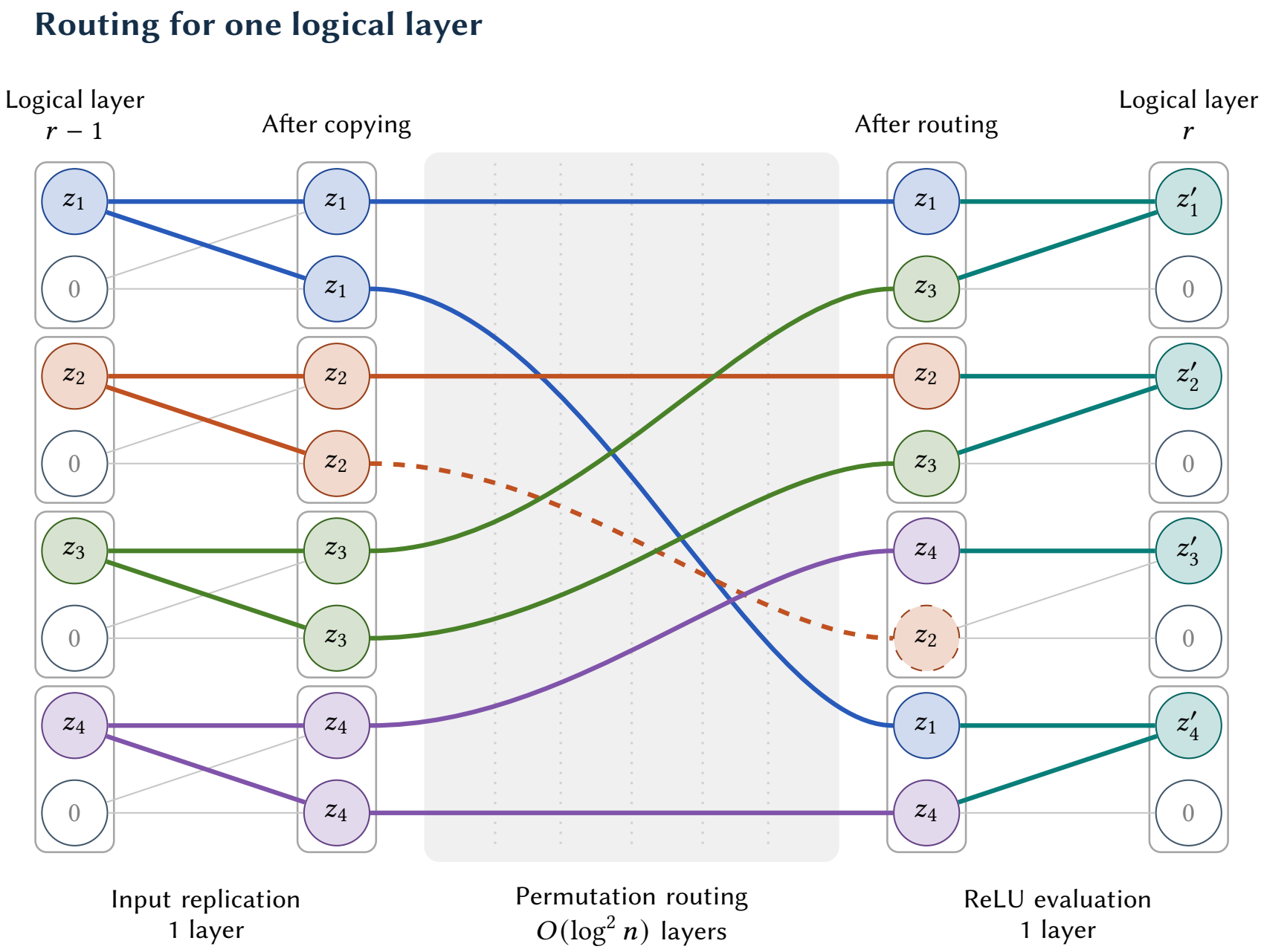
\begin{figure}[!htbp]
\noindent
\begin{minipage}[t]{0.65\linewidth}
\vspace{0pt}
\resizebox{\linewidth}{!}{\begin{tikzpicture}[figfonts,
  neuron/.style={circle, draw=maskInk!80, line width=0.4pt,
                 minimum size=6mm, inner sep=0pt, font=\sffamily\scriptsize},
  val/.style={neuron, fill=#1!22, draw=#1!80!black},
  zero/.style={neuron, fill=white, text=black!50},
  sw/.style={draw=black!35, rounded corners=3pt, line width=0.5pt,
             inner sep=1.5pt},
  idle/.style={black!22, line width=0.4pt},
  act/.style={line width=1.2pt},
  hdr/.style={font=\sffamily\scriptsize, anchor=south, align=center},
  lab/.style={font=\sffamily\scriptsize, align=center, text width=2.4cm},
]

\node[font=\sffamily\small\bfseries,text=maskInk, anchor=west] at (-0.5,0.8)
  {Routing for one logical layer};

\node[val=maskBlue] (A1) at (0,-0.8) {$z_1$};
\node[zero]   (A2) at (0,-1.6) {$0$};
\node[val=maskOrange] (A3) at (0,-2.4) {$z_2$};
\node[zero]   (A4) at (0,-3.2) {$0$};
\node[val=maskGreen] (A5) at (0,-4.0) {$z_3$};
\node[zero]   (A6) at (0,-4.8) {$0$};
\node[val=maskPurple] (A7) at (0,-5.6) {$z_4$};
\node[zero]   (A8) at (0,-6.4) {$0$};

\node[val=maskBlue] (B1) at (2.4,-0.8) {$z_1$};
\node[val=maskBlue] (B2) at (2.4,-1.6) {$z_1$};
\node[val=maskOrange] (B3) at (2.4,-2.4) {$z_2$};
\node[val=maskOrange] (B4) at (2.4,-3.2) {$z_2$};
\node[val=maskGreen] (B5) at (2.4,-4.0) {$z_3$};
\node[val=maskGreen] (B6) at (2.4,-4.8) {$z_3$};
\node[val=maskPurple] (B7) at (2.4,-5.6) {$z_4$};
\node[val=maskPurple] (B8) at (2.4,-6.4) {$z_4$};

\node[val=maskBlue] (C1) at (7.8,-0.8) {$z_1$};
\node[val=maskGreen] (C2) at (7.8,-1.6) {$z_3$};
\node[val=maskOrange] (C3) at (7.8,-2.4) {$z_2$};
\node[val=maskGreen] (C4) at (7.8,-3.2) {$z_3$};
\node[val=maskPurple] (C5) at (7.8,-4.0) {$z_4$};
\node[val=maskOrange, dashed] (C6) at (7.8,-4.8) {$z_2$};
\node[val=maskBlue] (C7) at (7.8,-5.6) {$z_1$};
\node[val=maskPurple] (C8) at (7.8,-6.4) {$z_4$};

\node[val=maskTeal] (D1) at (10.2,-0.8) {$z'_1$};
\node[zero]   (D2) at (10.2,-1.6) {$0$};
\node[val=maskTeal] (D3) at (10.2,-2.4) {$z'_2$};
\node[zero]   (D4) at (10.2,-3.2) {$0$};
\node[val=maskTeal] (D5) at (10.2,-4.0) {$z'_3$};
\node[zero]   (D6) at (10.2,-4.8) {$0$};
\node[val=maskTeal] (D7) at (10.2,-5.6) {$z'_4$};
\node[zero]   (D8) at (10.2,-6.4) {$0$};

\node[hdr] at (0,-0.35)    {Logical layer\\$r-1$};
\node[hdr] at (2.4,-0.35)  {After copying};
\node[hdr] at (7.8,-0.35)  {After routing};
\node[hdr] at (10.2,-0.35) {Logical layer\\$r$};

\begin{scope}[on background layer]
  \fill[black!6, rounded corners=4pt] (3.2,-0.35) rectangle (7.0,-6.85);
  \foreach \x in {3.85,4.45,5.1,5.75,6.35}
    \draw[black!18, dotted, line width=0.6pt] (\x,-0.45) -- (\x,-6.75);
  \foreach \c in {A,B,C,D}
    \foreach \k in {1,3,5,7} {
      \pgfmathtruncatemacro\m{\k+1}
      \node[sw, fit=(\c\k)(\c\m)] {};
    }
\end{scope}

\foreach \k/\col in {1/maskBlue,3/maskOrange,5/maskGreen,7/maskPurple} {
  \pgfmathtruncatemacro\m{\k+1}
  \draw[idle] (A\m) -- (B\k);
  \draw[idle] (A\m) -- (B\m);
  \draw[act,\col] (A\k) -- (B\k);
  \draw[act,\col] (A\k) -- (B\m);
}

\draw[act,maskBlue] (B1.east) .. controls (4.6,-0.8) and (6.2,-0.8) .. (C1.west);
\draw[act,maskBlue] (B2.east) .. controls (4.6,-1.6) and (6.2,-5.6) .. (C7.west);
\draw[act,maskOrange] (B3.east) .. controls (4.6,-2.4) and (6.2,-2.4) .. (C3.west);
\draw[act,maskOrange,dashed] (B4.east) .. controls (4.6,-3.2) and (6.2,-4.8) .. (C6.west);
\draw[act,maskGreen] (B5.east) .. controls (4.6,-4.0) and (6.2,-1.6) .. (C2.west);
\draw[act,maskGreen] (B6.east) .. controls (4.6,-4.8) and (6.2,-3.2) .. (C4.west);
\draw[act,maskPurple] (B7.east) .. controls (4.6,-5.6) and (6.2,-4.0) .. (C5.west);
\draw[act,maskPurple] (B8.east) .. controls (4.6,-6.4) and (6.2,-6.4) .. (C8.west);

\foreach \k in {1,3,7} {
  \pgfmathtruncatemacro\m{\k+1}
  \draw[idle] (C\m) -- (D\m);
  \draw[act,maskTeal] (C\k) -- (D\k);
  \draw[act,maskTeal] (C\m) -- (D\k);
}
\draw[idle] (C6) -- (D6);
\draw[idle] (C6) -- (D5);
\draw[act,maskTeal] (C5) -- (D5);

\node[lab] at (1.2,-7.35)  {Input replication\\1 layer};
\node[lab] at (5.1,-7.35)  {Permutation routing\\$O(\log^2 n)$ layers};
\node[lab] at (9.0,-7.35)  {ReLU evaluation\\1 layer};

\end{tikzpicture}}
\end{minipage}\hfill
\begin{minipage}[t]{0.31\linewidth}
\vspace{0pt}
\setlength{\emergencystretch}{2em}
\raggedright
\scriptsize
\caption{\rightskip=0pt plus 1fil\relax Simulation of one logical layer.
The activations $z_1,\dots,z_4$ of layer $r-1$ occupy even positions.
The first masked layer duplicates each activation along the colored edges.
Gray edges have weight zero. Matching rounds (dotted) route the copies
to the required positions. The last layer computes $z'_1,\dots,z'_4$
and restores the zeros. The dashed copy of $z_2$ is unused. In $A_n$
(Figure~\ref{fig:portmask}), replication uses the pair $(u,R(u))$ and
evaluation uses $(C^{-1}u,u)$.}
\label{fig:block}
\end{minipage}
\end{figure}
\begin{proof}[Proof of Theorem~\ref{thm:compiler}]
Use the even positions $\mathcal O$ for storage (Figure~\ref{fig:block}). At $p_j\in\mathcal O$
take $D_j=\{p_j,R(p_j)\}$ for copying and $H_j=\{p_j,C^{-1}p_j\}$
for computation. Both families partition the positions by parity, and
the required edges lie in $I+R$ and $I+C$, respectively.
Use $\operatorname{rt}(\Gamma_n)$ matching rounds, allowing empty
matchings. Padding each round in Lemma~\ref{lem:matchinground} with
identities gives $q=29\,\operatorname{rt}(\Gamma_n)$ transitions.
Thus every target row at $p_j$ computes
$\ReLU(\theta_j h_{p_j}+\theta'_j h_{C^{-1}p_j}+\beta_{r,j})$
from the routed vector $h$, with coefficients from row $j$ of $B_r$
or zeros. The block construction gives~\eqref{eq:compilerresources} by
Lemma~\ref{lem:routingnumber} with $\gamma=\gamma_R$.
Lemma~\ref{thm:completion} supplies the spectral bound.
\end{proof}

For a deterministic decoder, breadth-first search from the identity
with all matchings as moves yields both the maximum distance
$\operatorname{rt}(\Gamma_n)$ and a schedule for each permutation.
This finite search can visit $n!$ states.

\subsection{A repeated shuffle-exchange mask}\label{app:shuffle}\label{app:sparse}

\begin{proposition}[Explicit logarithmic routing depth]\label{prop:shuffle}
For every $n=2^m\ge16$ there exists a binary three-regular mask $A'_n$ with
$$
 \sigma_2(A'_n/3)\le\rho'
 :=\sqrt{1-\frac{4\gamma_R}{9(\gamma_R+16)}}<0.9928
$$
that satisfies the representation and precision conclusions of
Theorem~\ref{thm:compiler} with
$$
 S'_n=3\log_2 n+1,\qquad L=1+(T+1)S'_n,\qquad P\le4nL+3 .
$$
\end{proposition}

Let $\Pi$ rotate the $m$ bits of each label $0,\ldots,n-1$ one place
to the left, and let $X$ flip the least significant bit. For $s=n/2$,
$$
 U_k=\{k,k+s\},\qquad V_k=\{2k,2k+1\}=\Pi U_k,\qquad 0\le k<s .
$$
Thus $(I+X)\Pi$ connects both members of $U_k$ to both members of
$V_k$. A \emph{pass} is $D\Pi$ where $D$ fixes or exchanges each
pair $V_k$ independently.

\begin{lemma}[Classical shuffle-exchange bound]\label{lem:shuffle-routing}
Every permutation of $n=2^m$ positions, $m\ge1$, is a product of
exactly $R_n=3m-1$ passes.
\end{lemma}
\begin{proof}
To recover the count of \citet{wu1981universality} in our convention,
write $r$ switch stages separated by perfect shuffles as
$B=D_r\Pi D_{r-1}\cdots\Pi D_1$. For $n>8$, \citet{varma1988} give
rearrangeability with $r=3m-4$, and for $n=8$ this gives the five stages
of \citet{raghavendra1987}. At $n=4$ take $r=3$. Since $\Pi^2=I$,
$D_3(\Pi D_2\Pi^{-1})D_1$ switches the low, high and low bits in
succession, the four-input Bene\v{s} network \citep{benes1964}.
At $n=2$ take $r=1$. Inverting $B$ gives the equivalent convention
with the opposite shuffle direction.

Prepending one shuffle gives $B\Pi$, a product of $r$ passes.
Append $u=R_n-r$ pure shuffles. Requesting $B=\Pi^{-u}\tau\Pi^{-1}$
gives exactly $\Pi^u B\Pi=\tau$ in physical coordinates.
\end{proof}

\begin{proof}[Proof of Proposition~\ref{prop:shuffle}]
Orient the graph of Lemma~\ref{lem:auxiliary} on $s$ vertices along
an Euler circuit. At $k$ assign outgoing arcs bijectively to $U_k$
and incoming arcs to $V_k$. Let $Q'$ send the assigned input of
each arc to its assigned output. Then
$$
   A'_n=(I+X)\Pi+Q',\qquad A'_n\Pi^{-1}=I+X+Q'\Pi^{-1}.
$$
There are no loops, so the permutation $Q'$ sends every input of $U_k$
outside $V_k$, giving three disjoint permutation supports and hence a binary
three-regular mask. The permutation
$Q'\Pi^{-1}$ sends one element of $V_k$ to $V_l$ per arc $k\to l$.
Thus the pair-averaging argument in Lemma~\ref{mesh:gap} applies to
$A'_n\Pi^{-1}$ with $\gamma=\gamma_R$. Right permutation preserves
singular values.

The two elements of $U_k$ differ only in the first bit. Store coordinate
$k$ at its unique member $p_k$ of even Hamming weight. The elements of
$V_l$ differ only in the last bit, so it too has one such position.
Thus
$p_k\in V_{l(k)}$ defines a bijection $k\mapsto l(k)$. In the
common block construction take $D_k=V_k$ and $H_k=U_{l(k)}$.
The full switches allow copying from $p_k$ and computing at $p_k$,
while Lemma~\ref{lem:shuffle-routing} gives $q=R_n$ intervening passes.
Thus $S'_n=q+2=3m+1$. All transitions give $Q'$ weight zero.
\end{proof}

\paragraph{Depth bounds for shuffle routing.}
In Corollary~\ref{cor:generalrepresentation} replace the routing factor
$\log_2^2(w+E+2)$ by $\log_2(w+E+2)$. For dense layers at width
$O(w^2)$, copying and summation trees still cost another factor
$O(\log w)$ (Appendix~\ref{app:transfer}). Likewise
Corollary~\ref{thm:approximation} and Proposition~\ref{thm:bounded}
can use $\log_2 n$ in place of $\log_2^2 n$ with unchanged
interpolation error, activation bounds, dyadic precision and order of
encoding length.

\paragraph{Verification of routing schedules.}
We checked every transition against the mask and verified the final
labels for $1{,}000$ sampled matching rounds on the $32$ ports of
$K_{4,4}$. For shuffle routing, we constructed $3m-1$ passes from a
Bene\v{s} schedule, reversing the first $m-1$ bits of the labels offline
by exclusive-or operations. In the frame following $\Pi^t$ the logical
target is $\Pi^{-R_n}\tau=\Pi\tau$. We checked support and final physical
labels for every permutation at $n=2,4,8$ and for $100$ sampled permutations
at each of $n=16,32,64,128,256$. Both sampling steps used a single
pseudorandom sequence with seed $907$.
The small cases test the switches alone.

\begin{remark}[Cost of parameter errors during routing]\label{thm:stability}
The two constructions preserve coefficients, but copying increases exposure to parameter errors. Suppose each permitted weight and bias, including zeros, placement and affine readout, changes by at most $\eta$ in absolute value. Let $U\ge1$ bound clean hidden activations, $a$ be the two readout weights, $\alpha_r=\max(1,\|B_r\|_\infty)$ in maximum absolute row-sum norm and $G_r=\prod_{j=r+1}^T\alpha_j$. For either block length $S$ and $L=1+(T+1)S$, the resulting network $\widetilde F$ satisfies
$$
 \|\widetilde F-F\|_\infty
 \le(\|a\|_1+2\eta)\eta(3U+1)e^{3\eta L}
             \left(1+S\sum_{r=0}^T G_r\right)+\eta(2U+1).
$$
Adapt the spectral-norm argument of \citet[Lemma~2]{neyshabur2018} to absolute errors in the maximum norm. A hidden layer with absolute row sums bounded by $\mu\ge1$ sends an error $E$ to at most $\mu e^{3\eta}E+\eta(3U+1)$ by the three-slot constraint. Only the computation rows need $\mu=\alpha_r$ instead of one. In the iterated bound the suffix products, excluding the common exponential, sum to
$G_0+\sum_{r=1}^T((S-1)G_{r-1}+G_r)+S=1+S\sum_{r=0}^T G_r$
by counting placement, computation blocks and terminal routing. The readout gives the display. For nonexpansive $B_r$ the parenthesis is exactly $L$, and for $3\eta L\le1$ the exponential is at most $e$. Table~\ref{tab:precision} measures arithmetic rounding, a separate source of error.
\end{remark}
\section{Uniform approximation by batched interpolation}\label{app:interpolation}\label{sec:approx}

We prove Corollary~\ref{thm:gridmain} by scheduling a simplicial interpolant
with fan-in and fan-out at most two. Throughout Appendices~\ref{app:interpolation}--\ref{app:composition},
$S$ denotes the cost per layer, $S_n=O(\log_2^2 n)$
for $A_n$ (Theorem~\ref{thm:compiler}) or $3\log_2 n+1$ for $A'_n$
(Proposition~\ref{prop:shuffle}). The input and readout positions stay fixed.

For integers $d,K\ge1$ let $V_K=\{0,\ldots,K\}^d$, $N=(K+1)^d$ and
$F_c=\sum_{v\in V_K}c_v\psi_v$, where
\begin{equation}\label{eq:hat}
 \psi_v(x)=\relu{1-\max_i\relu{Kx_i-v_i}-\max_i\relu{v_i-Kx_i}}.
\end{equation}
These are the nodal basis functions (hat functions) of the Kuhn triangulation \citep{kuhn1960}. For a description of the simplices, see \citet[Definition~6.1]{hong2025}.
Indeed, setting $z_0=0$ and $z_i=Kx_i-v_i$ reduces the spike formula
$\relu{\min_{0\le i,j\le d}(1+z_i-z_j)}$ of
\citet[full version, Section~4.2]{yarotsky2018} to~\eqref{eq:hat}.
See also \citet{hexu2024} for finite elements and
\citet[Lemma~7.7]{hong2025} for alternating orientations.

\begin{figure}[!htbp]
\centering
\begin{tikzpicture}[figfonts,
  gp/.style={circle, fill=maskInk!80, minimum size=1.5mm, inner sep=0pt},
  vp/.style={circle, fill=maskTeal!80!black, minimum size=2.4mm, inner sep=0pt},
  lbl/.style={font=\sffamily\scriptsize},
  ttl/.style={font=\sffamily\small\bfseries,text=maskInk, anchor=west},
]
\node[ttl] at (-0.35,3.75) {(a) Triangulated grid, $K=3$};
\begin{scope}[scale=1.05]
  \fill[maskTeal!25] (3,1) -- (3,2) -- (2,2) -- (1,1) -- (1,0) -- (2,0) -- cycle;
  \draw[maskTeal!80!black, line width=0.9pt]
        (3,1) -- (3,2) -- (2,2) -- (1,1) -- (1,0) -- (2,0) -- cycle;
  \foreach \i in {0,...,3} {
    \draw[black!45, line width=0.5pt] (\i,0) -- (\i,3);
    \draw[black!45, line width=0.5pt] (0,\i) -- (3,\i);
  }
  \foreach \i in {0,1,2}
    \foreach \j in {0,1,2}
      \draw[black!30, line width=0.4pt] (\i,\j) -- (\i+1,\j+1);
  \foreach \i in {0,...,3}
    \foreach \j in {0,...,3}
      \node[gp] at (\i,\j) {};
  \node[vp] (v) at (2,1) {};
  \node[lbl, text=maskInk] at (1.77,1.22) {$v$};
  \node[lbl, maskTeal!60!black, fill=white, inner sep=1pt] at (3.55,1.5) {$\operatorname{supp}\psi_v$};
  \node[lbl, anchor=north] at (1.5,-0.12) {$Kx_1$};
  \node[lbl, anchor=east]  at (-0.12,1.5) {$Kx_2$};
\end{scope}

\node[ttl] at (4.9,3.75) {(b) Local coordinates $Kx=a+r$};
\begin{scope}[shift={(6.3,0.05)}, scale=2.85]
  \fill[maskBlue!14] (0,0) -- (1,0) -- (1,1) -- cycle;
  \fill[black!4] (0,0) -- (0,1) -- (1,1) -- cycle;
  \draw[maskInk!80, line width=0.6pt] (0,0) rectangle (1,1);
  \draw[maskInk!80, line width=0.6pt] (0,0) -- (1,1);
  \node[lbl, maskBlue!70!black] at (0.59,0.088) {$r_1\ge r_2$};
  \node[lbl, maskInk!80] at (0.27,0.75) {$r_2\ge r_1$};
  \coordinate (x) at (0.58,0.36);
  \draw[maskOrange, dashed, line width=0.5pt] (x) -- (0,0);
  \draw[maskOrange, dashed, line width=0.5pt] (x) -- (1,0);
  \draw[maskOrange, dashed, line width=0.5pt] (x) -- (1,1);
  \fill[maskOrange] (x) circle (0.028);
  \node[lbl,below=4.2pt,inner sep=1pt] at (x) {$x$};
  \foreach \p in {(0,0),(1,0),(1,1),(0,1)}
    \fill[maskInk!80] \p circle (0.022);
  \node[lbl, anchor=north east, align=right] at (0,0)
    {$a$\\ \textcolor{maskOrange!85!black}{$1-r_1$}};
  \node[lbl, anchor=north west, align=left] at (1,0)
    {$a+e_1$\\ \textcolor{maskOrange!85!black}{$r_1-r_2$}};
  \node[lbl, anchor=south west, align=left] at (1,1)
    {\textcolor{maskOrange!85!black}{$r_2$}\\ $a+e_1+e_2$};
  \node[lbl, anchor=south east, align=right] at (0,1)
    {\textcolor{maskOrange!85!black}{$0$}\\ $a+e_2$};
\end{scope}
\end{tikzpicture}
\caption{Hat functions of the Kuhn triangulation in two dimensions.
(a)~Each grid cell is split along its main diagonal into two simplices.
The hat function $\psi_v$ of~\eqref{eq:hat} equals one at $v/K$, vanishes at
every other grid point and is affine on each simplex. Its support (shaded)
is the hexagon formed by the six simplices incident to $v/K$.
(b)~Write $Kx=a+r$ with $a$ the integer index of the cell and $r\in[0,1]^2$. The ordering
of the coordinates of $r$ selects the simplex containing $x$. If
$r_1\ge r_2$, only the hat functions indexed by $a$, $a+e_1$ and $a+e_1+e_2$ can be nonzero at
$x$. Their values, shown in orange, are $1-r_1$, $r_1-r_2$ and $r_2$. These correspond to the
successive initial segments in the proof of Lemma~\ref{lem:hats}, and they
sum to one.}
\label{fig:kuhn}
\end{figure}
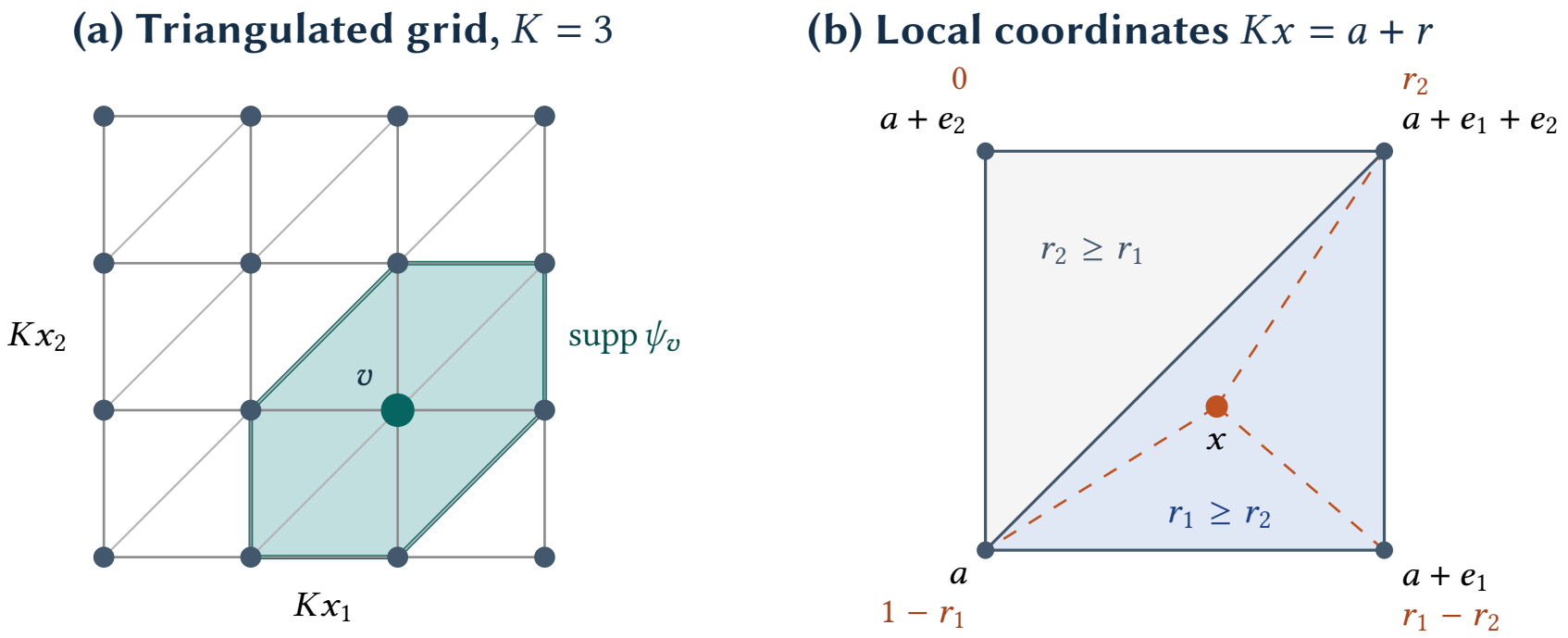
\begin{lemma}[Nodal interpolation]\label{lem:hats}
On $[0,1]^d$,
\begin{equation}\label{eq:pou}
 \psi_v\ge0,\qquad \sum_v\psi_v=1,\qquad
 \psi_v(x)>0\ \Longrightarrow\ \norm{x-v/K}_\infty<1/K.
\end{equation}
For $f$ continuous on the cube and $|c_v-f(v/K)|\le\delta$,
\begin{equation}\label{eq:interperror}
 \norm{F_c-f}_\infty\le\omega_f(1/K)+\delta,\qquad
 \norm{F_c-F_{c'}}_\infty\le\max_v|c_v-c'_v|.
\end{equation}
The interpolant stays in any interval containing all $c_v$.
\end{lemma}
\begin{proof}
On each simplex, the hat functions associated with its vertices are the barycentric coordinates. All other hat functions vanish there. Indeed, order the fractional cell coordinates $r_i$ of $Kx$ decreasingly. The vertices correspond to successive initial segments of this order. Their weights are the consecutive differences in $(1,r_{(1)},\ldots,r_{(d)},0)$ by~\eqref{eq:hat} (Figure~\ref{fig:kuhn}).
Positivity in~\eqref{eq:hat} requires $|Kx_i-v_i|<1$ for every $i$.
Thus $F_c(x)$ averages coefficients within $\omega_f(1/K)+\delta$
of $f(x)$, using the maximum-norm modulus. Convexity gives both
remaining assertions.
\end{proof}

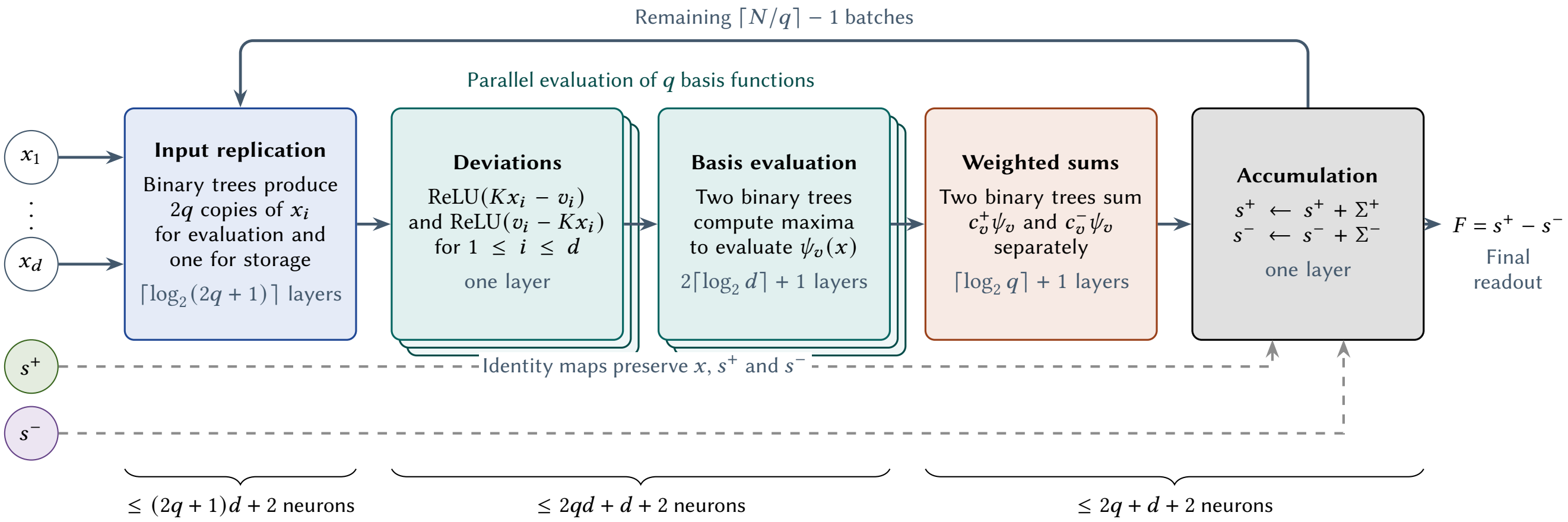
\begin{figure}[!htbp]
\centering
\resizebox{\linewidth}{!}{\begin{tikzpicture}[figfonts,
  >={Stealth[length=2mm]},
  stage/.style={draw=#1!80!black, fill=#1!12, rounded corners=3pt,
                line width=0.6pt, minimum width=2.6cm, text width=2.45cm,
                minimum height=2.6cm, align=center, font=\sffamily\scriptsize,
                inner sep=2pt},
  par/.style={stage=#1, double copy shadow={shadow xshift=2.5pt,
              shadow yshift=-2.5pt, draw=#1!60!black, fill=#1!6}},
  io/.style={circle, draw=maskInk!80, fill=white, minimum size=6mm,
             inner sep=0pt, font=\sffamily\scriptsize},
  flow/.style={->, maskInk!80, line width=0.9pt},
  mem/.style={->, black!45, line width=0.8pt, dashed},
  lbl/.style={font=\sffamily\scriptsize, align=center},
  dep/.style={maskInk!80},
]
\node[io] (x1) at (0,0.75)  {$x_1$};
\node[lbl] at (0,0.2) {$\vdots$};
\node[io] (xd) at (0,-0.45) {$x_d$};
\node[io, draw=maskGreen!80!black, fill=maskGreen!15] (sp) at (0,-1.6)  {$s^+$};
\node[io, draw=maskPurple!80!black, fill=maskPurple!15] (sm) at (0,-2.35) {$s^-$};

\node[stage=maskBlue] (copy) at (2.35,0)
  {\textbf{Input replication}\\[3pt] Binary trees produce\\ $2q$ copies of $x_i$\\ for evaluation and\\
   one for storage\\[3pt] \textcolor{maskInk!80}{$\lceil\log_2(2q+1)\rceil$ layers}};
\node[par=maskTeal] (dev) at (5.35,0)
  {\textbf{Deviations}\\[3pt] $\ReLU(Kx_i-v_i)$\\ and $\ReLU(v_i-Kx_i)$\\ for $1\le i\le d$\\[3pt]
   \textcolor{maskInk!80}{one layer}};
\node[par=maskTeal] (max) at (8.35,0)
  {\textbf{Basis evaluation}\\[3pt] Two binary trees\\ compute maxima\\ to evaluate $\psi_v(x)$\\[3pt]
   \textcolor{maskInk!80}{$2\lceil\log_2 d\rceil+1$ layers}};
\node[stage=maskOrange] (sum) at (11.35,0)
  {\textbf{Weighted sums}\\[3pt] Two binary trees sum\\ $c_v^+\psi_v$ and $c_v^-\psi_v$\\ separately\\[3pt]
   \textcolor{maskInk!80}{$\lceil\log_2 q\rceil+1$ layers}};
\node[stage=black] (upd) at (14.35,0)
  {\textbf{Accumulation}\\[3pt] $s^+\gets s^++\Sigma^+$\\ $s^-\gets s^-+\Sigma^-$\\[3pt]
   \textcolor{maskInk!80}{one layer}};

\draw[flow] (x1.east) -- (copy.west |- x1.east);
\draw[flow] (xd.east) -- (copy.west |- xd.east);
\draw[flow] (copy) -- (dev);
\draw[flow] (dev) -- (max);
\draw[flow] (max) -- (sum);
\draw[flow] (sum) -- (upd);
\node[lbl, maskTeal!60!black] at (6.85,1.6) {Parallel evaluation of $q$ basis functions};

\draw[mem] (sp.east) -- (13.95,-1.6) -- (13.95,-1.3);
\draw[mem] (sm.east) -- (14.75,-2.35) -- (14.75,-1.3);
\node[lbl, maskInk!80, fill=white, inner sep=1pt] at (6.9,-1.6)
  {Identity maps preserve $x$, $s^+$ and $s^-$};

\draw[flow, rounded corners=4pt] (upd.north) -- ++(0,0.75) -| (copy.north)
  node[pos=0.25, above, lbl] {Remaining $\lceil N/q\rceil-1$ batches};

\node[lbl, anchor=west] (out) at (15.85,0) {$F=s^+-s^-$};
\draw[flow] (upd.east) -- (out.west);
\node[lbl, maskInk!80] at (16.6,-0.5) {Final\\readout};

\draw[decorate, decoration={brace, amplitude=5pt, mirror}]
  (1.05,-2.75) -- (3.65,-2.75)
  node[midway, below=5pt, lbl] {$\le(2q+1)d+2$ neurons};
\draw[decorate, decoration={brace, amplitude=5pt, mirror}]
  (4.05,-2.75) -- (9.65,-2.75)
  node[midway, below=5pt, lbl] {$\le 2qd+d+2$ neurons};
\draw[decorate, decoration={brace, amplitude=5pt, mirror}]
  (10.05,-2.75) -- (15.65,-2.75)
  node[midway, below=5pt, lbl] {$\le 2q+d+2$ neurons};
\end{tikzpicture}}
\caption{Batched interpolation in Lemma~\ref{lem:batchprogram}. Binary trees replicate the inputs, evaluate $q$ basis functions and sum the terms with coefficients $c_v^\pm=\relu{\pm c_v}$ separately. Braces indicate width bounds including stored values. Dashed lines carry the running sums.}
\label{fig:pipeline}
\end{figure}
\begin{lemma}[Batched evaluation]\label{lem:batchprogram}
For $1\le q\le N$ integral and $B=\ceil{N/q}$, a network of the
form~\eqref{eq:program} computes $F_c$ exactly, with wiring independent
of $c$, width at most $8q(d+1)$ and depth
\begin{equation}\label{eq:logicalbatch}
 T=B D_{d,q},\qquad
 D_{d,q}=\ceil{\log_2(2q+1)}+2\ceil{\log_2 d}+\ceil{\log_2 q}+4 .
\end{equation}
All parameters and hidden activations have magnitude at most
\begin{equation}\label{eq:largerange}
 U=\max\{1,K,\max_v|c_v|\}.
\end{equation}
\end{lemma}
\begin{proof}
Process $q$ vertices per batch, padding the last with zero-weight terms.
Carry the two initially zero sums $s^\pm$ by identity copies.
Figure~\ref{fig:pipeline} shows the stages of a batch.

\emph{Copy and evaluate.} Balanced binary trees make $2q+1$ copies per
coordinate in $\ceil{\log_2(2q+1)}$ layers, padding shorter paths by
identities. Reserve one leaf per coordinate for the next batch and use the rest
in one layer computing the $2qd$ deviations in~\eqref{eq:hat}.
Reduce each maximum in parallel in $2\ceil{\log_2 d}$ layers.
Each pair $a,b\ge0$ maps to $(\relu{a-b},b)$ and then to its sum
$\max(a,b)$, using $b$ twice. Carry unmatched entries unchanged.
One additional layer evaluates all $q$ hat functions.

\emph{Accumulate.} In one layer form both $\relu{\pm c_v}\psi_v$,
reserving both edges even at zero. Two binary trees of depth
$\ceil{\log_2 q}$ sum the respective products. One layer adds the
totals to $s^\pm$. The final readout returns $s^+-s^-$.

This gives~\eqref{eq:logicalbatch}. Every row and column uses at most
two edges. Including storage, copying, evaluation and accumulation
need at most $(2q+1)d+2$, $2qd+d+2$ and $2q+d+2$ neurons respectively,
so zero padding gives the stated width. Deviations and maxima lie in
$[0,K]$, and all partial sums of either sign are bounded by
$\max_v|c_v|\sum_v\psi_v$. All parameters except the coefficient pairs
are integers of magnitude at most $K$.
\end{proof}

\begin{corollary}[Depth and parameter bounds for both masks]\label{thm:approximation}
Under the hypotheses of Lemma~\ref{lem:hats}, take a power of two
$n\ge16(d+1)$ and an integer $1\le q\le\min\{N,n/(16(d+1))\}$.
Either repeated mask realizes $F=F_c$ with bound~\eqref{eq:largerange} and
\begin{align}
 \norm{F-f}_\infty&\le\omega_f(1/K)+\delta,\label{eq:approxerror}\\
 L&=1+(BD_{d,q}+1)S,\qquad P\le4nL+3.\label{eq:approxdepth}
\end{align}
\end{corollary}
\begin{proof}
Lemma~\ref{lem:batchprogram} uses width at most $n/2$.
Both routing constructions add only copies, permutations and zeros
between computations. Counting placement, $T$ blocks and a terminal
block gives~\eqref{eq:approxdepth} by~\eqref{eq:slots}.
Lemma~\ref{lem:hats} gives the error.
\end{proof}

Since $D_{d,q}=O(\log_2((d+1)(q+1)))$, this proves
Corollary~\ref{thm:gridmain}. Taking the least power of two
$n\ge16q(d+1)$ gives $L=O(B\log_2^3((d+1)(q+1)))$ on $A_n$.
In particular, $q=1$ gives
\begin{equation}\label{eq:narrow}
 n<32(d+1),\qquad L=O(N\log_2^3(d+1)),\qquad
 P=O((d+1)N\log_2^3(d+1)).
\end{equation}
For $A'_n$ reduce both logarithmic exponents from three to two.

\begin{corollary}\label{cor:universality}
At any fixed power of two $n\ge16(d+1)$ both masks approximate
every continuous $f$ uniformly and in $L^p$, $1\le p\le\infty$.
\end{corollary}
\begin{proof}
Take $q=1$, exact samples and $K\to\infty$ in~\eqref{eq:approxerror}.
Uniform continuity and the cube's unit volume suffice.
\end{proof}

Let $\HH_{\beta,H,M}$ consist of functions on the cube with
$\norm{f}_\infty\le M$ and $\omega_f(r)\le Hr^\beta$, where
$0<\beta\le1$ and $H,M\ge0$. Take $0<\varepsilon\le1$.

\begin{corollary}[Separate parameter storage]\label{cor:holder}
For $f\in\HH_{\beta,H,M}$ choose
\begin{equation}\label{eq:holderK}
 K=\max\{1,\ceil{(2H/\varepsilon)^{1/\beta}}\},\qquad N=(K+1)^d .
\end{equation}
Corollary~\ref{thm:approximation} achieves error $\le\varepsilon$
with dyadic parameters of magnitude $\le\max\{1,K,M+1\}$ using
\begin{equation}\label{eq:wordbits}
 b=1+\ceil{\log_2(2+K+M)}+\ceil{\log_2(1/\varepsilon)}
 \quad\text{bits per parameter}.
\end{equation}
\end{corollary}
\begin{proof}
The last term gives enough fractional bits to round samples within
$\varepsilon/2$. The first two cover sign and integer part
by~\eqref{eq:largerange}, since $|c_v|\le M+1$.
As $HK^{-\beta}\le\varepsilon/2$,
\eqref{eq:approxerror} suffices.
\end{proof}
For fixed class parameters and $H>0$, $N=\Theta(\varepsilon^{-d/\beta})$.
Equation~\eqref{eq:narrow} uses $O(N)$ slots of $O(\log(1/\varepsilon))$
bits each. For $H=0$ one interval suffices.

\section{Bounded parameters and optimal description length}\label{app:precision}\label{sec:precision}

\begin{proposition}[Clipped interpolation]\label{thm:bounded}
For $n,q$ as in Corollary~\ref{thm:approximation}, $K=2^k$,
$k\ge0$ integral and $|c_v|\le M_0$, either mask realizes $F_c$ with
\begin{equation}\label{eq:boundeddepth}
 L=1+\bigl(B(D_{d,q}+2k)+1\bigr)S,\qquad P\le4nL+3 .
\end{equation}
All parameters and activations have magnitude at most $\max\{2,M_0\}$.
If $c_v$ are dyadic with at most $t$ fractional bits, $\max\{k,t\}$
fractional bits suffice throughout the parameter list.
\end{proposition}
\begin{proof}
For $0\le z\le1$ use two layers
\begin{equation}\label{eq:saturation}
 z\mapsto (u,v)=(\relu{2z},\relu{2z-1})
 \mapsto\relu{u-v}=\min\{2z,1\}.
\end{equation}
Apply this $k$ times to $\relu{\pm(x_i-v_i/K)}$ to obtain the
deviations of~\eqref{eq:hat} clipped at one. Clipping commutes with
maxima and leaves the hat function unchanged since either maximum reaching one
forces a zero output. This adds $2k$ layers per batch and uses at most
$4qd+d+2\le8q(d+1)$ neurons, including storage. The new operations use
each input at most twice and have parameters and activations bounded
by two. Only $v_i/K$ and the coefficient pairs can require fractional
bits. Lemma~\ref{lem:batchprogram}'s partial sum bound still applies.
Routing gives~\eqref{eq:boundeddepth}, hence
$L=O(B(1+k+\log_2(d+1)+\log_2(q+1))\log_2^2 n)$ on $A_n$,
with $\log_2 n$ replacing $\log_2^2 n$ on $A'_n$.
\end{proof}

\paragraph{Decoder inputs.}
Fix the architecture and a decoder mapping $\mathcal B$ bits to its
entire parameter list for given $d,\beta,H,M,\varepsilon$. Only the
string varies with $f$. We count transmitted bits, excluding decoder
storage and running time. Separate storage costs $bP$ bits
\citep[see also][]{ou2024}. We adapt neighboring differences
\citep[full version, Section~5.2]{yarotsky2018}
and tree coding \citep[Section~3.1.2]{cheng2026} by decoding externally
along a single path.

\begin{lemma}[Reflected order]\label{lem:gridpath}
$V_K$ admits an ordering $v^{(1)},\ldots,v^{(N)}$ with successive vertices
one unit apart along a single axis.
\end{lemma}
\begin{proof}
Start with increasing order in one dimension. In successive slices
along each new axis alternate the previous order and its reverse,
so slice boundaries preserve every other coordinate.
\end{proof}

\begin{proposition}[Delta coding]\label{thm:codeupper}
For $\HH_{\beta,H,M}$ and $0<\varepsilon\le1$ use~\eqref{eq:holderK}.
At the width in~\eqref{eq:narrow}, either mask admits a fixed decoder
achieving uniform error at most $\varepsilon$ with
\begin{equation}\label{eq:codeupper}
 \mathcal B\le\ceil{\log_2(3+8M/\varepsilon)}+3(N-1).
\end{equation}
For Proposition~\ref{thm:bounded} round $K$ up to a power of two
and recompute $N$ in this bound.
\end{proposition}
\begin{proof}
With a fixed tie rule, set $m_i=\operatorname{round}(f(v^{(i)}/K)/\zeta)$
and $c_{v^{(i)}}=\zeta m_i$, where
\begin{equation}\label{eq:quantum}
 \zeta=2^{-\ceil{\log_2(2/\varepsilon)}},\qquad
 \varepsilon/4<\zeta\le\varepsilon/2.
\end{equation}
The error is at most $HK^{-\beta}+\zeta/2\le3\varepsilon/4$.
By Lemma~\ref{lem:gridpath},
$\zeta|m_i-m_{i-1}|\le HK^{-\beta}+\zeta\le\varepsilon/2+\zeta<3\zeta$.
Thus three bits encode each difference in $\{-2,\ldots,2\}$.
There are at most $2\ceil{M/\zeta}+1\le3+8M/\varepsilon$ initial values.

Cumulative addition recovers the integers and hence both coefficient
weights. Invalid strings, including any giving $|c_v|>M+\zeta/2$,
decode to all-zero samples. The $q=1$ schedule reserves both edges
regardless of sign, so the decoder can fix all routes and remaining
parameters in advance. Rounding up to $\widehat K=2^{\ceil{\log_2 K}}$
only decreases the error bounds and gives $(\widehat K+1)^d\le2^d N$.
Apply Proposition~\ref{thm:bounded} with $M_0=M+\zeta/2$.
\end{proof}

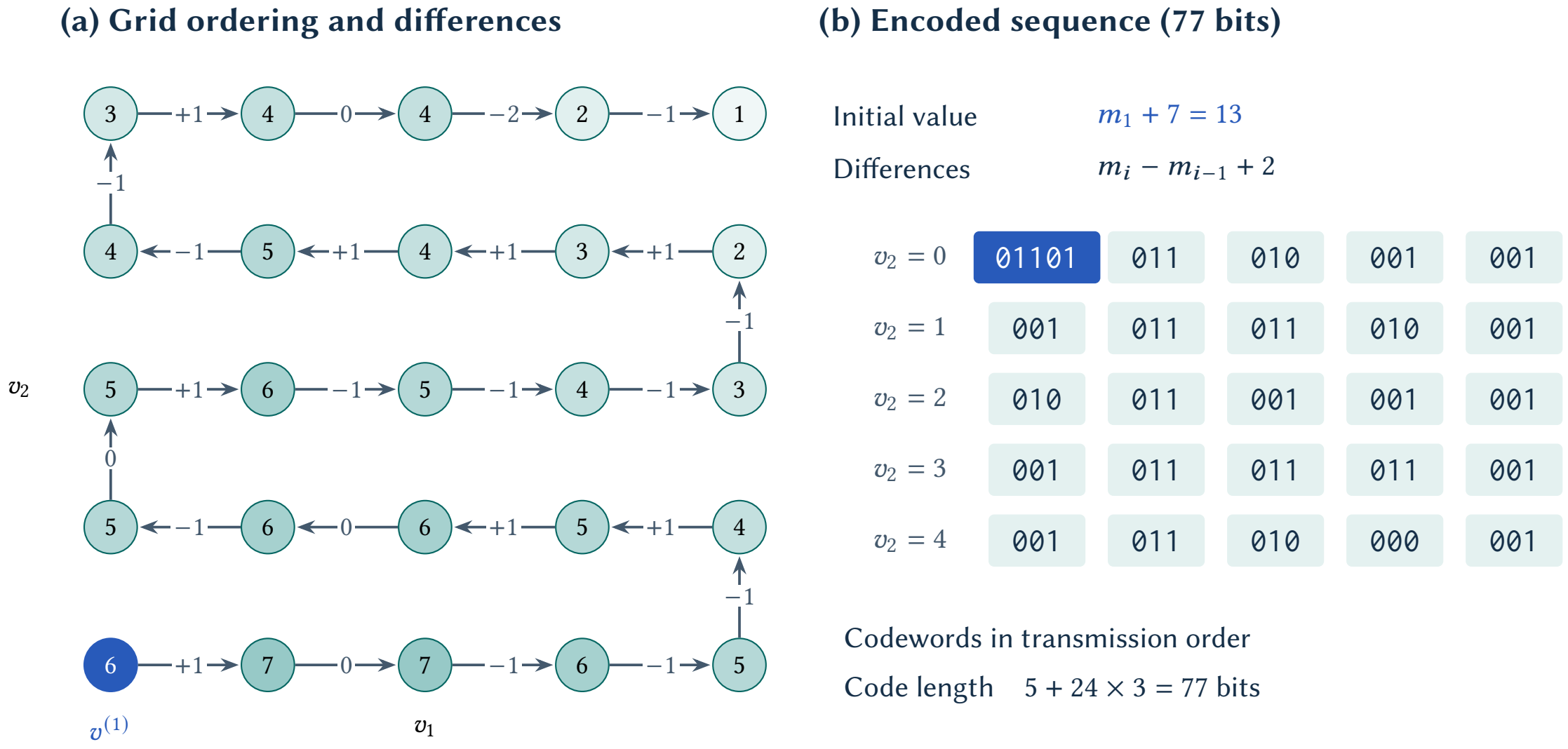
\begin{figure}[!htbp]
\centering
\begin{tikzpicture}[figfonts,
  >={Stealth[length=1.7mm]},
  gv/.style={circle, draw=maskInk!80, fill=white, line width=0.4pt,
             minimum size=5mm, inner sep=0pt, font=\sffamily\scriptsize},
  first/.style={gv, fill=maskBlue, draw=maskBlue, text=white},
  pstep/.style={->, maskInk!80, line width=0.7pt, shorten >=0.5pt},
  dl/.style={font=\scriptsize, fill=white, inner sep=0.6pt},
  lbl/.style={font=\sffamily\scriptsize},
  ttl/.style={font=\sffamily\small\bfseries,text=maskInk, anchor=west},
  bit/.style={fill=maskBlue!7, rounded corners=1.5pt, inner sep=0pt,
              text=maskInk,minimum height=14pt,minimum width=26pt,font=\ttfamily\small},
]
\node[ttl] at (-0.6,6.05) {(a) Grid ordering and differences};
\def\sp{1.3}
\begin{scope}[x=1.14cm]
\foreach \row [count=\y from 0] in {{6,7,7,6,5},{5,6,6,5,4},{5,6,5,4,3},
                                   {4,5,4,3,2},{3,4,4,2,1}} {
  \foreach \val [count=\x from 0] in \row {
    \ifnum\x\ifnum\y=0 0\else 1\fi=0
      \node[first] (p\x\y) at (\sp*\x,\sp*\y) {$\val$};
    \else
      \pgfmathtruncatemacro{\level}{\val*6}
      \node[gv,draw=maskTeal!82!black,fill=maskTeal!\level] (p\x\y) at (\sp*\x,\sp*\y) {$\val$};
    \fi
  }
}
\foreach \a/\b/\d in {00/10/{+1},10/20/0,20/30/{-1},30/40/{-1},40/41/{-1},
                      41/31/{+1},31/21/{+1},21/11/0,11/01/{-1},01/02/0,
                      02/12/{+1},12/22/{-1},22/32/{-1},32/42/{-1},42/43/{-1},
                      43/33/{+1},33/23/{+1},23/13/{+1},13/03/{-1},03/04/{-1},
                      04/14/{+1},14/24/0,24/34/{-2},34/44/{-1}}
  \draw[pstep] (p\a) -- node[dl] {$\d$} (p\b);
\node[lbl, anchor=north] at (2.6,-0.4) {$v_1$};
\node[lbl, anchor=east]  at (-0.55,2.6) {$v_2$};
\node[lbl, anchor=north, maskBlue] at (0,-0.35) {$v^{(1)}$};

\end{scope}
\node[ttl] at (6.55,6.05) {(b) Encoded sequence (77 bits)};
\begin{scope}[shift={(6.8,5.18)},x=1pt,y=1pt]
  \tikzset{txt/.style={font=\sffamily\footnotesize,text=maskInk,anchor=west,inner sep=0pt}}
  \node[txt] at (0,0) {Initial value};
  \node[txt,text=maskBlue] at (71,0) {$m_1+7=13$};
  \node[txt] at (0,-14) {Differences};
  \node[txt] at (71,-14) {$m_i-m_{i-1}+2$};
  \foreach \row [count=\k from 0] in {
      {01101,011,010,001,001},
      {001,011,011,010,001},
      {010,011,001,001,001},
      {001,011,011,011,001},
      {001,011,010,000,001}}{
    \node[txt,anchor=east, text=maskInk!80] at (31,-38-19*\k) {$v_2=\k$};
    \foreach \word [count=\col from 0] in \row {
      \ifnum\numexpr 5*\k+\col\relax=0
        \node[bit,minimum width=34pt,fill=maskBlue,text=white] at (55,-38) {\word};
      \else
        \node[bit,fill=maskTeal!11] at (55+32*\col,-38-19*\k) {\word};
      \fi
    }
  }
  \node[txt] at (3,-140) {Codewords in transmission order};
  \node[txt] at (3,-154) {Code length\quad $5 + 24\times 3 = 77$ bits};
\end{scope}
\end{tikzpicture}
\caption{Delta coding of the interpolation coefficients (Proposition~\ref{thm:codeupper}) for $d=2$ and $K=4$. (a) Arrows indicate the traversal from $v^{(1)}$ at the lower left. Each node shows the rounded value $m_i=\operatorname{round}(f(v^{(i)}/K)/\zeta)$ and each arrow gives its change. Lemma~\ref{lem:gridpath} and the H\"older bound keep these changes in $\{-2,\dots,2\}$. (b) Codewords appear from left to right within each row, starting at $v_2=0$. The decoder reads the initial five bits and then three bits per difference. For instance, the first two codewords give $13-7=6$ and a change of $3-2=1$, recovering $m_2=7$. The routing weights are fixed in advance.}
\label{fig:deltacoding}
\end{figure}

In Figure~\ref{fig:deltacoding}, $\beta=1$, $H=M=7/4$,
$\varepsilon=7/8$ give $K=4$ and $\zeta=1/4$.
For displayed integer $m$ use sample $y_v=(4+(7/8)(m-4))/4$,
which rounds to $\zeta m$ since $1\le m\le7$. Neighboring integers, including diagonal
neighbors, differ by at most two. Hence samples differ by at most
$7/16$ per step. Moving all differing coordinates simultaneously
gives the $7/4$ Lipschitz bound in maximum norm. The minimum of
$y_v+(7/4)\norm{x-v/4}_\infty$ over $v$, clipped to $[0,7/4]$,
extends the samples to the class.

\begin{lemma}[Classical entropy bound with explicit constant]\label{thm:codelower}
For $H,M>0$, $r=(4\varepsilon/H)^{1/\beta}\le1/8$ and
$0<4\varepsilon\le M$, every decoder attaining uniform error
$\le\varepsilon$ on $\HH_{\beta,H,M}$ satisfies
\begin{equation}\label{eq:codelower}
 \mathcal B\ge4^{-d-d/\beta}(H/\varepsilon)^{d/\beta}.
\end{equation}
This includes $\mathcal B=bP$ for $P$ slots of at most $2^b$ values each.
\end{lemma}
\begin{proof}
For the classical packing argument \citep{kolmogorov1959}, let
$k=\floor{1/(2r)}$, $G=\{r,3r,\ldots,(2k-1)r\}^d$.
For nonempty $E\subseteq G$ take
$f_E(x)=H\relu{r-\operatorname{dist}_\infty(x,E)}^\beta$
and set $f_\varnothing=0$. Distance and positive part are
$1$-Lipschitz, $u^\beta$ is $\beta$-H\"older with constant one on
$[0,\infty)$, and $Hr^\beta=4\varepsilon\le M$.
These class members equal $4\varepsilon\mathbf1_E$ on $G$ and
therefore require distinct strings. Thus $\mathcal B\ge k^d\ge(4r)^{-d}$.
\end{proof}

For fixed class parameters with $H,M>0$, either mask with bounded
parameters attains the optimal worst-case transmission length
$\Theta(\varepsilon^{-d/\beta})$.
The clipped realization uses $O(\varepsilon^{-d/\beta}\log(1/\varepsilon))$
slots by~\eqref{eq:boundeddepth}.

\section{Compositions of low-dimensional Lipschitz functions}\label{app:composition}\label{sec:composition}

\begin{definition}[Compositional target]\label{def:composition}
For positive integers $h,p,s$ let $f=g_h\circ\cdots\circ g_1$, where $g_j:[0,1]^{d_{j-1}}\to[0,1]^{d_j}$,
$1\le d_j\le p$, $d_0=d\le p$ and $d_h=1$. Each coordinate $g_{j,k}$
reads a subset of $1\le s_{j,k}\le s$ inputs and is $\lambda_j$-Lipschitz
in maximum norm.
\end{definition}

\begin{lemma}[Error propagation]\label{lem:propagation}
Replacing $g_j$ by maps $\widetilde g_j$ between the same cubes with
uniform maximum-norm errors $e_j$ changes $f$ by at most
$\sum_{j=1}^h a_j e_j$, where $a_j=\prod_{\ell=j+1}^h\lambda_\ell$
and $a_h=1$.
\end{lemma}
\begin{proof}
Replace maps in increasing order of $j$. Each unchanged outer
composition is $a_j$-Lipschitz. Sum the changes as in
\citet[Lemma~3]{schmidt2020}, retaining the individual constants.
\end{proof}

\begin{corollary}\label{thm:composition}
For integers $K_j\ge1$ and sample tolerances $\tau_j\ge0$,
both mask families admit approximations with component values in
$[0,1]$ and
\begin{align}
 \norm{F-f}_\infty&\le\sum_{j=1}^h a_j(\lambda_j/K_j+\tau_j),
 \qquad n\le Cp(s+1),\qquad P\le4nL+3,\label{eq:comperror}\\
 L&\le CS\sum_{j=1}^h[1+\log_2(p+1)+(K_j+1)^s\log_2(s+1)]\label{eq:compdepth}
\end{align}
for an absolute $C$.
\end{corollary}
\begin{proof}
Interpolate each $g_{j,k}$ at resolution $K_j$ in its own variables with samples within
$\tau_j$ of the true values, projected onto $[0,1]$.
By Lemma~\ref{lem:hats} the level error is at most
$e_j=\lambda_j/K_j+\tau_j$. Apply Lemma~\ref{lem:propagation}.

Each level has at most $ps$ input requests and at most $p$ uses per
variable. Balanced copy trees of height $\ceil{\log_2(p+1)}$ and
width at most $p+ps$ supply all requests. Run Lemma~\ref{lem:batchprogram}
with $q=1$ for all components in parallel at total width $\le8p(s+1)$.
Each takes $(K_j+1)^{s_{j,k}}D_{s_{j,k},1}\le
(K_j+1)^s(6+2\ceil{\log_2 s})$ layers. Nonnegative samples make
the positive sum the output. Carry early results by identities and
use one layer to place the outputs and clear unused slots. Thus the
depth before routing is at most the sum over $j$ of
$1+\ceil{\log_2(p+1)}+(K_j+1)^s(6+2\ceil{\log_2 s})$.
Read the final scalar with weight one. Route the entire network once
at the least power of two $n\ge16p(s+1)$, so $n<32p(s+1)$.
Then $S=O(\log_2^2(p(s+1)+1))$ on $A_n$ and
$S=O(\log_2(p(s+1)+1))$ on $A'_n$. Including placement and terminal
routing gives~\eqref{eq:compdepth}.
\end{proof}

\begin{corollary}\label{cor:nonexpcomp}
For $0<\varepsilon\le1$ and $\lambda_j\le1$, $K_j=\ceil{2h/\varepsilon}$ and
$\tau_j\le\varepsilon/(2h)$ give uniform error $\le\varepsilon$ with
\begin{equation}\label{eq:nonexpcomp}
 L\le ChS[1+\log_2(p+1)+(\ceil{2h/\varepsilon}+1)^s\log_2(s+1)] .
\end{equation}
For $\lambda_j\le\lambda<1$ the same accuracy follows with
$K_j=\max\{1,\ceil{2\lambda/((1-\lambda)\varepsilon)}\}$
and $\tau_j\le(1-\lambda)\varepsilon/2$, independent of $h$.
\end{corollary}
\begin{proof}
Substitute in~\eqref{eq:comperror}--\eqref{eq:compdepth}.
In the first case $e_j\le\varepsilon/h$ and $a_j\le1$.
In the second $e_j\le(1-\lambda)\varepsilon$ and
$\sum_j a_j\le1/(1-\lambda)$.
\end{proof}

More generally, fixing all dimensions, levels and Lipschitz bounds,
take exact samples and choose $K_j=O(1/\varepsilon)$ so
$\lambda_j/K_j\le\varepsilon/(h\max\{1,a_j\})$.
The depth is then $O(\varepsilon^{-s})$, improving the grid exponent
when $s<d$.
\section{Representation of general sparse and dense networks}\label{app:transfer}

\begin{corollary}[Representation of general ReLU networks]\label{cor:generalrepresentation}
Let $\mathcal N$ be a ReLU network on $[0,1]^d$ with scalar output, $D$ hidden
layers of width at most $w\ge d$, and an affine output layer counted as layer
$D+1$. For each layer $r$, let $E_r$ be its number of nonzero weights and
$\Delta_r$ the maximum of one and its largest fan-in or fan-out, and put
$E=\max_r E_r$. Then $\mathcal N$ is represented exactly by a network on
$(A_n,A_n,\ldots)$ for some $n\le C(w+E+1)$, with
$$
 L\le C\log_2^2(w+E+2)\Bigl[1+\sum_{r=1}^{D+1}\log_2(\Delta_r+1)\Bigr],
 \qquad P\le4nL+3,
$$
and with parameters of magnitude at most $\max\{1,M\}$ if those of
$\mathcal N$ are at most $M$.
\end{corollary}
\begin{proof}
Use one leaf per nonzero weight. A binary tree copies each nonnegative input to its leaves. At each leaf form $|a_{ji}|z_i$ and route it to a positive or negative sum for row $j$. Balanced binary trees form these sums, using zero for an empty sum. One neuron subtracts, adds the bias and applies ReLU. For the affine output retain the two sums and subtract in the readout. Carry early results to the common depth by identities. At each level at most $E_r$ copies or partial sums and $O(w)$ retained values suffice. Each tree has depth $O(\log(\Delta_r+1))$ and each value has at most two uses. Take the least power of two $n\ge32$ at least twice the logical width and apply Theorem~\ref{thm:compiler}.
\end{proof}

For a convolution with $c$ channels, $m$ sites and $k$ kernel positions, $w=cm$, $E_r\le c^2km$ and $\Delta_r\le ck$ give width $O(c^2km)$ and depth $O(\log^2(c^2km+1)\log(ck+1))$ per layer. We count every occurrence of a shared weight.

\begin{corollary}[Dense layers in batches]\label{cor:dense}
Under the same conventions, for $1\le q\le w$ one may use $n=O(q(w+1))$,
$$
 L=O((D+1)\ceil{w/q}\log_2^3(w+1)),\qquad
 P=O((D+1)(w+1)^2\log_2^3(w+1))
$$
on $A_n$, preserving the magnitude guarantee. On $A'_n$ both logarithmic exponents drop to two.
\end{corollary}
\begin{proof}
Process $q$ rows at a time, keeping the old vector and completed rows. From each old value make one copy to retain and at most $q$ copies for the current rows. The preceding trees use $O(q(w+1))$ registers and $O(\log(w+1))$ logical layers per batch. Apply Theorem~\ref{thm:compiler} or Proposition~\ref{prop:shuffle}, then use $q\ceil{w/q}\le2w$ in~\eqref{eq:slots}.
\end{proof}

\paragraph{Cost of preserving coefficients.}
For one dense layer at $w=2^a\ge4$, use $a$ copy stages, one magnitude stage, $a$ sum stages and one subtraction with ReLU. Pair terms separately within each sign, carrying any odd leftover. Introduce a missing sign as zero after the first reduction. Each row then needs at most $w/2+1$ slots. At most $w^2$ registers suffice throughout, with the final affine readout using two activations. At $w=1024$, $n=2w^2$, $T=22$ and $S'_n=64$ give $L=1473$ and $P\le12{,}356{,}419{,}587$. The mesh in Section~\ref{sec:costs} preserves all outputs at width $w$ but changes the coefficients.
\section{A fixed degree-three expander for linear-depth simulation}\label{app:mesh}

We prove Theorem~\ref{thm:mesh} in two steps. We first complete a layer of
two-input switches to a three-regular mask with a uniform singular-value
gap. We then show how repeating exactly the same switches implements the
alternating pairs of a rectangular mesh. This gives a factorization of
every real matrix, including singular matrices, into $2n$ supported
factors. We specify the biases that turn the factorization into a ReLU
network on a compact input set.

\subsection{Completing the switches to an expander}

Index coordinates by $0,\ldots,n-1$, where $n=2^m\ge16$, and put $s=n/2$.
Let $S e_i=e_{(i+1)\bmod n}$ and let $X$ exchange the two coordinates
of each pair $E_k=\{2k,2k+1\}$, $0\le k<s$. We use the same symbols for
permutations and their matrices. In the support of $S(I+X)$, both outputs
in $S E_k$ can read both inputs in $E_k$.

Let $G$ be a simple connected four-regular graph on $s$ vertices, with
adjacency matrix $U_G$ and Laplacian gap at least $\gamma>0$. Thus
\begin{equation}\label{mesh:aux-gap}
    u^\top(4I-U_G)u\ge\gamma\|u\|_2^2
    \qquad\text{for }u\perp\mathbf{1}.
\end{equation}
Orient the edges along an Euler circuit, so each vertex has two outgoing
and two incoming arcs. At vertex $k$, assign the outgoing arcs bijectively
to the input positions in $E_k$ and the incoming arcs bijectively to the
output positions in $S E_k$. For each arc $k\to l$, send its assigned
input at $k$ to its assigned output at $l$. This defines a permutation
$Q$ because each input and each output occurs exactly once. Set
\begin{equation}\label{mesh:mask}
    A_* = S(I+X)+Q .
\end{equation}
Every arc has $k\ne l$, so the destination under $Q$ of an input in
$E_k$ lies outside $S E_k$. The three permutation matrices $S,SX,Q$
have disjoint supports. In particular, $A_*$ is binary and three-regular.

\begin{lemma}[Spectral gap of the completed switches]\label{mesh:gap}
The mask in~\eqref{mesh:mask} satisfies
$$
    \sigma_2(A_*/3)^2\le 1-\frac{4\gamma}{9(\gamma+16)}.
$$
At every stated width we may take $\gamma=4-2\sqrt{3}$.
\end{lemma}

\begin{proof}
Permuting the output coordinates by $S^{-1}$ leaves all singular values
unchanged and gives $S^{-1}A_*=I+X+P$, where $P=S^{-1}Q$ sends one
coordinate from $E_k$ to $E_l$ for every arc $k\to l$. Fix
$x\perp\mathbf{1}$ and let $z$ be its orthogonal projection onto vectors
constant on each pair. Write $z_{2k}=z_{2k+1}=u_k$. Then
$u\perp\mathbf{1}$ and $\|z\|_2^2=2\|u\|_2^2$. Counting each edge of
$G$ once gives
\begin{equation}\label{mesh:pair-energy}
    \|z-Pz\|_2^2
    =\sum_{\{k,l\}\in E(G)}(u_k-u_l)^2
    =u^\top(4I-U_G)u
    \ge \frac{\gamma}{2}\|z\|_2^2 .
\end{equation}
Set $a=\|x-z\|_2$, $b=\|x-Px\|_2$ and
$E=\|x-Xx\|_2^2+\|x-Px\|_2^2$. Since $z=(x+Xx)/2$, we have
$E=4a^2+b^2$. The triangle inequality gives $\|z-Pz\|_2\le 2a+b$.
Using~\eqref{mesh:pair-energy} and $(2a+b)^2\le 2E$, we obtain
$$
    \|x\|_2^2 = a^2+\|z\|_2^2
    \le \frac{E}{4}+\frac{2}{\gamma}(2a+b)^2
    \le \left(\frac14+\frac4\gamma\right)E .
$$
Expanding the squared norm of the average of three equal-length vectors
yields
$$
    \left\|\frac{(I+X+P)x}{3}\right\|_2^2
    =\|x\|_2^2-\frac19\bigl(E+\|Xx-Px\|_2^2\bigr)
    \le \left(1-\frac{4\gamma}{9(\gamma+16)}\right)\|x\|_2^2 .
$$
The normalized mask is doubly stochastic, so its norm on
$\mathbf{1}^{\perp}$ is its second singular value.

Apply Lemma~\ref{lem:auxiliary} at $s=n/2=2^{m-1}\ge8$ to obtain
\eqref{mesh:aux-gap} with $\gamma=4-2\sqrt3$.
\end{proof}

\subsection{Alternating pairs from a single repeated mask}

At time $t$ store logical coordinate $i$ in physical position
$(i+t)\bmod n$. With this convention, the logical support available
at transition $t\to t+1$ from the switch edges alone is
\begin{equation}\label{mesh:frame}
    S^{-(t+1)} S(I+X) S^t=I+S^{-t}XS^t .
\end{equation}
It allows an arbitrary real $2\times2$ block on each pair $S^{-t}E_k$.
For even $t$ these are $(0,1),(2,3),\ldots,(n-2,n-1)$. For odd $t$ they
are $(1,2),(3,4),\ldots,(n-3,n-2)$ and $(n-1,0)$. We leave the last,
wraparound pair unchanged at odd stages. Thus a rotation on adjacent
coordinates $(p,p+1)$, $0\le p\le n-2$, is available whenever
$p\equiv t\pmod 2$.

\begin{lemma}[Real form of the Clements mesh]\label{mesh:orthogonal}
For even $n$, every real orthogonal $n\times n$ matrix $H$ can be written
as $F_{n-1}\cdots F_0$, where $F_t$ is orthogonal and supported on
$I+S^{-t}XS^t$.
\end{lemma}

\begin{proof}[Real factors and stage order]
Use the rectangular decomposition of \citet[supplement, General
decomposition procedure]{clements2016}. For real data each two-entry
elimination can use a real Givens rotation, taking the identity when
both entries vanish. Thus their diagonalization $LHR=D$ has
$D_{ii}\in\{-1,1\}$. Write $H=L^{-1}(D R^{-1}D)D$. Applied to a
column vector, the signs come first, followed by the inverse right
rotations in elimination order, conjugated by $D$, and then the
inverse left rotations in reverse elimination order. Conjugation
preserves each pair, and we absorb the initial signs into the columns
of $F_0$.

Write $k=i-1$ for their sweep index $i$ and number coordinates from zero.
Schedule the rotation on $(p,p+1)$ at time
\begin{equation}\label{mesh:schedule}
    t=q-p,\qquad
    q=\begin{cases}
        k & \text{for a right rotation, $k$ even},\\
        2n-3-k & \text{for a left rotation, $k$ odd}.
    \end{cases}
\end{equation}
In application order the right sweeps have $k=0,2,\ldots,n-2$ with
$p$ decreasing from $k$ to $0$. The left sweeps use odd $k$ in
decreasing order from $n-3$ to $1$ (none at $n=2$), with $p$
decreasing from $n-2$ to $n-2-k$.
Thus $0\le t<n$ and $t\equiv p\pmod 2$, as required by
\eqref{mesh:frame}. Time increases within each sweep. Between sweeps
$q$ increases by at least two, whereas overlapping pairs differ in $p$
by at most one. Their order is therefore preserved. Disjoint rotations
commute, so grouping by $t$ and filling unused pairs with identities
gives the stated $n$ stages.
\end{proof}

\subsection{Real matrices and ReLU transitions}

\begin{proof}[Proof of Theorem~\ref{thm:mesh}]
Fix the mask~\eqref{mesh:mask} using Lemma~\ref{mesh:gap}. Following
the two-mesh construction of \citet{shen2017}, for any real
$n\times n$ matrix $W$, take a real singular value decomposition
$W=U\Sigma V^\top$. Apply Lemma~\ref{mesh:orthogonal} first to $V^\top$
and then to $U$. Multiply the first stage of the second mesh on the
right by $\Sigma$. This scales its columns and permits zero singular
values. Since $n$ is even, the second mesh starts with the same pair
parity as the first. The resulting logical matrices satisfy
$$
    F_{2n-1}\cdots F_0=W,\qquad
    \operatorname{supp}(F_t)\subseteq
    \operatorname{supp}(I+S^{-t}XS^t).
$$
For $0\le t<2n$ set $M_t=S^{t+1}F_tS^{-t}$. By~\eqref{mesh:frame} each
$M_t$ is supported on $S(I+X)$. The physical product telescopes to
$S^{2n}W=W$, so all outputs return to their prescribed positions. This
is the moving-coordinate factorization with the shift $S$ as its
supported permutation. The additional permutation $Q$ supplies the
spectral guarantee for the permitted mask and receives weight zero in
this factorization.

To implement the signed intermediate values, let $\mathcal K$ be a
compact input set, $R_0=\sup_{x\in\mathcal K}\|x\|_2$, and define
$z_0=x$, $z_{t+1}=F_tz_t$. Every prefix of the product consists of
orthogonal factors and at most one copy of $\Sigma$. Consequently
$\|z_t\|_2\le R_0\max\{1,\|\Sigma\|_2\}$ for all $t$. For the target
bias $b$ choose logical offsets
$$
    c_0=0,\qquad
    c_t=\bigl(1+R_0\max\{1,\|\Sigma\|_2\}\bigr)\mathbf{1}
       \quad(1\le t<2n),\qquad c_{2n}=b .
$$
On $[0,1]^n$ we have $R_0=\sqrt n$. Give transition $t\to t+1$ the
physical bias $\beta_t=S^{t+1}(c_{t+1}-F_tc_t)$. Starting from $h_0=x$,
whenever $h_t=S^t(z_t+c_t)$ its next preactivation is
$$
    M_t h_t+\beta_t=S^{t+1}(z_{t+1}+c_{t+1}).
$$
For $t+1<2n$ this vector is strictly positive, so ReLU maintains the
stated identity by induction. The final preactivation equals $Wx+b$,
and the final ReLU produces $[Wx+b]_+$. This uses exactly $2n$
transitions of width $n$. For a sequence of dense layers, continuity
gives a compact incoming range at every step, so the same argument
applies with a fresh bound $R_0$ at each layer. The rotations and
offsets may require irrational coefficients.
\end{proof}
\section{Depth bounds from a directed Hamiltonian cycle}\label{app:cycle}

\begin{proof}[Quadratic bound in Theorem~\ref{thm:main}]
The difficulty with a one-way path is that it gives only lower triangular operations in its own vertex order. We find two paths with opposite orders of two large blocks. Together they allow us to reverse one entire path using a constant number of triangular factors.

\paragraph{Two path orders.}
We use the moving coordinates of~\eqref{eq:logical}. Let $\tau$ bound the number of consecutive phases needed to see each required path edge, starting at any phase. A round of directed shears
$z_v\gets z_v+c_{vu}z_u$ on vertex-disjoint edges $u\to v$ costs at most $\tau$ transitions. Use each edge at its first appearance and wait on the diagonal elsewhere. Disjointness ensures that the order within a round is immaterial. Diagonal matrices cost one step.

With self-loops everywhere, take $P=I$ and $\tau=1$. Cut the Hamiltonian cycle into a block $X$ of $\lfloor n/2\rfloor$ vertices followed by its complement $Y$. Starting the cycle at either cut gives paths visiting $X$ then $Y$, or $Y$ then $X$.

In the general case take $P$ to be the Hamiltonian cycle and label the vertices modulo $n$ so that $p(i)=i+1$. A physical edge $i\to j$ becomes $i-t\to j-t-1$ at phase $t$. Thus $U$ is the directed Cayley graph of $\mathbb Z/n\mathbb Z$ with steps
$$
 \mathcal S=\{j-i-1\pmod n:A_{ji}=1\},\qquad \tau=n .
$$
Strong connectivity of $U$ implies that $\mathcal S$ generates the group. Connected abelian Cayley digraphs admit directed Hamiltonian paths \citep[Lemma~2.1]{morris2012}. To obtain two specific block orders, apply this fact inside a subgroup. Take an inclusion-minimal generating subset, remove one generator $g$, and let $H$ be the subgroup generated by the rest. Its index $k$ is at least two. The quotient is generated by $g+H$. Use a directed Hamiltonian path of $H$ on the remaining generators, with the singleton path for the trivial subgroup. Visit
$$
                  H,\ H+g,\ \ldots,\ H+(k-1)g
$$
using a translated copy of this path in each coset. Start each new copy one $g$-step from the preceding endpoint. Let $X$ consist of the first $\lfloor k/2\rfloor$ cosets and $Y$ of the rest. Starting the same construction at the first coset of $Y$ gives the opposite block order. The orders inside the blocks may change. Both cases give
$$
                         a=|X|\le b=|Y|\le 2a .
$$

\paragraph{Lower triangular factors on one path.}
Number the vertices in path order from $1$ to $n$. For any real lower unitriangular matrix we claim a cost of at most $2n\tau$. The only elementary matrices used are
$F_i(c)=I+c e_{i+1}e_i^\top$ for $1\le i<n$.
Use $n$ alternating rounds of adjacent pairs, starting with $(1,2),(3,4),\ldots$ and then $(2,3),(4,5),\ldots$. As adjacent transpositions these form a reduced word for reversal $w_0$. Each label travels to an endpoint, waits one round and changes direction, finishing at the reflected position. The total of $n(n-1)/2$ transpositions equals the inversion count. The reverse word is reduced as well, so either product convention works.

Apply \citet[Definition~4.3 and Theorem~4.4]{fomin1999} to $(w_0,e)$, with this reduced word for the $F$-part and the diagonal symbols last. The double Bruhat cell here is the intersection of the open Bruhat cell with the invertible lower triangular group. The cited product map with nonzero complex parameters is one-to-one onto a Zariski open subset of this cell. The diagonal of the product consists exactly of the diagonal parameters. Setting them all to one therefore gives an open subset of the lower unitriangular group, containing a real point obtained by taking every parameter equal to one. For a real matrix in this chart, complex conjugation and uniqueness force every parameter to be real. This step needs the inverse in the cited theorem. A generic complex existence statement alone would not suffice.

We use the dense-open product argument of \citet{ye2017} in the real topology (see also \citealt[Lemma~2.3 and Proposition~2.4]{ju2026}). The statements of the group lemma assume the open set contains the identity, which need not hold here. The real chart is open and dense in the ordinary topology since its complement is a proper algebraic subset of a real affine space. For any real lower unitriangular $L$, choose $B$ such that both $B$ and $LB^{-1}$ lie in the chart. This is possible by intersecting two dense open sets, since $B\mapsto LB^{-1}$ is a homeomorphism of the group. Each factor uses $n$ rounds of disjoint shears. This proves the claimed $2n\tau$ bound without taking a limit of networks.

\paragraph{Reversal and general targets.}
In block coordinates $(x,y)$ on $X,Y$, the maps
$$
        (x,y)\mapsto(x,y+Cx),\qquad
        (x,y)\mapsto(x+Dy,y)
$$
are lower unitriangular in the first and second orders, respectively, for arbitrary real rectangular $C,D$. Hence we can swap any matching of pairs across the cut using three such maps and a diagonal sign change. On each selected pair perform, in sequence,
$$
      x_i\gets x_i+y_j,\quad y_j\gets y_j-x_i,\quad
      x_i\gets x_i+y_j,\quad y_j\gets -y_j .
$$
All other values are preserved.

Let $J_*$ reverse the first path order. Its first $a$ pairs cross the cut. The remaining $\lfloor(b-a)/2\rfloor$ pairs lie in $Y$. For each such pair $u,v$ take a distinct helper $h\in X$, possible since $b\le2a$. Swap $(h,u)$, then $(h,v)$, then $(h,u)$, restoring $h$. The helpers can act in parallel. Thus $J_*$ costs at most $4(6n\tau+1)$ steps.

For an open dense set of real invertible $M$, all leading principal minors of $MJ_*$ are nonzero (take $M=J_*$ to witness nonemptiness). Ordinary elimination gives $MJ_*=LDU_+$ with unit triangular factors and $D$ diagonal. Then
$$
                        M=LDJ_*(J_*U_+J_*) .
$$
The last factor is lower unitriangular. The cost is at most $28n\tau+5$. As above, every real invertible matrix is a product of two matrices in this open set. The rank factorization in Section~\ref{sec:pivot} uses two invertible matrices and one diagonal projection. Hence even a singular target costs at most
$$
                     4(28n\tau+5)+1=112n\tau+21 .
$$
At this common length $K$ factor $P^{-K}W$ in logical coordinates and fill unused steps with identities. This restores the physical outputs, and~\eqref{eq:offset} supplies the biases.
\end{proof}

\begin{proof}[Linear bound in Theorem~\ref{thm:main}]
With loops we can shorten the schedule by changing the moving coordinates. We first specify the real version of the bidiagonal construction in \citet{ye2017}. A generic real matrix is a product of $n-1$ lower and $n-1$ upper bidiagonals, in that order. Indeed use \citet[Theorem~4.4]{fomin1999} for $(w_0,w_0)$, taking the lower word in runs
$$
                  (1,\ldots,n-1),\ (1,\ldots,n-2),\ \ldots,\ (1)
$$
and the reverse word for the upper part. These are reduced words for reversal. In each increasing run of lower shears, all cross terms vanish by $e_i^\top e_{j+1}=0$ for $i<j$. Thus each run is lower bidiagonal. Transposing gives the upper runs. Absorb the final diagonal into the adjacent factor. As before, uniqueness gives real parameters on an open dense subset, now of $\mathrm{GL}_n(\mathbb R)$. The dense-open argument and rank factorization give four copies of this pattern for every real target, absorbing the rank projection into a neighboring bidiagonal.

Let $S$ be the cyclic shift labeling the Hamiltonian cycle. Every lower bidiagonal fits $I+S$, every upper one fits $I+S^{-1}$. If $r$ upper steps have already occurred, implement the next logical factor $B$ by
$$
                    S^{r+\delta}B S^{-r},
           \qquad \delta=\begin{cases}1&\text{for an upper step},\\
                                      0&\text{for a lower step}.\end{cases}
$$
Either way the physical support lies in $I+S$. The number of upper steps is fixed, so apply the pattern to $S^{-4(n-1)}W$. The shifts telescope and the $8(n-1)$ factors give $W$ in physical order. Apply~\eqref{eq:offset} as usual.
\end{proof}

Both arguments bound length. Neither gives a conditioning guarantee for choosing the two points of a factorization chart. The rational tests in Appendix~\ref{app:checks} for general elimination use the tree schedule, independently of these charts.
\section{Computational methods and numerical results}\label{app:checks}

\paragraph{Input placement.}
For each mask in Table~\ref{tab:classes}, we tested all $\binom n2$ input pairs. For each pair, we found the initially free positions satisfying Theorem~\ref{thm:placement} in the moving graph of every supported matching. We independently computed the same set using the Boolean powers in~\eqref{eq:returns}. The sets agreed in every case. We counted each mask at most once per column. We also checked both placements in Figure~\ref{fig:placement} and verified the two-layer formula for the tent function at $y=k/64$ for $0\le k\le64$ using exact arithmetic.

\paragraph{Algebraic verification.}
Using exact integer and rational arithmetic, we verified the seven-coordinate swap in Figure~\ref{fig:swap} coefficient by coefficient and confirmed that all 24 permutations supported by the Heawood mask are even. For every qualifying $3\times3$ mask--matching pair, we tested the tree passes at every starting phase and pivot. We enumerated a full period of each matching in these small examples. For larger periods one can use the endpoint recurrence in Section~\ref{sec:frame}.

For the five target layers in Section~\ref{sec:experiments}, index rows and columns from zero and put $D_{ij}=(-1)^{i+j}(i+1)/(j+1)$ and $W=D+nI$. The linear parts are $W$, $W$ with column one replaced by the negative of column zero, $D$, the zero matrix and a swap of positions zero and one. Biases are $(-1)^{i+1}/(i+2)$ except for the unbiased swap. The width-four mask uses shifts one and two. The width-five mask contains the matching $(0\ 1)(2\ 3\ 4)$ with extra edges $0\to3$ and $2\to1$. Both the width-four case and the Heawood case use the shift by one as their matching. We propagated affine forms independently of the factorization. For each intermediate preactivation $a^\top x+c$, we checked that its minimum on the cube, $c+\sum_i\min(0,a_i)$, was positive. Comparing the final affine forms before the last ReLU covers targets whose activation pattern changes inside the cube.

\paragraph{Cycle schedules.}
To test the schedules in Appendix~\ref{app:cycle}, we enumerated all 4,094 subsets of nonzero offsets for $2\le n\le12$ and added $(n,\mathcal S\setminus\{0\})=(15,\{3,5\}),(30,\{6,10,15\})$. We represented each logical step set by the cyclic shift and one physical edge $g\to 2g+1\bmod n$ for each nonzero offset $g$. A Boolean power test found 4,017 primitive masks. For each, we chose the lexicographically first generating subset of minimum size and tried each of its members as the last generator. We verified 934,924 combinations of edges and starting phases on the two paths. All 4,128 reversals acting on the integer basis passed, including 112 requiring helpers.

We tested the two-path schedule on rational targets of ranks $n,\lfloor n/2\rfloor,0$ using looped cycles at $n=2,\ldots,5$ and cycles without loops at $n=3,\ldots,6$. The latter add edges $0\to1+g\bmod n$ for the respective offset sets $\{1\},\{1\},\{2\},\{2,3\}$. Starting from rank factorizations, we sampled rational matrices with seed 917 to split factors into two generic products and checked the triangular decompositions by multiplication. We verified the physical support, full product and offsets, then evaluated the ReLUs at zero, at $\ones$ and at $x_i=i/(n+1)$ for $1\le i\le n$. All 24 products at $112n\tau+21$ transitions passed, covering 34,104 steps. For the 12 looped targets, the $8(n-1)$ construction also passed, covering 240 steps with seed 918 for the chart splits. These finite tests give no bound on the search for suitable chart parameters.

\paragraph{Mean approximation and reachability.}
For Proposition~\ref{prop:mean} we propagated sets of input indices forward to obtain $r_t$. Independently, we assigned successors backward from each nonempty readout set and evaluated the resulting network at all cube vertices. Scaling errors by $2n$ gave the integer $n-r_t$ as the maximum in each case. All selected sums are nonnegative, so the network is affine on the cube and the vertex test suffices.

For sample $s$ at width $n$ in Table~\ref{tab:reach}, we seeded Python's pseudorandom generator with $100n+s$, $0\le s<20$. Starting from $\{0\}$, we replaced the current set at each step by the union of its vertices' predecessors. Keeping earlier sets would include paths shorter than the prescribed depth, which matters when the mask lacks self-loops.

\paragraph{Floating-point protocol.}
For Table~\ref{tab:precision}, we initialized NumPy's default random generator with the seed sequence $[s,n]$ for $s=0,\ldots,4$ at each width $n$. We obtained two orthogonal factors by QR decomposition of independent Gaussian matrices with diagonal sign normalization. For full-rank targets, the singular values decreased geometrically from one to the reciprocal condition number. For singular targets, we scaled the first $n/2$ columns of the left orthogonal factor by a geometric sequence from $1/\sqrt2$ to $0.1/\sqrt2$ and concatenated two copies of the resulting matrix. We retained all singular values returned by the numerical SVD. For each width and seed, we shared a bias drawn uniformly from $[-1,1]^n$ and a set of inputs across spectra. Both precisions received the same inputs, namely zero, the all-ones vector, 128 random vertices and 128 uniform single-precision draws from the cube.

We completed the physical switches with four cyclic bipartite matchings on the auxiliary vertices and checked the degrees and support. The third edges carry zero weight, so every valid completion gives the same numerical outputs, including the completion in Theorem~\ref{thm:mesh}. This experiment makes no spectral claim for the cyclic completions. For each run we recorded the rank, output errors, maximum absolute bias, intermediate preactivation range and clipping count. Table~\ref{tab:precision} reports the maximum absolute errors at each width. Different numerical SVD implementations may yield different bases in singular subspaces.
\subsection{Scalar functions with mixed signs}

The graph test in Table~\ref{tab:classes} does not evaluate any ReLU. To test the constructed networks, we started with $\ell_1$ and successively took a maximum, minimum, maximum and minimum with the remaining affine forms
$$
  (\ell_1,\ldots,\ell_5)=
  \left(x-y,\ \tfrac14-x+\tfrac y2,\ \tfrac23-\tfrac{x+y}{2},\
                     \tfrac{x+y}{3}-\tfrac12,\ y-\tfrac{x}{2}\right).
$$
We place the inputs at positions $0,1$ and use the initially free position 2 for intermediate results. A final offset of three makes the expression positive for transmission to the readout. For each mask one set of weights was used on the full $9\times9$ rational grid with spacing $1/8$. Both signs occurred strictly at every comparison over the grid, and each of the five forms supplied the unique final value on at least one input.

\begin{table}[!htbp]
\centering
\caption{Depth of three masked realizations of the same scalar function. Edges point from source to destination. The listed depths include the final shift and transmission, and exclude placement.}
\label{tab:scalarcheck}
\small
\begin{tabular}{@{}cclcc@{}}
\toprule
$n$ & Matching & Additional arcs & Readout positions & Masked transitions\\
\midrule
3 & identity & $0\to2,\ 1\to2$ & $0,2$ & 20\\
5 & identity & $i\to i+1\bmod 5$ & $4,0$ & 47\\
6 & $(0\,1)(2\,3)(4\,5)$ & $0\to3,\ 1\to3,\ 2\to5,\ 5\to1$ & $4,0$ & 32\\
\bottomrule
\end{tabular}
\end{table}

All 243 grid evaluations matched the direct expression in rational arithmetic. The cycle requires an update through the second input, which must be restored before the next comparison. The loopless mask requires waiting for the output phase. A separate symbolic check propagated affine forms in $x,y$ and the current stored value $u$. On $[0,1]^2\times[0,4]$ it verified the intended preactivation and the positivity of intermediate offsets in all 15 comparison and shift blocks. The interval for $u$ covers the difference of any two pieces on the cube.

\subsection{Exact evaluation of the masked interpolant}

Before routing, we evaluated nine bounded fan-in schedules in dimensions one to three, including non-power-of-two grids and clipped implementations. We checked the fan-in and fan-out bounds, depth, width, and parameter and activation magnitudes. On all 216 network--input pairs, the outputs agreed exactly with an independent simplex calculation. We also verified the Lipschitz inequality on all 625 ordered pairs of the 25 samples in Figure~\ref{fig:deltacoding}. Encoding and decoding these samples took 77 bits, including five for the first value.

We implemented the constructions of Corollary~\ref{thm:approximation} and Proposition~\ref{thm:bounded} at $d=2$, $q=1$, $n=64$. For each $K\in\{2,4\}$ we used the signed samples
$$
 c_{ij}=\frac{((5i+7j+3ij)\bmod 17)-8}{8},\qquad 0\le i,j\le K.
$$
These test coefficients include both signs and require no rounding. One vertex is processed per batch. The signed partial sums occupy two separate registers. The computation includes the input copy, all comparison layers and the terminal transmission to the prescribed readout. Every logical layer uses one copy pass, seventeen physical permutation passes and one compute pass. All physical edges are checked against one common mask.

For the auxiliary graph in the construction of $A'_{64}$, use two copies of $\mathbb Z/16\mathbb Z$ with shifts $0,1,3,7$ between them. Orient the first two shifts from left to right and the last two from right to left. If $B$ is the biadjacency matrix and $R$ the cyclic shift on 16 entries, counting common neighbors gives
$$
 BB^\top=3I+\ones\ones^\top-R^5-R^{-5}-R^8 .
$$
We verified this identity entry by entry. On $\ones^\perp$ the norm is at most six. Thus the auxiliary graph has second singular value at most $\sqrt6$ before normalization, sufficient for Proposition~\ref{prop:shuffle}. The extra matching completing the mask has zero weight in all four computations.

\begin{table}[!htbp]
\centering
\caption{Exact evaluation of the interpolant on a single mask of width 64. Depth $L$ includes input placement. The maximum activation is taken over all hidden neurons and all points on the evaluation grid. The last column reports the exact output at $(3/16,11/16)$.}
\label{tab:interpolant}
\small
\begin{tabular}{@{}rlrrrrr@{}}
\toprule
$K$ & Deviations & Logical depth $T$ & Routing blocks & Depth $L$ & Maximum activation & $F_c(3/16,11/16)$\\
\midrule
2 & Direct & 72 & 73 & 1,388 & 2 & $-5/64$\\
2 & Clipped & 90 & 91 & 1,730 & 2 & $-5/64$\\
4 & Direct & 200 & 201 & 3,820 & 4 & $-15/32$\\
4 & Clipped & 300 & 301 & 5,720 & 2 & $-15/32$\\
\bottomrule
\end{tabular}
\end{table}

Each network was evaluated on all 289 points of $\{0,1/16,\ldots,1\}^2$. All 1,156 outputs agreed exactly with direct evaluation of the weighted sum of basis functions. This tests the execution of a prescribed interpolant. Its error against an underlying continuous function is a separate quantity controlled by Lemma~\ref{lem:hats}.

\subsection{Spectra and switching on the expanded masks}

\paragraph{Four-port masks.}
For Table~\ref{tab:sanity}, we started with $K_{4,4}$ and NumPy seed 107. At each doubling we drew independent signs for the bipartite edges in row-major order. Positive edges join copies of equal index and negative edges join opposite indices. Restriction to vectors antisymmetric on pairs shows that the new eigenvalues are those of the signed adjacency matrix. We required the signed biadjacency norm to be below $2\sqrt3-10^{-8}$. With this seed, the first trial passed at each of the seven sizes.

We oriented each lifted graph along a deterministic Euler circuit and alternated outgoing and incoming ports at each vertex. We checked the binary entries, both degrees and the exchange involution exactly. To compute the two leading eigenvalues of each Gram matrix, we used a sparse symmetric eigensolver with tolerance $10^{-12}$ and seed 108 for the initial vectors. These floating-point tests illustrate the theoretical inequalities. They do not certify spectral inequalities by exact arithmetic.

\begin{table}[!htbp]
\centering
\caption{Spectral comparisons at equal widths. For lifts generated with seed 107, we report the auxiliary Laplacian gap $\gamma$, the second singular value of $A_n/3$, its upper bound and the singular-value gaps of $A_n$ and a connected degree-two mask. The last two columns give rounded values for a separate series of lifts whose individual signings are unavailable. We checked all inequalities using unrounded values from the first series.}
\label{tab:sanity}
\small
\begin{tabular}{@{}rrrrrrrr@{}}
\toprule
&\multicolumn{3}{c}{Lifts with seed 107}&\multicolumn{2}{c}{Singular-value gap}&\multicolumn{2}{c}{Additional lifts}\\
\cmidrule(lr){2-4}\cmidrule(lr){5-6}\cmidrule(l){7-8}
$n$ & $\gamma$ & $\sigma_2(A_n/3)$ & Upper bound & $A_n$ & Cycle & $\gamma$ & Gap of $A_n$\\
\midrule
32   &4.000&.90667&.97753&.09333&$4.82\cdot10^{-3}$&4.000&.0933\\
64   &1.268&.96524&.99181&.03476&$1.20\cdot10^{-3}$&.764&.0215\\
128  &.679&.98025&.99546&.01975&$3.01\cdot10^{-4}$&.764&.0200\\
256  &.679&.98213&.99546&.01787&$7.53\cdot10^{-5}$&.592&.0159\\
512  &.669&.98180&.99553&.01820&$1.88\cdot10^{-5}$&.592&.0156\\
1024 &.588&.98438&.99605&.01562&$4.71\cdot10^{-6}$&.546&.0144\\
2048 &.562&.98488&.99622&.01512&$1.18\cdot10^{-6}$&.546&.0149\\
4096 &.562&.98479&.99622&.01521&$2.94\cdot10^{-7}$&.546&.0147\\
\bottomrule
\end{tabular}
\end{table}

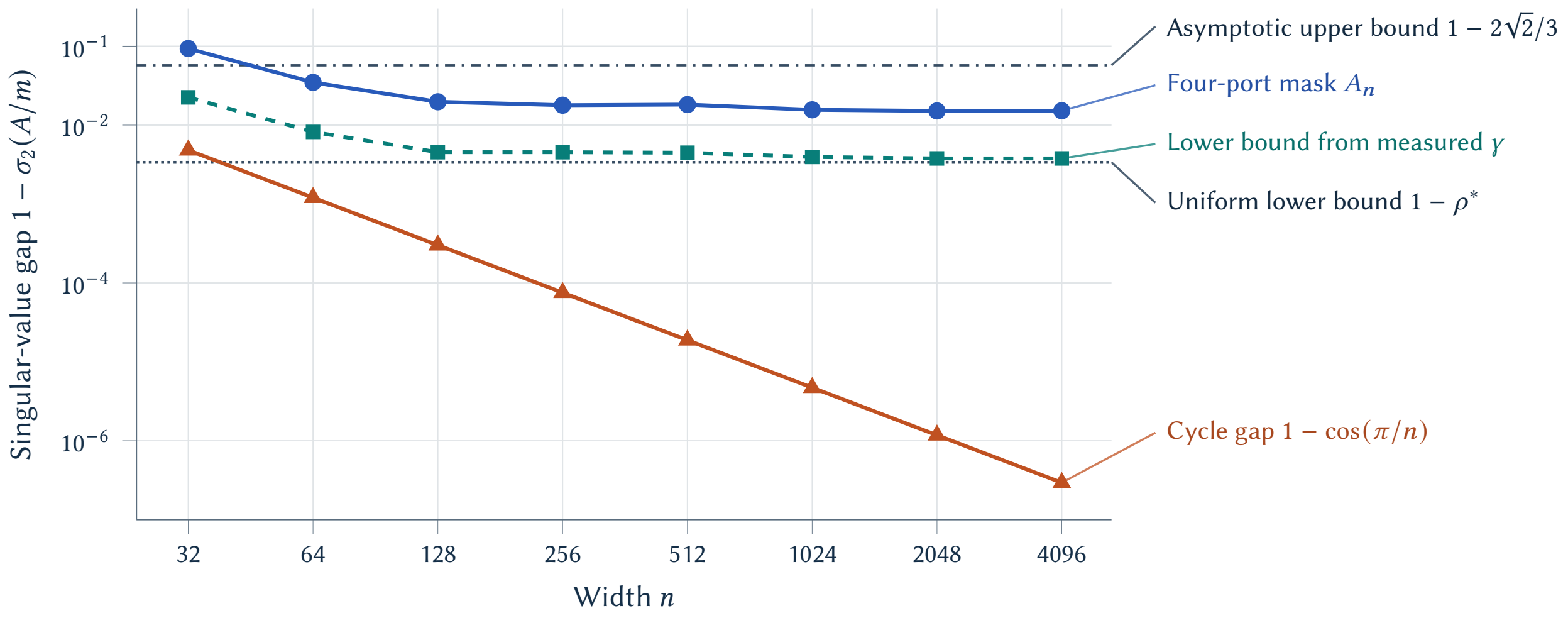
\begin{figure}[!htbp]
\centering
\begin{tikzpicture}[figfonts,
  tag/.style={anchor=west,inner xsep=3pt,font=\sffamily\footnotesize,
              text=#1!87!black},
  guide/.style={line width=.62pt,draw=#1!75}]
\begin{axis}[
  scale only axis, width=292pt, height=153pt, clip=false,
  xmode=log, log basis x=2, ymode=log,
  xmin=24, xmax=5400, ymin=1e-7, ymax=0.3,
  xtick={32,64,128,256,512,1024,2048,4096},
  xticklabels={32,64,128,256,512,1024,2048,4096},
  ytick={1e-6,1e-4,1e-2,1e-1},
  xlabel={Width $n$},
  ylabel={Singular-value gap $1-\sigma_2(A/m)$},
  label style={font=\sffamily\small,text=maskInk},
  tick label style={font=\sffamily\footnotesize,text=maskInk},
  axis lines*=left, axis line style={maskInk!70},minor tick num=0,
  tick align=outside, tick style={maskInk!60},
  grid=major, grid style={maskInk!13,line width=.35pt},
  trace/.style={line width=1.15pt,mark options={solid}},
]
\addplot[maskInk!85,line width=.85pt,densely dotted]
  coordinates {(24,.00337269) (5400,.00337269)};
\addplot[maskInk!85,line width=.7pt,dashdotted]
  coordinates {(24,.0571910) (5400,.0571910)};
\addplot[maskBlue,trace,mark=*,mark size=2pt]
  coordinates {(32,0.0933344) (64,0.034756) (128,0.0197467) (256,0.0178677) (512,0.0182) (1024,0.0156221) (2048,0.0151228) (4096,0.0152143)} coordinate[pos=1] (lifts);
\addplot[maskTeal,trace,mark=square*,mark size=1.6pt,dashed]
  coordinates {(32,0.0224748) (64,0.00819221) (128,0.00453518) (256,0.00453518) (512,0.00446621) (1024,0.00394944) (2048,0.00378016) (4096,0.00378016)} coordinate[pos=1] (lower);
\addplot[maskOrange,trace,mark=triangle*,mark size=2.1pt]
  coordinates {(32,0.00481527) (64,0.00120454) (128,0.000301181) (256,7.52982e-05) (512,1.88247e-05) (1024,4.70619e-06) (2048,1.17655e-06) (4096,2.94137e-07)} coordinate[pos=1] (ring);
\draw[guide=maskInk] (axis cs:5400,.0571910) -- (rel axis cs:1.045,0.965)
  node[tag=maskInk] {Asymptotic upper bound $1-2\sqrt2/3$};
\draw[guide=maskBlue] (lifts) -- (rel axis cs:1.045,0.85)
  node[tag=maskBlue] {Four-port mask $A_n$};
\draw[guide=maskTeal] (lower) -- (rel axis cs:1.045,0.735)
  node[tag=maskTeal] {Lower bound from measured $\gamma$};
\draw[guide=maskInk] (axis cs:5400,.00337269) -- (rel axis cs:1.045,0.62)
  node[tag=maskInk] {Uniform lower bound $1-\rhoast$};
\draw[guide=maskOrange] (ring) -- (rel axis cs:1.045,0.17)
  node[tag=maskOrange] {Cycle gap $1-\cos(\pi/n)$};
\end{axis}
\end{tikzpicture}
\caption{Singular-value gaps of the four-port masks and connected degree-two masks on logarithmic axes. Each point uses a graph generated with seed 107 in Table~\ref{tab:sanity}. The dashed curve substitutes the observed Laplacian gap into Lemma~\ref{thm:completion}. The Alon--Boppana bound \citep{nilli1991} limits the asymptotic gap of cubic families. A small finite graph can exceed the asymptotic value.}
\label{fig:sanity}
\end{figure}

Figure~\ref{fig:sanity} shows how the gaps diverge. At width 4096 the gap was about $0.0152$ for $A_n$ and $1-\cos(\pi/n)\approx2.94\cdot10^{-7}$ for the cycle. As the auxiliary signings and port orders vary, the measured values can change at a fixed width. Equation~\eqref{eq:ramanujantransfer} uses the corresponding auxiliary gap in each case. The uniform guarantee follows separately from the construction.

\paragraph{Shuffle masks and exact depths.}
Each pass rotates the bits by a fixed amount, then independently swaps or retains each adjacent pair. Starting from the identity, we enumerated the permutations reachable in exactly $t$ passes for successive $t\ge0$. The counts were $1,4,16,24$ at $n=4$ and $1,16,256,4096,18688,40320$ at $n=8$. The shortest common lengths were three and five passes, respectively, compared with the bound $3\log_2 n-1$ of five and eight. The routing number of $\Gamma_n$ counts arbitrary matching rounds in a different graph.

We recovered paths by backtracking through these sets and verified six computation blocks at $n=8$ and logical width four by exact rational propagation. For $n=16,32,\ldots,4096$, we completed the switches to degree three using auxiliary graphs built from two edge-disjoint Hamiltonian cycles with seed 20261107. At every width, the measured second singular value satisfied the bound obtained from the observed auxiliary gap. We made no Ramanujan assumption for these graphs.

\paragraph{Resource counts.}
For the width-$1024$ dense layer of Appendix~\ref{app:transfer}, the logical depth is $T=22$ and the mask width is $n=2^{21}$. Proposition~\ref{prop:shuffle} gives $3\log_2 n+1=64$ transitions per block. Counting the placement and the terminal block gives $L=1+23\cdot64=1473$ hidden layers and the slot bound $4nL+3=12{,}356{,}419{,}587$. We computed these counts without allocating the network.

\paragraph{Software.}
The checks use CPU execution. The reference environment used Python 3.14.4, NumPy 2.5.5 and SciPy 1.18.1 with one OpenBLAS thread. The routing, scalar and small matrix tests use only the Python standard library. All examples use analytic functions, generated matrices or finite graphs. There is no data fitting step.
\section{Comparisons and scope}\label{app:context}

\paragraph{Width and accuracy.}
Classical universal approximation allows width to grow \citep{cybenko1989}. Quantitative results bound the number of coefficients needed for a given accuracy \citep{yarotsky2017,bolcskei2019}. For ReLU networks, minimum widths depend on the norm and output dimension \citep{park2021,kim2024}. For scalar targets, \citet[Theorem~1.1]{liu2024} give quantitative rates for dense networks of width $\max\{d+1,5\}$ in $L^p$, $1\le p<\infty$, and width $d+11$ in the uniform norm. On \emph{any} fixed placement passing Theorem~\ref{thm:placement}, a $\beta$-H\"older target with constant $H>0$ admits uniform error $\varepsilon$ in depth $O(\varepsilon^{-(d+1)/\beta})$. Indeed, Euclidean distance $(\varepsilon/H)^{1/\beta}$ suffices in \citet[Proposition~3]{hanin2017}, and Section~\ref{sec:scalar} gives constant cost per comparison for fixed $n,d$. This argument leaves parameter magnitudes unrestricted.

\paragraph{Reachability with cyclic offsets.}
For cyclic offsets $\Delta$ as in diagonal sparsity \citep{tyagi2025}, choose $p(i)=i+a$ with $a\in\Delta$. Logical steps $\delta-a$ generate the reachable subgroup, since inverses in a finite cyclic group are nonnegative multiples. Components are residue classes modulo $\gcd(n,\{\delta-a:\delta\in\Delta\})$. At even $n\ge4$ with inputs at $0,1$, the offsets $\{0,1\}$ pass our scalar test for every readout pair. The offsets $\{0,2\}$ separate the inputs. The degrees agree.

Convolutional supports exploit spatial order \citep{hwang2026}. With six channels and filters of length two, \citet{yang2025} achieve uniform error $O(L^{-\beta/d})$ for $d\ge2$, $0<\beta\le1$ and a norm budget that grows polynomially with depth.

\paragraph{Spectral expansion in pruned networks.}
Researchers have measured expansion in winning tickets \citep{pal2022}, masks pruned at initialization \citep{hoang2023revisiting} and pruned recurrent layers \citep{kalra2024graph}. Expander graphs also guide initialization \citep{stewart2023data,biswas2024sparse} and the design of sparse architectures \citep{kalra2025sparse,vooturi2020ramanujan}. Our spectral estimates concern the permitted connections. For the mean, a uniform gap guarantees that every input can reach the readout in logarithmic depth (Proposition~\ref{prop:mean}). For the dense layer in Theorem~\ref{thm:mesh}, the third matching supplies the gap even though all its weights are zero. The gap alone gives no bound on the norm of a learned matrix or on accuracy after training.

\paragraph{Linear depth without self-loops.}
For $n\ge3$ let $S$ be the cyclic shift. The two-regular mask $A=S+S^2$ has no self-loops and $\sigma_2(A/2)=\cos(\pi/n)$ by the proof of Proposition~\ref{prop:min-degree}, since $A=S(I+S)$. Following $S$ gives $S^{-(t+1)}AS^t=I+S$ at every step. For $K=8(n-1)$, apply Theorem~\ref{thm:main} in these coordinates to $(S^{-K}W,S^{-K}b)$. The final shift $S^K$ restores the prescribed output order. Hence degree two suffices for linear depth even without self-loops. It is minimal among regular masks since each output at degree one depends on at most one input.

\paragraph{Real factors and switching.}
Distributed algorithms can also compute a global linear map through a sequence of local updates \citep{costello2015,kar2020}. For complex tridiagonal factors \citet[Theorem~4.10]{ju2026} give generic length $n-1$ and a bound $4(n-1)$ for all targets. Our cycle schedules allow one-way edges. In the butterfly products of \citet[Definitions~2.1--2.3 and Lemma~E.3]{dao2020}, the block size determines which coordinates interact at each stage. \citet{lopez2021} use a cyclic shift of half the channels to relate the two optical pairings. Appendix~\ref{app:mesh} shifts all positions at each step so the same physical switches implement both pairings and restore the output order after $2n$ steps. A universal circuit also fixes a wiring pattern before its target arrives \citep{valiant1976}. For bounded fan-in we program switches as in permutation networks \citep{benes1964,wu1981universality}, with coefficients fixed by the desired routing, whereas \citet{freivalds2019} learn switches.

\paragraph{The cost of precision.}
Our interpolation uses simplicial elements \citep{kuhn1960,hexu2024,hong2025}. Compositions can reduce the dimension entering the exponent \citep{schmidt2020}. With no restriction on activation magnitudes or dyadic precision, \citet[Theorem~3.1]{nagler2026} gives uniform error $O(L^{-2\beta/d})$ on the unit H\"older ball at fixed dense width and depth $O(L)$ with parameters bounded by one. Corollary~\ref{cor:generalrepresentation} transfers this result at sufficiently large fixed mask width with constant depth overhead. Appendix~\ref{app:precision} establishes optimality for the transmitted description, whose decoder can generate many more weights. Other measures include the precision of each stored weight \citep{ou2024} and the size and depth of a circuit that computes the target to the desired accuracy \citep[Theorem~3.2]{kratsios2026}.
\end{document}